\pdfoutput=1
\documentclass[10pt]{article}
\usepackage[preprint]{tmlr}

\usepackage{amsmath,amssymb,amsfonts,bm,mathtools}
\usepackage{booktabs}
\usepackage{multirow}
\usepackage{graphicx}
\usepackage{xcolor}
\usepackage{microtype}
\usepackage[hidelinks]{hyperref}
\hypersetup{pdftitle={Beyond Training Depth in Small Looped Transformers: When Gating Helps and When Solutions Drift},pdfauthor={Luyuan Li}}
\usepackage{url}

\newcommand{\LN}{\mathrm{LN}}

\newcommand{\lerp}{\mathrm{lerp}}
\newcommand{\Block}{\mathrm{Block}}
\newcommand{\MLP}{\mathrm{MLP}}
\newcommand{\pp}{\,\mathrm{pp}}

\title{Beyond Training Depth in Small Looped Transformers:\\When Gating Helps and When Solutions Drift}

\author{\name Luyuan Li \email mas0n@my.yorku.ca \\
      \addr York University}

\begin{document}

\maketitle

\begin{abstract}
Weight-tied looped Transformers can solve a constraint problem at an intermediate step and later overwrite that solution. We study this trade-off on Sudoku, spanning-tree mazes, and unique-solution 3-SAT by separating fixed-round accuracy, post-solve retention, and verifier-halted solve rates. At width 96 under shared defaults, a single-stream model with a post-normalized candidate and a grouped linear gate (B-lin) exceeded an anchored decay baseline (A) by 7.8--39.8 percentage points at round 64 across eight evaluation suites and ten paired seeds, while removing the gate (B-0) lost round-64 accuracy only on mazes and 3-SAT and restricting late updates on frozen checkpoints recovered much of A's lost accuracy. However, selecting each architecture's configuration on validation accuracy at round 64 narrowed this gap: paired intervals included zero on all Sudoku and maze suites, whereas B-lin led on both 3-SAT suites across ten seeds (7 of 10 seeds positive; paired t-intervals spanning zero at round 64 before widening at round 256), with an unresolved out-of-distribution interval in the seven seeds excluded from ranking. Longer rollouts and wider backbones exposed further boundaries: by round 256 both selected maze models had lost accuracy (with a smaller mean decline for B-lin), and at width 256 the default ranking reversed on both 3-SAT suites across four of five seeds under a shared pilot learning rate (crossed bootstrap excluding zero; five-seed t-intervals spanning zero), while the width-96 gating gain over B-0 diminished. With exact verifiers across 16 restart attempts, pointwise paired intervals favored input symmetries over targeted latent perturbations in 55 of 56 comparisons, showing that fixed-depth readout, retention, and budgeted search impose distinct trade-offs.
\end{abstract}

\section{Introduction}
\label{sec:intro}

An iterative solver that finds a valid answer at round 24 and overwrites it by round 64 faces a basic tension: extra recurrent steps give room both to repair remaining errors and to corrupt a solved state. Weight-tied looped Transformers expose this trade-off cleanly because the same block can run beyond its training horizon without adding parameters \citep{dehghani2019universal,schwarzschild2021can,giannou2023looped,geiping2025huginn,jolicoeur2025trm}.\footnote{Large language models assisted with manuscript editing, code and consistency auditing, and formatting; the study design, experiments, analyses, and scientific claims are the author's own.} Prior work has documented post-horizon accuracy drops \citep{bansal2022overthinking,kohli2026loop,guo2026right}; here we ask when overwriting dominates repair, which update rules curb it across tuning and width regimes, and how comparisons shift when a verifier can stop early.

We first test a static channel split on width-96 Sudoku supervised at round 8, gating 32 channels while leaving 64 free. At round 32 on the development set, the paired solve-rate interval against gating all 96 channels spans zero and repair falls in eight of ten seeds: both slices support similar readouts under a shared LayerNorm, and switching the mask at round 1 matters more than at round 9 (Sections~\ref{sec:negative}--\ref{sec:static_autopsy}).

Our main study adopts input recall \citep{bansal2022overthinking} and deep supervision through round 24. Even with moderate state norms, an anchored decay baseline (\texttt{A}) drops on hard Sudoku from $68.09\%$ at round 24 to $51.27\%$ at round 64 under shared width-96 defaults, whereas freezing low-entropy query tokens or clamping clue states after round 24 on the same checkpoints recovers $23.05\pp$ and $26.74\pp$, respectively (Section~\ref{sec:anchored_autopsy}), implicating coupled late state drift and answer rewriting.

\begin{figure}[tbp]
\begin{center}
\includegraphics[width=\textwidth]{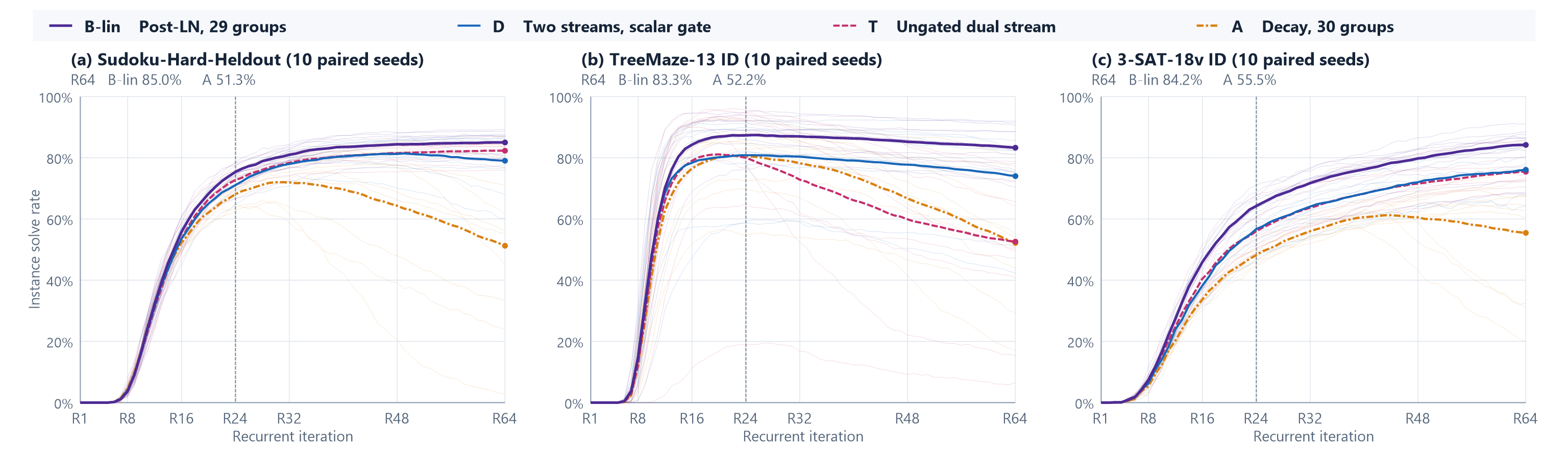}
\end{center}
\caption{Whole-instance solve rates under the width-96 defaults. Thin lines show the ten paired seeds and thick lines their means. The dashed line marks the longest training path (24 rounds). The same anchored baseline (\texttt{A}) loses accuracy on hard Sudoku and mazes but follows a different trajectory on 3-SAT. Each point scores the answer at that round, even if an earlier answer was correct.}
\label{fig:teaser}
\end{figure}

Replacing decayed additive updates with interpolation toward a post-normalized candidate gives a single-stream variant, \texttt{B-lin}, using 29 linear gate groups in place of 30 to meet the cap. While Figure~\ref{fig:teaser} shows a large round-64 gap under shared defaults, tuning \texttt{A}'s decay initialization, extending rollouts, or widening both models changes the comparison. Rather than proposing a single universal architecture, we contribute a diagnostic evaluation protocol across controlled recurrent variants that separates three questions.

\paragraph{Questions and findings.}
\begin{enumerate}
\item \textbf{What can a frozen solver retain?} Restricting late updates recovers much of default \texttt{A}'s lost round-64 accuracy, but continuing past round 24 is domain-dependent: post hoc contrasts favor returning the round-24 answer on both maze suites, whereas selective freezing leads on both 3-SAT suites (Appendix~\ref{app:posthoc}).
\item \textbf{How stable is the architecture ranking?} Across nine variants under width-96 defaults, \texttt{B-lin} has the highest mean round-64 solve rate on six of eight suites (with unresolved gaps to the top mean on the other two). After validation-$R_{64}$ selection, however, \texttt{B-lin} minus \texttt{A} intervals include zero on all Sudoku and maze suites at round 64; both selected maze models degrade by round 256, and at width 256 default \texttt{A} leads on both 3-SAT suites (Sections~\ref{sec:scope_boundaries}--\ref{sec:width}).
\item \textbf{What changes when solutions are verifiable?} Across 16 restart attempts, input symmetries exceed conflict-targeted latent perturbations by point estimate in all 56 default comparisons, and equal-time rankings depend on per-round latency as well as retention (Section~\ref{sec:restarts}). In two-stream \texttt{D}, conditioning on predictive uncertainty removes most of the answer gate's raw association with conflict (Section~\ref{sec:gate_uncertainty}).
\end{enumerate}

\section{Related Work}
\label{sec:related}

\paragraph{Looped Transformers and depth extrapolation.}
Universal Transformers \citep{dehghani2019universal} share weights across depth. Subsequent work studies programmable computation \citep{giannou2023looped}, in-context learning \citep{yang2024looped}, length generalization \citep{fan2024looped}, and latent-depth language models \citep{geiping2025huginn,zhu2025ouro,kohli2026loop}. Recent 2026 studies examine shortcut modulation for elastic depth \citep{jeddi2026loopformer}, fixed-point stability \citep{movahedi2026fprm}, stochastic stopping for extrapolation \citep{kuo2026stopping}, extrapolation windows \citep{yang2026extrapolate}, loop-count agreement \citep{viakhirev2026agreement}, and depth-modulated drift control \citep{liu2026rld}. Most closely related to our late-step interventions, \citet{guo2026right} attribute post-horizon failure to finite-step overshoot along a valid update direction and damp step sizes, paralleling our frozen-checkpoint gate-halving recovery on \texttt{A} (Section~\ref{sec:zero_retrain_surgery}). Here we test small constraint solvers whose intermediate states can be audited against exact verifiers.

\paragraph{Tiny recursive reasoning architectures.}
Hierarchical Reasoning Models \citep{wang2025hrm} and Tiny Recursive Models \citep{jolicoeur2025trm} update latent and answer states under deep supervision. Subsequent variants introduce slow-channel moving averages \citep{glass2026strm}, stochastic rollouts \citep{sghaier2026ptrm}, or recursive graph message passing \citep{salvatori2026trmp}. \citet{li2026infiloop} diagnose post-solve ``latent overthinking'' under uniform residual accumulation and mitigate it with cross-step attention residuals, whereas \citet{krishna2026finish} observe empirical post-solve contraction in two-stream Sudoku models. Our results complement both: single-stream unnormalized decay (\texttt{A}) can overwrite solved boards despite bounded state norms, and low one-step perturbation gain in ungated normalized models (\texttt{B-0}, \texttt{T}) does not prevent post-horizon solution loss on mazes (Section~\ref{sec:geometry}). Our one-call two-stream control (\texttt{T}) omits learned halting to compare updates under a shared block-call budget.

\paragraph{Normalized, gated, and equilibrium state updates.}
Our model family draws on gated recurrences \citep{hochreiter1997lstm,cho2014gru}, GTrXL \citep{parisotto2020gtrxl}, LayerNorm placement \citep{ba2016layernorm,xiong2020layernorm,liu2020admin}, and equilibrium models \citep{bai2019deq,anil2022path}. Related recurrent designs use hyperspherical interpolation in nGPT \citep{loshchilov2024ngpt}, spectral-margin memory routing \citep{buehlmaier2026spectral}, recurrent modulation \citep{hegazy2026grt}, scheduled flow interpolation \citep{li2026rlt}, or systematic input-injection and recurrent-state topologies \citep{huang2026done}. In particular, \citet{kavuncu2026lstmut} argue that fixed scalar decay cannot selectively protect stored representations without input-dependent bounded gating; we test how grouped linear gating (\texttt{B-lin}), ungated post-normalization (\texttt{B-0}), and tunable channel decay (\texttt{A}) trade off as hyperparameters, rollout depth, and width vary.

\paragraph{Neural combinatorial solvers and test-time compute.}
Iterative solvers have been studied on Sudoku \citep{palm2018rrn}, SAT \citep{selsam2019neurosat,wang2019satnet}, energy diffusion tasks \citep{du2024ired}, and grid mazes \citep{schwarzschild2021can,bansal2022overthinking}. \citet{bansal2022overthinking} combine input recall with progressive detached-prefix training to curb overthinking; our \texttt{deep\_bptt} protocol adapts both ingredients and adds a confidence-regression penalty. Learned halting \citep{graves2016act,banino2021pondernet,popescu2026adaptive} and internal-critic rollout selection \citep{sghaier2026ptrm} allocate test-time compute without external rules, whereas on constraint satisfaction tasks an exact verifier can check candidate validity directly without ground-truth labels, allowing us to price verifier-filtered symmetry restarts against latent perturbations on measured GPU timings.

\section{Experimental Setup}
\label{sec:setup}

\subsection{Tasks and Data Separation}
\label{sec:tasks}

We use eight evaluation suites across three domains. One suite is a development set. Each contains 512 instances with a unique valid solution. For instance $i$, let $u_{it}$ count constraint violations at round $t$. The event $u_{it}=0$ agrees with exact solution correctness (Appendix~\ref{app:verifiers}).

\paragraph{Sudoku.}
The model fills blank cells of a $9\times9$ grid with digits $1$--$9$. Our default \texttt{hard30} training set comprises $1{,}434$ standard puzzles and $614$ puzzles on which naked and hidden singles stall. We explored models on \texttt{Sudoku-Hard-Dev} (Dev). After development we generated \texttt{Sudoku-Hard-Heldout} (Heldout) with the same procedure and a different seed. Its first evaluation was the \texttt{E3} audit. None of its solution signatures matched the $4{,}710$ orbits in seven earlier sets. We reused this fixed set in later experiments. \texttt{Sudoku-LowClue} tests extrapolation to $19$--$24$ clues. Singles solve $506/512$ boards in \texttt{Sudoku-Original}. Our main Sudoku comparisons use Heldout and LowClue. Appendix~\ref{app:data} and Figure~\ref{fig:e3_audit} compare Dev with Heldout.

\paragraph{Spanning-tree mazes (\texttt{TreeMaze}).}
Each instance is a 2D grid ($0=\text{open}$, $1=\text{wall}$, $2=\text{start}$, $3=\text{goal}$) carved as a multi-branch spanning tree with a unique directed path from start to goal. On every query cell (open or start), the model predicts one of five classes (N, S, E, W, or off-path). Training uses $2{,}048$ $13\times 13$ mazes (path lengths $24\text{--}52$). We test on $512$ disjoint $13\times 13$ in-distribution mazes (\texttt{TreeMaze-13}, $96$ query cells, path lengths $28\text{--}52$, $D_4$-orbit disjoint from training) and $512$ larger $15\times 15$ out-of-distribution mazes (\texttt{TreeMaze-15}, $126$ query cells, path lengths $54\text{--}88$, strictly exceeding the maximum training path length).

\paragraph{Unique-solution random 3-SAT.}
Instances are uniform random 3-SAT formulas near the critical phase transition ($\alpha = M/N \approx 4.33$) filtered for zero unit clauses, zero pure literals, balanced literal polarities, and a \emph{unique} satisfying assignment. Each formula is represented as a sequence of $N$ variable tokens followed by $M$ clause tokens ($L = N+M$), with binary truth-value readout on the $N$ variable tokens. Training uses $2{,}048$ formulas with $N=18, M=78$. Testing uses $512$ disjoint in-distribution formulas (\texttt{3-SAT-18v}, $18$ variables, $78$ clauses) and $512$ larger out-of-distribution formulas (\texttt{3-SAT-24v}, $24$ variables, $104$ clauses, $64\times$ larger assignment space).

\subsection{Looped Models Under a Common Parameter Cap}
\label{sec:models}

The main architecture study (\texttt{E1}) uses width $d=96$, a pre-norm block with four attention heads of dimension 24, and a GELU feed-forward network of width 192. Each recurrent step calls this block once. Three attention heads use task-specific masks and the fourth is global. The masks encode rows, columns and boxes in Sudoku, local and axial neighborhoods in mazes, and signed and unsigned incidence in SAT (Appendix~\ref{app:arch}). The width study keeps four heads and increases their dimension.

Let $x_0$ be the embedded input and $s_t\in\mathbb{R}^{L\times d}$ the state after $t$ steps, with $s_0=x_0$. Except for the unanchored reference \texttt{G}, the nine primary variants inject the input before the shared block. The learned channel scales $\gamma$ start at $0.15$ under the default protocol. Let $\Block$ denote the increment returned by the block, before the outer update. We write
\begin{equation}
\Delta_t = \Block\bigl(s_t + \gamma \odot x_0\bigr), \qquad \text{with } \lerp(u, v, g) \coloneqq (1 - g)\odot u + g \odot v.
\label{eq:block_step}
\end{equation}
Within each task and width we match the initialization of the embedding and block bit for bit by seed. Gate linear and MLP layers use default zero-centered uniform weight and bias initialization without a preset open or closed gate bias. At width 96 these modules have $78{,}336$ parameters in Sudoku, $79{,}008$ in mazes and $78{,}624$ in SAT. The respective caps are the parameter counts of \texttt{G}, namely $82{,}697$, $82{,}981$ and $82{,}306$ (Table~\ref{tab:app_params}). Several gates receive the detached feature vector $\phi_t=[H_t,1-p_{\max,t},\mathrm{disagree}_t]$ on query tokens and zeros elsewhere. Here $H_t$ is normalized Shannon entropy and $\mathrm{disagree}_t=1-\sum_c p_t(c)\,p^{\mathrm{cand}}_t(c)$ compares predictions before and after adding $\Delta_t$.

At width 96, the single-stream models read out all channels through $\LN_{96}$. The two-stream models split the state into a 32-channel answer slot $a_t$ and a 64-channel scratch stream $z_t$. They normalize the streams separately inside the block and read out only $\LN_{32}(a_t)$.
\begin{itemize}
\item \textbf{\texttt{G} (unanchored).} The candidate is $c_t=s_t+\Block(s_t)$. A linear head on $\LN_{96}(c_t)$ followed by a sigmoid produces 32 gate values per token. Channel $j$ receives gate $j\bmod 32$. The state update is $\lerp(s_t,c_t,g_t)$.
\item \textbf{\texttt{A} (anchored decay).} Adapting highway- and GRU-style gated leaky integration \citep{hochreiter1997lstm,cho2014gru,parisotto2020gtrxl} into a controlled parametric baseline, a grouped linear gate on $\LN_{96}(s_t+\Delta_t)$ uses 30 groups. Interpolating toward $(1-\sigma(\lambda))\odot s_t+\Delta_t$ gives
\begin{equation}
 s_{t+1}=(1-g_t\odot\sigma(\lambda))\odot s_t+g_t\odot\Delta_t .
\label{eq:decay}
\end{equation}
The learned channel logits $\lambda$ start at $-2$ by default. The effective attenuation of the old state depends on both $g_t$ and $\sigma(\lambda)$.
\item \textbf{\texttt{B-lin} (post-normalized, grouped gate).} We change the candidate and retain the grouped linear gate family. This model uses 29 gate groups to stay under the cap.
\begin{equation}
c_t = \LN_{96}(s_t + \Delta_t), \quad g_{t,j} = \bigl[\sigma\bigl(W_g\,\LN^{\mathrm{gate}}_{96}(s_t + \Delta_t)+b_g\bigr)\bigr]_{j\bmod 29}, \quad s_{t+1} = \lerp(s_t, c_t, g_t).
\label{eq:blin}
\end{equation}
Here $j$ is a zero-based channel index. The candidate and gate have separate normalization parameters. The Sudoku model has $82{,}694$ parameters. With 30 groups it would exceed the cap by 94. Thus the gate mapping changes as well as the candidate.
\item \textbf{\texttt{B} (post-normalized, scalar gate).} The same candidate and readout are combined with an MLP that uses the additional uncertainty features and outputs one scalar per token,
\begin{equation}
g_t = \sigma\Bigl(\MLP\bigl([\LN^{\mathrm{gate}}_{96}(s_t+\Delta_t);\, \phi_t]\bigr)\Bigr) \in (0,1)^{L\times 1}, \quad s_{t+1} = \lerp(s_t, \LN_{96}(s_t+\Delta_t), g_t),
\label{eq:b_scalar}
\end{equation}
broadcast across all 96 channels. The hidden width is 24, or 23 for SAT.
\item \textbf{\texttt{B-0} (ungated).} Setting $g_t\equiv 1$ in Equation~\eqref{eq:blin} gives the ungated update and removes $3{,}005$ parameters. Retained modules have identical initializations, and a forced-open \texttt{B-lin} matches this update in the parity check. The two trained models still differ in capacity.
\item \textbf{\texttt{Cn} (two-stream decay).} Both streams use decay candidates of the form in \texttt{A}. A scalar MLP gates $a_t$ and an eight-group linear head gates $z_t$. Both receive the separately normalized state plus update and the features $\phi_t$.
\item \textbf{\texttt{D} (normalized answer).} Starting from \texttt{Cn}, we use $\LN_{32}(a_t+\Delta^a_t)$ as the answer candidate and keep the decay candidate for scratch.
\item \textbf{\texttt{D-both} (both candidates normalized).} The scratch candidate also uses post-normalization, $\LN_{64}(z_t+\Delta^z_t)$. On SAT the commit MLP has hidden width 22 instead of 23 to meet the cap.
\item \textbf{\texttt{T} (two-stream, ungated).} Both streams take the full normalized candidate each step. The readout sees the answer slot only. Appendix~\ref{app:conflict_variant} describes a separate Sudoku control with explicit conflict features.
\end{itemize}

\subsection{Training Protocol, Evaluation Metrics, and Statistical Testing}
\label{sec:protocol}

\paragraph{Training (\texttt{deep\_bptt}).}
The primary width-96 study uses $5{,}000$ AdamW updates \citep{loshchilov2019adamw} at a constant learning rate of $10^{-3}$ (zero warmup), weight decay $0.01$, batch size 64, gradient clipping at 1.0 and \texttt{bfloat16} autocast. For a given seed we match batch and augmentation streams (\texttt{seed+1010}) and prefix draws (\texttt{seed+4040}). Each step samples uniformly from the list $(0,0,2,4,8,12,16)$, runs that many rounds $k$ without gradients, detaches the state, and differentiates through eight rounds. For query set $\mathcal{Q}$ the loss is
\begin{equation}
\begin{aligned}
\mathcal{L} &= 0.25\,\overline{\mathrm{CE}}_{k+4} + 0.75\,\overline{\mathrm{CE}}_{k+8} \\
&\quad + 0.50\,\frac{1}{|\mathcal{Q}|}\sum_{i\in\mathcal{Q}} \mathbb{I}\bigl[\hat{y}_{k+4,i}=y_i \wedge p_{k+4,i}(y_i) > 0.65\bigr]\max\bigl(0,\, \mathrm{CE}_{k+8,i} - \mathrm{sg}(\mathrm{CE}_{k+4,i})\bigr),
\end{aligned}
\label{eq:deep_bptt}
\end{equation}
where $\mathrm{sg}$ stops gradients. Because the longest training path has $16+8=24$ rounds, rollouts at rounds 64--256 test out-of-distribution depth extrapolation ($2.67\times\text{--}10.67\times$) under a fixed prefix horizon. Augmentation uses Sudoku digit relabeling, maze dihedral transforms and coordinate offsets, or SAT polarity flips, permutations and random variable slot IDs.

\paragraph{Protocol interaction.}
The Sudoku factorial (\texttt{E6}) crosses training data (\texttt{orig} or \texttt{hard30}) with fixed round-8 supervision (\texttt{loss8}) or \texttt{deep\_bptt}. This compares training protocols that differ in prefix, loss depth, intermediate supervision and penalty. Under \texttt{loss8}, adding hard puzzles gives three negative Heldout point estimates at round 64 ($-2.15\pp$ to $-0.39\pp$), all with intervals spanning zero. On \texttt{hard30}, $49.9\%\text{--}52.7\%$ of each model's own round-8 errors keep the same wrong digit through round 64.

The interaction is the effect of hard data under \texttt{deep\_bptt} minus its effect under \texttt{loss8}. On Heldout all three intervals are positive at round 32. At round 64 we estimate $+18.24\pp$ $[+12.17, +24.67]$ for \texttt{B-lin}, $+11.50\pp$ $[+5.35, +17.97]$ for \texttt{D} and $+11.31\pp$ $[-5.76, +27.17]$ for \texttt{A}. Only \texttt{B-lin} has a positive interval on LowClue at round 64 ($+8.54\pp$ $[+2.15, +15.92]$). With \texttt{orig} and \texttt{deep\_bptt}, Heldout accuracy changes by $-14.37\pp$ $[-24.88, -4.77]$ for \texttt{A} and $+6.04\pp$ $[+4.30, +7.93]$ for \texttt{B-lin} from round 24 to 64. The round-64 gap is $+26.39\pp$ $[+15.80, +37.48]$ (Appendix~\ref{app:e6_protocol}).

\paragraph{Metrics.}
$R_t$ measures correctness at round $t$. With exact verification, $V_T$ measures first-hit success through $T$. Drift $R_T-R_t$ combines gains and losses. We also report how many instances solved by round 32 are wrong at $T$, both among all instances and among early solves. Token metrics track correct-to-wrong transitions (\texttt{ruined}), any intervening error (\texttt{ever\_wrong}) and wrong-to-correct transitions (\texttt{correct}), usually relative to round 8. Success within a restart budget is a separate endpoint.

\paragraph{Paired inference.}
The main ablation combines 210 new checkpoints with archived fits and uses ten seeds per domain (17, 29, 43, 59, 71, 83, 97, 109, 127 and 139). Pairing matches initial backbones within width and data streams, subject to training nondeterminism (Appendix~\ref{app:repro}). \texttt{E9} covers Sudoku and mazes. \texttt{E9+} adds SAT. Both report all ten pairs and the seven confirmation seeds excluded from three-seed validation ranking. Width pilots use two seeds and width comparisons use five.

The Stage 3 design lock specified round 256 for long rollouts and round 64 for validation selection and width comparisons. Secondary endpoints were round 256 after selection and round 128 and drift for width. Appendix~\ref{app:posthoc} identifies three \emph{post hoc} analyses. Unless stated otherwise, brackets give pointwise $95\%$ percentile intervals from $100{,}000$ paired bootstrap draws crossing seeds and instances, without multiplicity correction. Because seed-level percentile intervals with $S\in\{5,7,10\}$ seeds are narrower than two-sided $t_{S-1}$ intervals, we report per-seed sign counts alongside intervals and document finite-seed coverage and paired Student-$t$ sensitivity checks in Appendix~\ref{app:bootstrap}. Intervals containing zero leave direction unresolved and cannot establish equivalence. Suites share models and generators, so interval counts are descriptive. Headers specify sign order.

\section{Static Channel Partitioning on Sudoku}
\label{sec:negative}

We train two width-96 models ($82{,}697$ parameters each) for $5{,}000$ steps with cross-entropy at round 8 only and test at round 32. In \texttt{split\_gate}, sigmoid gates control 32 channels and the other 64 update freely. In \texttt{full\_gate}, the same 32 gate outputs control all 96 channels, three per group. We compare repair on blanks that both models miss at round 8 and corruption on blanks both get right. Whole-board accuracy uses all 512 development puzzles.

\begin{table}[tbp]
\caption{Static mask minus full gating on Sudoku-Hard-Dev. The archived predictions use batches of 64, ten paired seeds and 512 puzzles. Cell-level denominators include only blanks where both models meet the stated round-8 condition. Intervals use 100,000 draws. The last column counts negative, zero and positive differences across seed pairs.}
\label{tab:static_split}
\begin{center}
\scriptsize
\setlength{\tabcolsep}{1.7pt}
\begin{tabular}{@{}lrrrrrr@{}}
\toprule
Outcome metric ($R_8 \to R_{32}$) & \texttt{split\_gate} & \texttt{full\_gate} & Diff.\ ($\pp$) & Seed $95\%$ CI & Crossed $95\%$ CI & Seeds ($-/0/+$) \\
\midrule
Both $R_8$ right, ever wrong $R_{9\text{--}32}$ (\texttt{ever\_wrong}) & $5.10\%$ & $5.51\%$ & $-0.40$ & $[-0.74, -0.09]$ & $[-0.86, +0.04]$ & $8 / 0 / 2$ \\
Both $R_8$ wrong, right at $R_{32}$ (\texttt{correct32}) & $27.98\%$ & $30.08\%$ & $-2.11$ & $[-3.47, -0.88]$ & $[-4.32, +0.08]$ & $8 / 0 / 2$ \\
Both $R_8$ wrong, ever right $R_{9\text{--}32}$ (\texttt{ever\_correct}) & $32.92\%$ & $35.35\%$ & $-2.43$ & $[-3.74, -1.12]$ & $[-4.61, -0.26]$ & $9 / 0 / 1$ \\
Whole puzzle solved at $R_{32}$ (\texttt{board32}) & $41.64\%$ & $43.32\%$ & $-1.68$ & $[-3.79, +0.16]$ & $[-4.71, +1.17]$ & $7 / 1 / 2$ \\
\bottomrule
\end{tabular}
\end{center}
\end{table}

The archived predictions give a round-32 gap of $-1.68\pp$ $[-4.71,+1.17]$ for split minus full gating (Table~\ref{tab:static_split}). The split model corrupts fewer initially correct cells by point estimate, but also repairs fewer errors in eight of ten seeds. The final repair gap is $-2.11\pp$ $[-4.32,+0.08]$. Its interval excludes zero only if we hold puzzles fixed. For shared errors corrected at least once over rounds 9--32, the gap is $-2.43\pp$ $[-4.61,-0.26]$. A corrected digit can be overwritten later. A board can also remain unsolved if any other blank is still wrong. We find no reliable whole-board gain for this partition on Dev.

\section{What the Two Channel Slices Encode}
\label{sec:static_autopsy}

We examine the 20 frozen checkpoints from Section~\ref{sec:negative} and three ungated \texttt{plain} checkpoints. We keep the archived batch-64 predictions for trajectory statistics. We recompute internal activations in chunks of 128 boards and run mask interventions in a single batch of 512 boards on an RTX 5070. The native intervention controls solve $41.60\%$ and $43.28\%$ for split and full gating, respectively. The corresponding archived rates are $41.64\%$ and $43.32\%$. Each intervention comparison uses its own replay control.

\begin{figure}[tbp]
\begin{center}
\includegraphics[width=\textwidth]{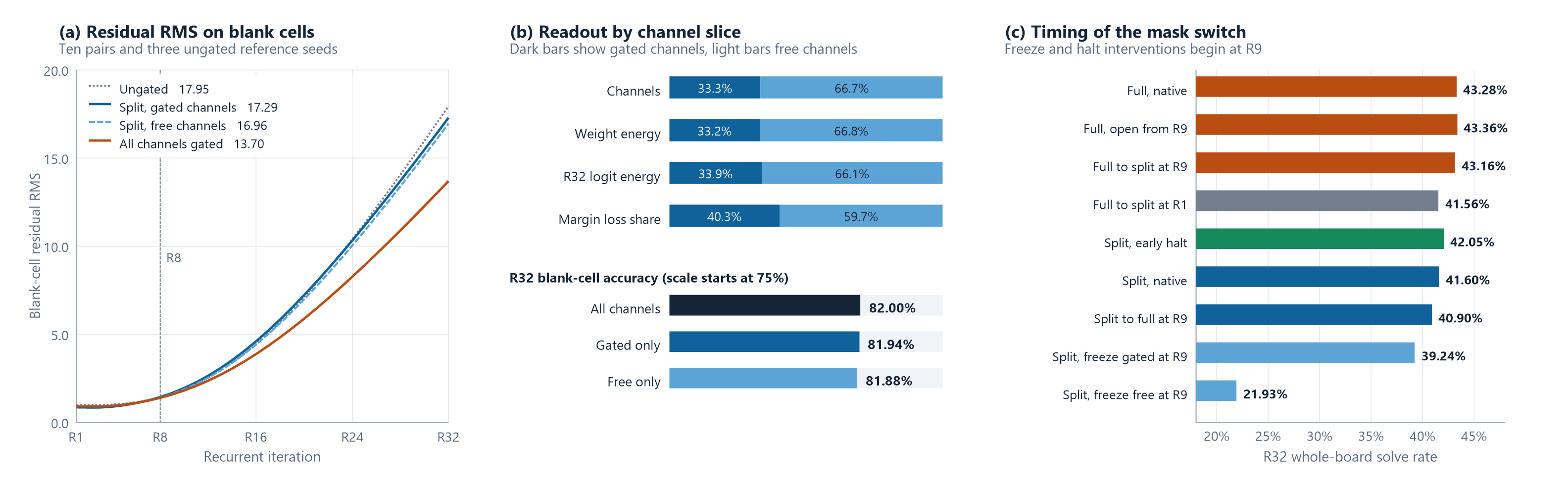}
\end{center}
\caption{Frozen-checkpoint probes on Sudoku-Hard-Dev (ten paired seeds, three for \texttt{plain}). (a) Both slices grow in root mean square (RMS) magnitude. (b) Either slice supports about $81.9\%$ blank accuracy with the frozen readout. (c) Changing the mask on the same \texttt{full\_gate} weights has a larger effect from round 1 than from round 9.}
\label{fig:static_split}
\end{figure}

\subsection{Overlapping Answer Information in the Readout}
\label{sec:subspace_redundancy}

At round 32 the readout of \texttt{split\_gate} achieves $81.94\%$ blank accuracy from the gated slice, $81.88\%$ from the free slice and $82.00\%$ from all channels (Figure~\ref{fig:static_split}b). The first slice accounts for $33.19\%$ of effective readout weight energy, close to its fraction of channels ($33.33\%$). The free slice accounts for $59.7\%$ of margin loss on blanks that change from correct to incorrect. This probe finds substantial overlap in readable answer information. Since the block mixes both slices through its learned projections, similar readout accuracy leaves open how each slice influences the next update.

\subsection{State Growth and Shared Normalization}
\label{sec:ln_dilution}

Between rounds 8 and 32 the gated slice's blank-cell RMS rises from $1.44$ to $17.29$, close to the free slice's $1.41$ to $16.96$ (Figure~\ref{fig:static_split}a). The shared readout LayerNorm couples their scales. On ruined cells, the shared denominator offsets much of the gated slice's raw margin growth. When we close only the gated slice after round 8, its RMS stays at $1.44$ while the free slice reaches about $17.0$. Whole-board accuracy falls from $41.60\%$ to $39.24\%$ ($-2.36\pp$, seed-only interval $[-3.18,-1.62]$). This decomposition describes the observed margins. It does not identify how training produced the overlapping readouts.

\subsection{Timing of Mask Changes and Late Predictions}
\label{sec:when_it_fails}

With the same \texttt{full\_gate} weights, switching to the split mask from round 9 gives $43.16\%$ and opening every gate from round 9 gives $43.36\%$, both remaining close to the native $43.28\%$ rollout. By contrast, switching to the split mask from round 1 drops accuracy to $41.56\%$, whereas applying any of the three \texttt{split\_gate} interventions plotted in Figure~\ref{fig:static_split}c---halting updates after round 8, switching to full gating at round 9, or freezing the free 64-channel slice at round 9---leaves whole-board accuracy at or below the $41.60\%$ native control. This sharp timing asymmetry implicates the early representation trajectory during rounds 1--8 rather than late-step mask geometry alone. In the archived trajectories, $99.05\%$ of split-gate blank predictions and $98.89\%$ of full-gate predictions retain the identical argmax digit across rounds 25--32, showing that near-constant output labels can coexist with continuing hidden-state growth.

The split mask thus leaves two issues open. Can limiting state growth protect a prediction? How much can we recover by changing only the late updates?

\section{When the Anchored Baseline Overwrites Answers}
\label{sec:anchored_autopsy}

\begin{figure}[tbp]
\begin{center}
\includegraphics[width=\textwidth]{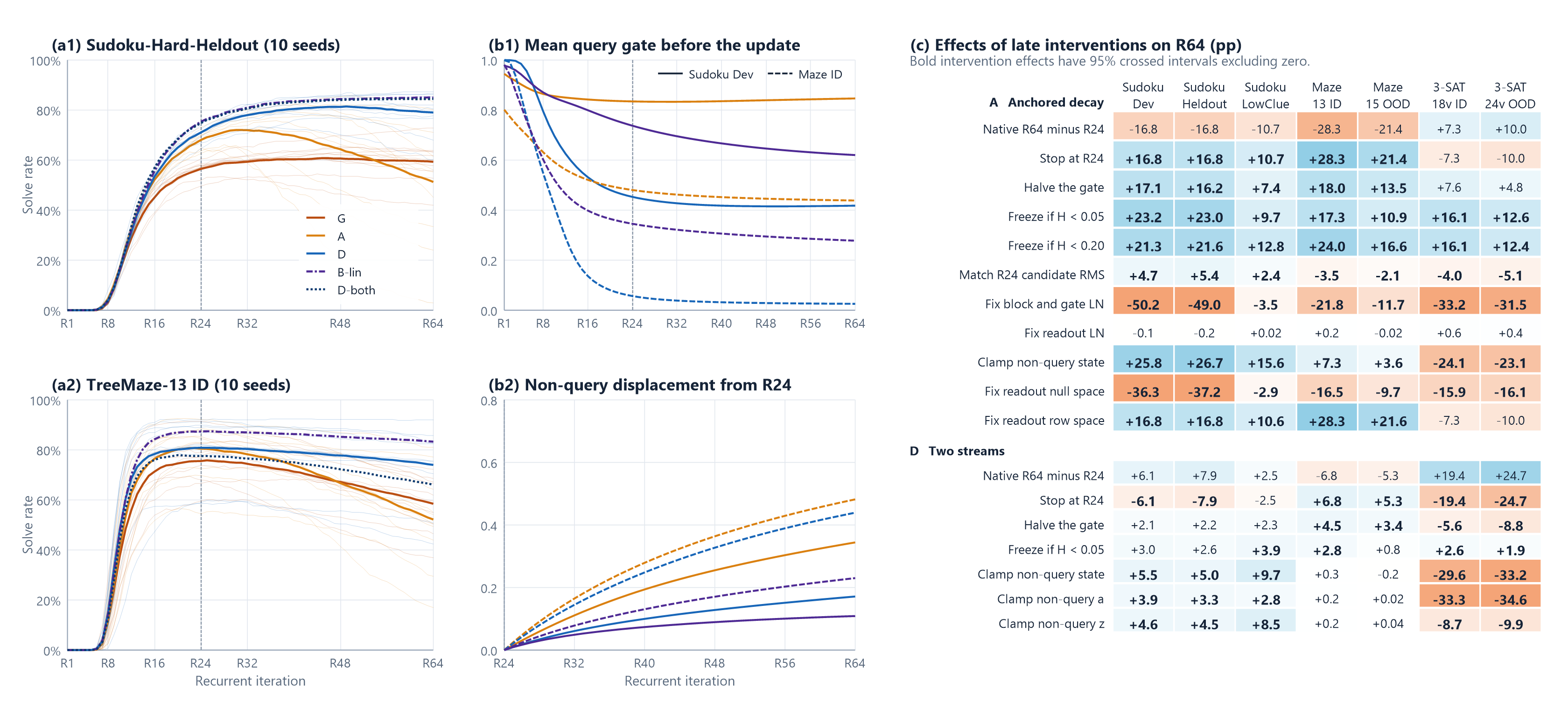}
\end{center}
\caption{Default \texttt{A} and frozen-checkpoint diagnostics (\texttt{E10}, ten seeds per task). Panels (a1, a2) show solve rates. In (b1, b2) colors identify the same models as in (a1). Lines show mean query gates and relative non-query displacement from round 24 on Dev (solid) and Maze-13 (dashed). In (c) the native rows show $R_{64}-R_{24}$. Other rows compare interventions after round 24 to the unmodified rollout at round 64.}
\label{fig:anchored_collapse}
\end{figure}

We now use input recall, learned decay and \texttt{deep\_bptt}. Under the width-96 defaults, the mean solve rate of \texttt{A} declines from round 24 to 64 on Heldout ($68.09\%\to51.27\%$), Dev ($69.02\%\to52.23\%$), LowClue ($14.32\%\to3.61\%$), Maze-13 ($80.51\%\to52.19\%$) and Maze-15 ($41.91\%\to20.51\%$). On SAT-18v ($48.20\%\to55.47\%$) and SAT-24v ($34.79\%\to44.75\%$), it shows a net increase between rounds 24 and 64, peaking near round 44 before declining to $31.60\%$ and $25.55\%$ by round 256 (Table~\ref{tab:app_r256}). These averages cover ten seeds per task (Table~\ref{tab:app_e1_dynamics} and Figure~\ref{fig:anchored_collapse}). A net decline means that more instances switch from correct to incorrect than from incorrect to correct between these two rounds. The loss of earlier solutions can be larger if the model finds new solutions in the meantime.

\subsection{State Magnitude and the Readout Margin}
\label{sec:not_norm_or_ln}

On Dev, query RMS increases from $5.24$ to $15.61$ in unanchored \texttt{G} and from $1.79$ to $1.99$ in \texttt{A}. For \texttt{A} on Heldout the change is $1.79$ to $1.98$. Locking the readout LayerNorm statistics at round 24 changes solve rates by $-0.18\pp$ to $+0.64\pp$ across seven suites. On Heldout query tokens that go from correct to incorrect, the mean true-class margin change of $-5.53$ decomposes into a readout numerator contribution of $-5.57$ and denominator contributions of $+0.01$ and $+0.03$ from the row space and null space. On Maze-13 the corresponding terms are $-8.00$, $+0.38$ and $+0.53$. The numerator dominates both examples, with larger denominator terms in the maze.

\subsection{Gate Values and Representation Drift}
\label{sec:gates_never_close}

Mean query gate values for \texttt{A} move from $0.836$ to $0.849$ on Heldout and from $0.481$ to $0.439$ on Maze-13. For \texttt{D}'s scalar answer gate the corresponding values are $0.454$ to $0.419$ and $0.057$ to $0.026$. Relative non-query state displacement from round 24 to 64 is $0.347$ and $0.482$ for \texttt{A} (on the Dev trajectories plotted in Figure~\ref{fig:anchored_collapse}b1,b2, \texttt{A} and \texttt{D} move from $0.835$ to $0.847$ and $0.453$ to $0.418$, with non-query displacement $0.344$ for \texttt{A}). Across ten seeds, the rank correlation of \texttt{A}'s round-24 gate mean with $R_{64}-R_{24}$ is $-0.47$ on Heldout and $-0.31$ on Maze-13. These associations alone do not separate the effect of update size from that of token selection.

\subsection{Interventions After Round 24}
\label{sec:zero_retrain_surgery}

We keep the first 24 rounds of default \texttt{A} fixed and intervene from round 25 through 64. Table~\ref{tab:app_e10_iv} reports changes from the native continuation alongside pointwise $95\%$ crossed intervals for all seven suites; Figure~\ref{fig:anchored_collapse}c also displays the near-stopping discriminative row-space freeze ($+16.78\pp$ $[+3.95,+30.80]$ on Heldout) and parallel controls on \texttt{D}.
\begin{itemize}
\item \textbf{Limit query updates.} Freezing query tokens when their normalized entropy is below $0.05$ raises Heldout accuracy from $51.27\%$ to $74.32\%$, a change of $+23.05\pp$ $[+12.44,+34.45]$. Halving all gate values gives $+16.15\pp$ $[+9.84,+22.60]$. Both changes reduce late rewriting.
\item \textbf{Hold non-query states fixed.} Clamping clues at their round-24 states gives $+26.74\pp$ $[+16.58,+37.77]$ on Heldout. Clamping clause states reduces the two SAT solve rates by $24.1$ and $23.1\pp$. The effect depends on which task information the tokens carry.
\item \textbf{Change the state geometry.} Rescaling the candidate to its round-24 RMS gives $+5.35\pp$ on Heldout. Locking block and gate normalization statistics gives $-49.04\pp$. Freezing the readout null space gives $-37.19\pp$ $[-46.82,-26.41]$. This intervention disrupts computation but cannot establish a unique memory function for those directions.
\end{itemize}
\paragraph{Post hoc comparison with stopping and uniform damping.}
Returning the round-24 answer requires no verifier; relative to that stopping control, low-entropy freezing loses $10.98$ and $10.49\pp$ on Maze-13 and Maze-15 (negative in all ten seed pairs on each suite), whereas on SAT-18v and SAT-24v it gains $23.40$ and $22.58\pp$ over stopping and $8.55$ and $7.81\pp$ over uniform gate halving (Table~\ref{tab:post_freeze}). For Sudoku, where seed-level intervention summaries were archived (Table~\ref{tab:app_e10_iv}), Heldout round-64 accuracy under low-entropy freezing ($74.32\%$) exceeds stopping ($68.09\%$) by $+6.23\pp$ across nine of ten seeds (seed-only $95\%$ CI $[+3.40,+8.83]$; paired $t$-interval $[+2.90,+9.56]$) and exceeds uniform gate halving ($67.42\%$) by $+6.89\pp$ with split seed signs ($5/10$ positive; seed-only CI $[+1.02,+13.91]$, $t$-interval $[-1.03,+14.82]$), suggesting that continued post-horizon iterations aid repair on Sudoku and 3-SAT whereas mazes favor early stopping.

\section{Architecture Comparisons Across Tasks and Depths}
\label{sec:minimal_fix}

\subsection{Nine Variants Under Shared Defaults}
\label{sec:main_results}

Tables~\ref{tab:main_r64} and~\ref{tab:five_factor} compare nine models under the same width-96 protocol. These contrasts address different design choices. Several change more than one module. We first describe the rankings under shared defaults and then ask how far they extend.

\begin{table}[tbp]
\caption{Whole-instance solve rates at round 64 under width-96 defaults. Each pair of rows gives the mean percentage across ten seeds and the cross-seed SD in parentheses. Bold marks the largest mean. Hard-Dev is a development set. Models share a backbone initialization and parameter cap within each task and seed.}
\label{tab:main_r64}
\begin{center}
\small
\setlength{\tabcolsep}{5.0pt}
\begin{tabular}{@{}lrrrrrrrrr@{}}
\toprule
Suite & \texttt{G} & \texttt{A} & \texttt{B} & \textbf{\texttt{B-lin}} & \texttt{B-0} & \texttt{Cn} & \texttt{D} & \texttt{D-both} & \texttt{T} \\
\midrule
Hard-Heldout & $59.34$ & $51.27$ & $81.04$ & $\mathbf{85.02}$ & $83.67$ & $74.71$ & $79.04$ & $84.45$ & $82.32$ \\
 & {\scriptsize$(8.2)$} & {\scriptsize$(25.4)$} & {\scriptsize$(10.0)$} & {\scriptsize$(3.5)$} & {\scriptsize$(3.0)$} & {\scriptsize$(17.2)$} & {\scriptsize$(8.9)$} & {\scriptsize$(4.1)$} & {\scriptsize$(3.7)$} \\
Hard-Dev & $60.76$ & $52.23$ & $81.80$ & $\mathbf{86.29}$ & $84.41$ & $76.43$ & $79.38$ & $84.79$ & $82.54$ \\
 & {\scriptsize$(8.6)$} & {\scriptsize$(25.1)$} & {\scriptsize$(8.4)$} & {\scriptsize$(2.7)$} & {\scriptsize$(2.6)$} & {\scriptsize$(16.3)$} & {\scriptsize$(9.4)$} & {\scriptsize$(3.5)$} & {\scriptsize$(3.1)$} \\
LowClue & $4.24$ & $3.61$ & $37.01$ & $43.44$ & $41.95$ & $21.62$ & $18.48$ & $\mathbf{44.61}$ & $40.92$ \\
 & {\scriptsize$(5.1)$} & {\scriptsize$(6.3)$} & {\scriptsize$(12.9)$} & {\scriptsize$(4.7)$} & {\scriptsize$(8.6)$} & {\scriptsize$(16.4)$} & {\scriptsize$(18.3)$} & {\scriptsize$(7.8)$} & {\scriptsize$(8.3)$} \\
Original & $98.54$ & $91.58$ & $97.34$ & $99.36$ & $\mathbf{99.51}$ & $97.40$ & $98.46$ & $98.69$ & $99.06$ \\
 & {\scriptsize$(0.8)$} & {\scriptsize$(9.4)$} & {\scriptsize$(6.4)$} & {\scriptsize$(0.8)$} & {\scriptsize$(0.3)$} & {\scriptsize$(6.0)$} & {\scriptsize$(2.9)$} & {\scriptsize$(1.4)$} & {\scriptsize$(1.2)$} \\
\midrule
Maze-13 (ID) & $58.48$ & $52.19$ & $57.29$ & $\mathbf{83.30}$ & $51.15$ & $70.94$ & $74.02$ & $66.07$ & $52.62$ \\
 & {\scriptsize$(11.2)$} & {\scriptsize$(19.6)$} & {\scriptsize$(24.6)$} & {\scriptsize$(6.5)$} & {\scriptsize$(22.0)$} & {\scriptsize$(10.9)$} & {\scriptsize$(15.8)$} & {\scriptsize$(25.7)$} & {\scriptsize$(25.6)$} \\
Maze-15 (OOD) & $21.66$ & $20.51$ & $17.46$ & $\mathbf{36.13}$ & $22.85$ & $28.93$ & $31.33$ & $32.07$ & $24.02$ \\
 & {\scriptsize$(8.4)$} & {\scriptsize$(12.2)$} & {\scriptsize$(10.6)$} & {\scriptsize$(9.5)$} & {\scriptsize$(13.3)$} & {\scriptsize$(9.0)$} & {\scriptsize$(13.3)$} & {\scriptsize$(17.1)$} & {\scriptsize$(16.6)$} \\
\midrule
SAT-18v (ID) & $56.74$ & $55.47$ & $72.34$ & $\mathbf{84.22}$ & $73.79$ & $64.36$ & $76.09$ & $75.66$ & $75.45$ \\
 & {\scriptsize$(4.3)$} & {\scriptsize$(19.8)$} & {\scriptsize$(7.1)$} & {\scriptsize$(6.0)$} & {\scriptsize$(7.3)$} & {\scriptsize$(16.6)$} & {\scriptsize$(7.1)$} & {\scriptsize$(7.5)$} & {\scriptsize$(5.9)$} \\
SAT-24v (OOD) & $41.72$ & $44.75$ & $60.96$ & $\mathbf{72.99}$ & $62.85$ & $51.64$ & $64.02$ & $63.03$ & $63.09$ \\
 & {\scriptsize$(4.7)$} & {\scriptsize$(15.9)$} & {\scriptsize$(7.5)$} & {\scriptsize$(5.5)$} & {\scriptsize$(6.9)$} & {\scriptsize$(15.1)$} & {\scriptsize$(6.8)$} & {\scriptsize$(7.5)$} & {\scriptsize$(5.9)$} \\
\bottomrule
\end{tabular}
\end{center}
\end{table}

\begin{table}[tbp]
\caption{Paired round-64 differences in percentage points under width-96 defaults. Each second row gives the design being compared and the pointwise $95\%$ crossed intervals over ten seeds and 512 instances. A star marks exclusion of zero. Appendix~\ref{app:e1_tables} adds Hard-Dev and Original.}
\label{tab:five_factor}
\begin{center}
\footnotesize
\setlength{\tabcolsep}{4.5pt}
\begin{tabular}{@{}lrrrrrr@{}}
\toprule
Contrast & \texttt{Heldout} & \texttt{LowClue} & \texttt{Maze-13} & \texttt{Maze-15} & \texttt{SAT-18v} & \texttt{SAT-24v} \\
\midrule
\texttt{B-lin} $-$ \texttt{A} & $\mathbf{+33.8^*}$ & $\mathbf{+39.8^*}$ & $\mathbf{+31.1^*}$ & $\mathbf{+15.6^*}$ & $\mathbf{+28.7^*}$ & $\mathbf{+28.2^*}$ \\
{\scriptsize Candidate and groups} & {\scriptsize $[+19.3,+49.0]$} & {\scriptsize $[+34.8,+44.3]$} & {\scriptsize $[+17.6,+45.1]$} & {\scriptsize $[+5.5,+25.5]$} & {\scriptsize $[+15.7,+43.3]$} & {\scriptsize $[+17.3,+40.8]$} \\
\texttt{D} $-$ \texttt{B-lin} & $\mathbf{-6.0^*}$ & $\mathbf{-25.0^*}$ & $-9.3$ & $-4.8$ & $\mathbf{-8.1^*}$ & $\mathbf{-9.0^*}$ \\
{\scriptsize Stream design} & {\scriptsize $[-11.4,-1.1]$} & {\scriptsize $[-34.1,-15.3]$} & {\scriptsize $[-21.0,+0.6]$} & {\scriptsize $[-12.9,+2.2]$} & {\scriptsize $[-14.1,-2.6]$} & {\scriptsize $[-15.0,-3.2]$} \\
\midrule
\texttt{B-lin} $-$ \texttt{B} & $+4.0$ & $+6.4$ & $\mathbf{+26.0^*}$ & $\mathbf{+18.7^*}$ & $\mathbf{+11.9^*}$ & $\mathbf{+12.0^*}$ \\
{\scriptsize Gate design} & {\scriptsize $[-1.7,+11.3]$} & {\scriptsize $[-0.2,+13.9]$} & {\scriptsize $[+14.3,+39.8]$} & {\scriptsize $[+11.2,+26.3]$} & {\scriptsize $[+5.9,+17.8]$} & {\scriptsize $[+5.9,+18.2]$} \\
\texttt{B-lin} $-$ \texttt{B-0} & $+1.3$ & $+1.5$ & $\mathbf{+32.1^*}$ & $\mathbf{+13.3^*}$ & $\mathbf{+10.4^*}$ & $\mathbf{+10.1^*}$ \\
{\scriptsize Grouped gate} & {\scriptsize $[-1.9,+4.7]$} & {\scriptsize $[-4.0,+7.7]$} & {\scriptsize $[+22.4,+43.9]$} & {\scriptsize $[+4.0,+23.3]$} & {\scriptsize $[+5.6,+15.6]$} & {\scriptsize $[+5.1,+15.5]$} \\
\texttt{B} $-$ \texttt{B-0} & $-2.6$ & $-4.9$ & $+6.1$ & $-5.4$ & $-1.4$ & $-1.9$ \\
{\scriptsize Scalar gate} & {\scriptsize $[-8.2,+1.9]$} & {\scriptsize $[-12.2,+1.4]$} & {\scriptsize $[-10.1,+18.0]$} & {\scriptsize $[-12.2,+1.0]$} & {\scriptsize $[-8.3,+6.4]$} & {\scriptsize $[-8.7,+5.9]$} \\
\midrule
\texttt{D} $-$ \texttt{B} & $-2.0$ & $\mathbf{-18.5^*}$ & $\mathbf{+16.7^*}$ & $\mathbf{+13.9^*}$ & $+3.8$ & $+3.1$ \\
{\scriptsize Scalar gates} & {\scriptsize $[-8.8,+4.9]$} & {\scriptsize $[-28.7,-8.5]$} & {\scriptsize $[+2.3,+30.7]$} & {\scriptsize $[+5.9,+21.7]$} & {\scriptsize $[-2.4,+10.0]$} & {\scriptsize $[-2.7,+8.6]$} \\
\texttt{D-both} $-$ \texttt{D} & $\mathbf{+5.4^*}$ & $\mathbf{+26.1^*}$ & $-7.9$ & $+0.7$ & $-0.4$ & $-1.0$ \\
{\scriptsize Scratch and SAT head} & {\scriptsize $[+0.4,+10.9]$} & {\scriptsize $[+16.0,+36.1]$} & {\scriptsize $[-24.6,+5.7]$} & {\scriptsize $[-12.3,+12.8]$} & {\scriptsize $[-5.3,+4.0]$} & {\scriptsize $[-7.5,+4.7]$} \\
\texttt{D-both} $-$ \texttt{T} & $+2.1$ & $+3.7$ & $+13.5$ & $+8.0$ & $+0.2$ & $-0.1$ \\
{\scriptsize Two-stream gates} & {\scriptsize $[-2.1,+6.5]$} & {\scriptsize $[-1.5,+8.7]$} & {\scriptsize $[-5.9,+32.7]$} & {\scriptsize $[-7.7,+22.7]$} & {\scriptsize $[-6.0,+6.5]$} & {\scriptsize $[-6.7,+6.6]$} \\
\midrule
\texttt{T} $-$ \texttt{B-0} & $-1.3$ & $-1.0$ & $+1.5$ & $+1.2$ & $+1.7$ & $+0.2$ \\
{\scriptsize Ungated streams} & {\scriptsize $[-3.7,+0.9]$} & {\scriptsize $[-4.8,+2.7]$} & {\scriptsize $[-14.2,+19.3]$} & {\scriptsize $[-9.4,+12.3]$} & {\scriptsize $[-3.9,+7.1]$} & {\scriptsize $[-5.5,+5.8]$} \\
\texttt{D-both} $-$ \texttt{B-lin} & $-0.6$ & $+1.2$ & $\mathbf{-17.2^*}$ & $-4.1$ & $\mathbf{-8.6^*}$ & $\mathbf{-10.0^*}$ \\
{\scriptsize Stream design} & {\scriptsize $[-4.4,+2.6]$} & {\scriptsize $[-4.9,+7.1]$} & {\scriptsize $[-33.1,-2.4]$} & {\scriptsize $[-17.1,+9.1]$} & {\scriptsize $[-13.6,-4.0]$} & {\scriptsize $[-15.6,-4.7]$} \\
\bottomrule
\end{tabular}
\end{center}
\end{table}

\clearpage
\subsection{What the Paired Contrasts Establish}
\label{sec:five_factors}

\paragraph{Grouped linear gates with different candidates.}
At round 64, \texttt{B-lin} exceeds default \texttt{A} by $+7.8$ to $+39.8\pp$ across the eight suites. All eight pointwise intervals are positive. The gap on Heldout is $+33.8\pp$ with ten positive seed pairs. \texttt{B-lin} has the highest mean on six suites. The advantages of the other two leaders are uncertain, at $+0.16\pp$ $[-0.41,+0.86]$ for \texttt{B-0} on Original and $+1.17\pp$ $[-4.88,+7.07]$ for \texttt{D-both} on LowClue. The single-stream post-normalized candidate is effective under these defaults without a decay hyperparameter. The change from 30 to 29 gate groups precludes attributing the entire difference to the candidate.

\begin{figure}[tbp]
\begin{center}
\includegraphics[width=\textwidth]{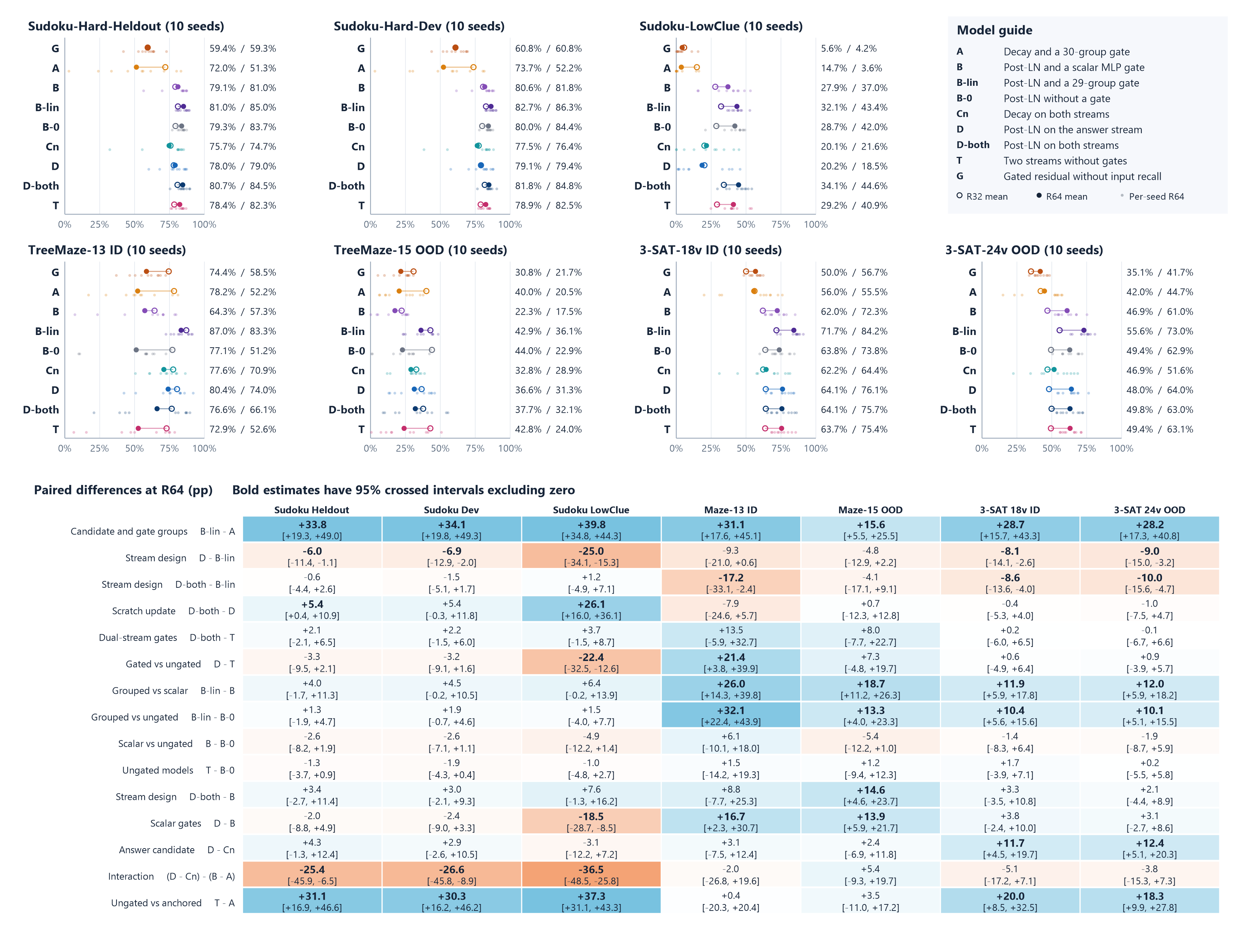}
\end{center}
\caption{Width-96 ablation with ten paired seeds per task. Seven suites are shown, omitting the easier Sudoku-Original. The upper panels connect round-32 means (open) to round-64 means (filled), with translucent points for individual round-64 scores. The heatmap shows round-64 paired differences and pointwise $95\%$ crossed intervals in pp.}
\label{fig:e1_ablation}
\end{figure}

\paragraph{Single and dual streams.}
A single stream can achieve high accuracy on these tasks (Figure~\ref{fig:e1_ablation}). For $\texttt{D}-\texttt{B-lin}$ five round-64 intervals are negative and three include zero. For $\texttt{D-both}-\texttt{B-lin}$ the intervals are negative on Maze-13 and both SAT suites. Relative to scalar-gated \texttt{B}, \texttt{D} gains $16.7$ and $13.9\pp$ on the mazes but loses $18.5\pp$ on LowClue. Figure~\ref{fig:e1_ablation} also displays five auxiliary contrasts involving unnormalized two-stream \texttt{Cn} (Table~\ref{tab:main_r64}): normalizing the answer candidate ($\texttt{D}-\texttt{Cn}$) adds $+11.7$ and $+12.4\pp$ on the two SAT suites, while the $2\times 2$ normalization-by-stream interaction $(\texttt{D}-\texttt{Cn})-(\texttt{B}-\texttt{A})$ is negative on Sudoku ($-25.4$ to $-36.5\pp$) because \texttt{Cn} degrades less severely than single-stream \texttt{A}; the remaining rows compare $\texttt{D}-\texttt{T}$, $\texttt{D-both}-\texttt{B}$, and $\texttt{T}-\texttt{A}$. These are comparisons of complete architectures. They change the state partition, normalization, readout and update rules together. They cannot identify the separate contribution of hiding scratch channels from the readout. Testing isolation alone would require fixing both state updates and varying only which channels a matched readout can see.

\paragraph{Grouped, scalar and ungated updates.}
For $\texttt{B-lin}-\texttt{B-0}$ the four Sudoku intervals include zero. The corresponding differences on Maze-13, Maze-15, SAT-18v and SAT-24v are $+32.1$, $+13.3$, $+10.4$ and $+10.1\pp$, each with a positive interval. The ungated model has $3{,}005$ fewer parameters even though its retained modules start identically. Its gaps to \texttt{A} on the two mazes are $-1.0\pp$ $[-20.6, +18.7]$ and $+2.3\pp$ $[-9.5, +14.0]$. The scalar gate in \texttt{B} does not reproduce the four gains over \texttt{B-0}. All eight $\texttt{B}-\texttt{B-0}$ intervals include zero. Comparing \texttt{B} with \texttt{B-lin} changes head type and input features as well as output dimension.

\paragraph{Scratch normalization.}
The $\texttt{D-both}-\texttt{D}$ difference is $+5.4\pp$ on Heldout and $+26.1\pp$ on LowClue, both with positive intervals, while the Dev estimate is $+5.4\pp$ $[-0.3,+11.8]$. Across the ten sampled seeds, the worst-seed solve rate rises from $60.2\%$ to $75.4\%$ on Heldout and from $1.4\%$ to $29.5\%$ on LowClue, whereas all maze and SAT intervals include zero (with the SAT contrast also reducing the commit head's hidden width from 23 to 22 to meet the cap).

\paragraph{Loss of earlier solutions.}
The eight $\texttt{T}-\texttt{B-0}$ round-64 intervals include zero. On Maze-13, \texttt{B-0} goes from $84.94\%$ at round 24 to $51.15\%$ at round 64. The two-stream \texttt{T} goes from $80.04\%$ to $52.62\%$. Instances solved by round 32 but wrong at round 64 account for $41.50\%$ and $35.90\%$ of \emph{all} instances for these two models, compared with $8.32\%$ for \texttt{B-lin} and $11.48\%$ for \texttt{D}.

\subsection{Clue Updates and Finite Perturbations}
\label{sec:geometry}

Two frozen-checkpoint probes use ten seeds per task (Appendix~\ref{app:e10_tables}).

\paragraph{Clue-state intervention.}
Fixing only the scratch channels of \texttt{D}'s Sudoku clues at round 24 improves $R_{64}$ by $4.53\pp$ on Heldout, $4.55\pp$ on Dev and $8.50\pp$ on LowClue. The analogous \texttt{D-both} estimates range from $-0.21$ to $+0.68\pp$, with intervals spanning zero. For \texttt{D} on SAT, fixing only clause scratch costs $8.7$ and $9.9\pp$, while fixing both clause streams costs $29.6$ and $33.2\pp$. The corresponding maze estimates have magnitude at most $0.3\pp$. These probes show that the value of late non-query updates depends on the task.

\paragraph{One-step perturbation gain.}
The probe measures alignment and relative step size on query tokens, and perturbation gain over the entire state (evaluated in FP32, whereas inference rollouts use \texttt{bfloat16}). Query means span rounds 24--64. Perturbation gains use rounds 24, 32, 48 and 64. On Dev the query cosines between state and block increment are $0.976$ for \texttt{A} and $0.987$ for \texttt{B-lin}, with relative increment norms $0.172$ and $1.079$. For random and radial perturbations of relative magnitude $0.01$ in FP32, the two mean gains are $0.901$ and $0.867$ in \texttt{A}, and $0.782$ and $0.467$ in \texttt{B-lin}. On Maze-13, \texttt{T} and \texttt{B-0} have low random gains ($0.521$ and $0.525$) but lose $44.3\%$ and $46.2\%$ of their earlier solutions by round 64 under the probe's conditional metric. Finite perturbation gains provide neither a Jacobian spectrum nor a guarantee of convergence.

\subsection{How Selection, Depth and Width Change the Ranking}
\label{sec:scope_boundaries}

To distinguish hyperparameter-selected configurations from statistical significance markers, we write single stars ($\texttt{A}^*,\texttt{B-lin}^*$) for validation-$R_{64}$ winners of the earlier two-domain search (\texttt{E9}) and double stars ($\texttt{A}^{**},\texttt{B-lin}^{**}$) for winners of the expanded three-domain search (\texttt{E9+}). In both searches, the seven confirmation seeds were excluded from three-seed validation ranking, though they overlap the ten-seed cohort used in earlier experiments; all intervals below condition on the selected configurations.

\paragraph{An earlier, narrower grid.}
In \texttt{E9}, Sudoku validation favored $\lambda_0=-1$ for $\texttt{A}^*$, raising its learned mean $\sigma(\lambda)$ from $0.171$ to $0.320$. \texttt{B-lin} retained its default settings. The $\texttt{B-lin}^*-\texttt{A}^*$ gap at round 64 was $+5.12\pp$ on Heldout ($85.02\%$ vs.\ $79.90\%$, $[-0.27, +11.45]$) and $+18.16\pp$ on LowClue ($43.44\%$ vs.\ $25.27\%$, $[+8.79, +28.03]$). Early solutions lost by round 64 on Heldout accounted for $5.33\%$ vs.\ $0.84\%$ of all seed--board observations for $\texttt{A}^*$ and $\texttt{B-lin}^*$, respectively. In mazes the earlier winners both used learning rate $0.003$. $\texttt{A}^*$ at seed 59 and $\texttt{B-lin}^*$ at seed 97 solved zero instances at round 64. The ID and OOD drifts from round 24 were $-10.82\pp$ and $-14.69\pp$ for $\texttt{A}^*$ and $-6.46\pp$ and $-10.51\pp$ for $\texttt{B-lin}^*$ (Appendix~\ref{app:e9_hparam}).

\paragraph{Beyond round 64.}
The long-rollout study covers 800 model--seed--suite trajectories. Round 256 is $10.67$ times the longest training path and $32$ times the gradient window. On Heldout, default \texttt{A} falls to $7.34\%$ ($R_{256}-R_{64}=-43.93\pp$ $[-57.46,-30.08]$). The earlier $\texttt{A}^*$ falls to $72.34\%$ ($-7.56\pp$ $[-11.70,-3.77]$), while \texttt{B-lin} reaches $84.06\%$ ($-0.96\pp$ $[-2.71,+0.57]$). On Maze-13 and Maze-15, default \texttt{B-lin} loses $33.95$ and $22.81\pp$ from round 64 to 256. Among mazes it solved by round 32, $46.55\%$ and $75.70\%$ are incorrect at round 256 (Tables~\ref{tab:app_r256} and~\ref{tab:app_r256_loss}).

\begin{figure}[tbp]
\centering
\includegraphics[width=\textwidth]{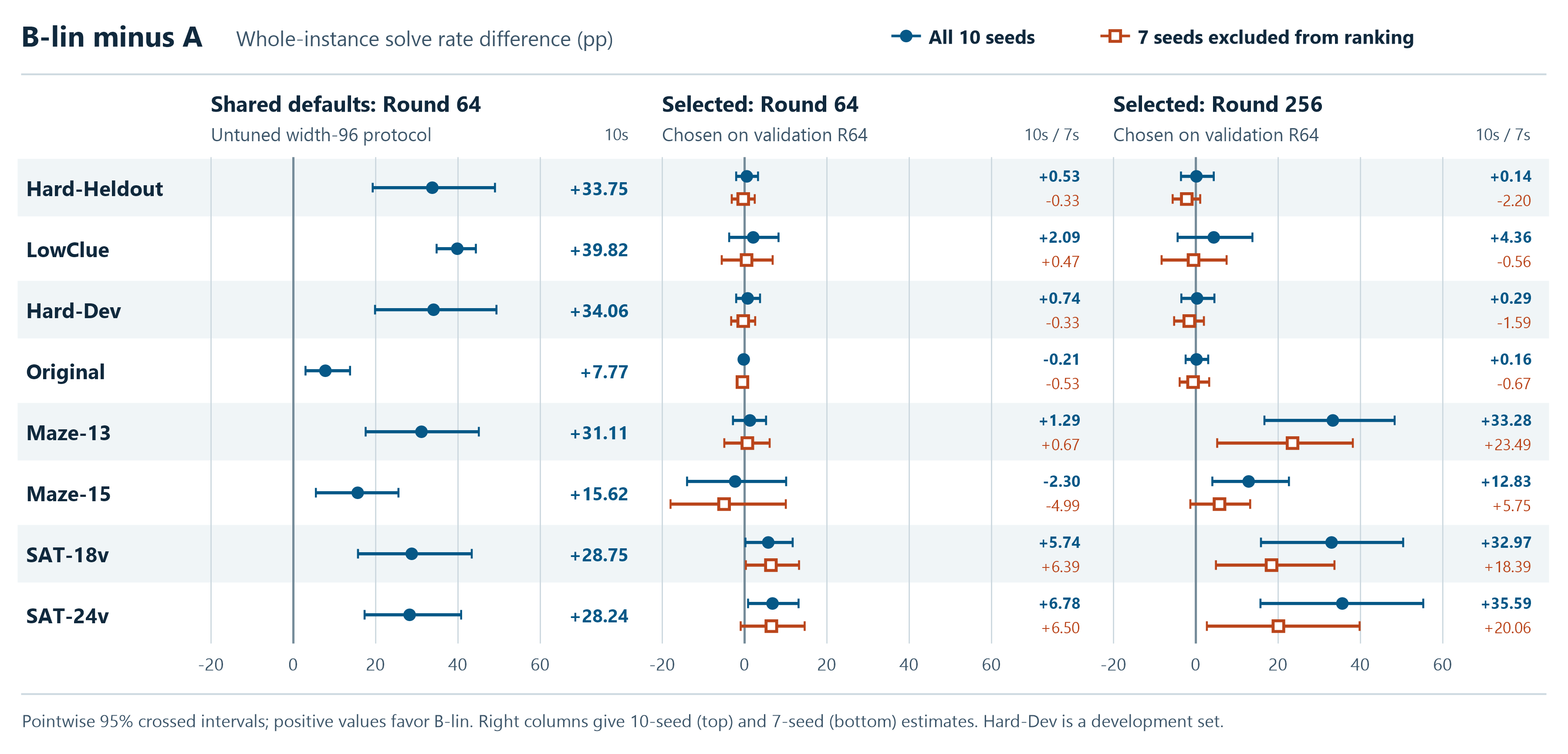}
\caption{Paired solve-rate gaps for \texttt{B-lin} minus \texttt{A} at width 96 under shared defaults (left) and after validation-$R_{64}$ selection evaluated at round 64 (center) and secondary round 256 (right). Filled circles and top numbers report all ten paired seeds; open squares and bottom numbers report the seven seeds excluded from validation ranking. Whiskers show pointwise $95\%$ crossed intervals conditional on the selected configurations.}
\label{fig:selection}
\end{figure}

\paragraph{Extended validation search.}
Each \texttt{E9+} configuration uses 256 independent validation instances and 768 seed--instance observations. Both architectures share learning-rate and anchor grids. The extra decay sweep gives \texttt{A} more candidates (Figure~\ref{fig:selection}, Table~\ref{tab:app_e9p_confirm}).

\paragraph{Sudoku.}
The expanded search selects $\lambda_0=0$ for $\texttt{A}^{**}$. Its mean $\sigma(\lambda)$ is $0.530$, a decay coefficient whose effect also depends on the gate (Equation~\eqref{eq:decay}). On Heldout the model solves $73.14\%$, $84.49\%$ and $83.93\%$ at rounds 24, 64 and 256. At round 64 the $\texttt{B-lin}^{**}-\texttt{A}^{**}$ difference is $+0.53\pp$ $[-2.05,+3.26]$ on Heldout and $+2.09\pp$ $[-3.75,+8.24]$ on LowClue. On Heldout mean query gates are $0.629$ for $\texttt{A}^{**}$ and $0.626$ for $\texttt{B-lin}^{**}$ ($0.6294$ vs.\ $0.6255$ across ten seeds, distinct from the three-seed validation mean $0.6290$ in Table~\ref{tab:app_e9p_sweep}). Among instances solved by round 32, $0.71\%$ and $1.03\%$, respectively, are wrong at round 64. The round-256 Heldout gap is $+0.14\pp$ $[-3.61,+4.36]$. Both configurations lose some accuracy on Original by round 256.

\paragraph{Mazes.}
The selected $(\mathrm{lr},\gamma_0,\lambda_0)$ for $\texttt{A}^{**}$ is $(0.003,0.05,-1)$. The selected $(\mathrm{lr},\gamma_0)$ for $\texttt{B-lin}^{**}$ is $(0.002,0.15)$. Neither has a zero-solve seed at round 64 in this sample. The ten-seed round-64 gaps are $+1.29\pp$ $[-2.83,+5.21]$ on Maze-13 and $-2.30\pp$ $[-13.98,+10.10]$ on Maze-15. At round 256 the gaps are $+33.28\pp$ $[+16.66,+48.30]$ and $+12.83\pp$ $[+4.00,+22.62]$. In the seven confirmation seeds the ID gap is $+23.49\pp$ $[+5.19,+38.14]$ and the OOD gap is unresolved at $+5.75\pp$ $[-1.34,+13.20]$.

\paragraph{Post hoc maze analysis.}
Both selected models degrade. On Maze-13 and Maze-15, $\texttt{B-lin}^{**}$ loses $24.55$ and $25.86\pp$ from round 64 to 256, compared with $56.54$ and $41.00\pp$ for $\texttt{A}^{**}$. The ten-seed drift gaps favor $\texttt{B-lin}^{**}$ by $+31.99$ and $+15.14\pp$. Both $V_{256}$ estimates favor $\texttt{A}^{**}$ numerically, with intervals spanning zero (Table~\ref{tab:post_depth}).

\paragraph{3-SAT.}
With $\lambda_0=0$ for $\texttt{A}^{**}$, the ten-seed gaps at round 64 are $+5.74\pp$ $[+0.20,+11.68]$ on SAT-18v and $+6.78\pp$ $[+0.84,+13.11]$ on SAT-24v (each positive in seven of ten seeds, though two-sided paired $t$-intervals $[-0.93,+12.41]$ and $[-0.22,+13.78]$ span zero; Appendix~\ref{app:bootstrap}). In the seven confirmation seeds these become $+6.39\pp$ $[+0.31,+13.23]$ and $+6.50\pp$ $[-0.95,+14.59]$. At round 256 the gaps are positive on both suites in both seed sets (and under ten-seed paired $t$-intervals). The ten-seed differences are $+32.97\pp$ $[+15.82,+50.37]$ and $+35.59\pp$ $[+15.70,+55.25]$. The models were selected for round 64.

\begin{table}[tbp]
\caption{Width study under a shared training budget. Each triple counts intervals above zero, containing zero or below zero across eight related suites, including the development set. Compare widths using the same five paired seeds. The final row gives the width-96 reference for all ten seeds, which include those five pairs. Tables~\ref{tab:app_e11_contrasts} and~\ref{tab:app_e11_r128} give the individual contrasts.}
\label{tab:scope_e11}
\begin{center}
\small
\setlength{\tabcolsep}{5.0pt}
\begin{tabular}{@{}rrrcccc@{}}
\toprule
Round & Width & Seeds & $\texttt{B-lin}-\texttt{A}$ & $\texttt{B-lin}-\texttt{A}_{-1}$ & $\texttt{B-lin}-\texttt{B-0}$ & $\texttt{D-both}-\texttt{B-lin}$ \\
\midrule
% BEGIN SCOPE COUNTS
$64$ & $96$ & $5$ & $8/0/0$ & $7/1/0$ & $3/5/0$ & $0/5/3$ \\
$64$ & $192$ & $5$ & $3/5/0$ & $0/8/0$ & $0/8/0$ & $0/7/1$ \\
$64$ & $256$ & $5$ & $4/2/2$ & $0/8/0$ & $0/7/1$ & $0/6/2$ \\
\midrule
$128$ & $96$ & $5$ & $8/0/0$ & $7/1/0$ & $2/6/0$ & $0/6/2$ \\
$128$ & $192$ & $5$ & $6/2/0$ & $1/7/0$ & $0/8/0$ & $0/8/0$ \\
$128$ & $256$ & $5$ & $5/1/2$ & $3/5/0$ & $0/6/2$ & $2/4/2$ \\
\midrule
$64$ & $96$ & $10$ & $8/0/0$ & $5/3/0$ & $4/4/0$ & $0/5/3$ \\
% END SCOPE COUNTS
\bottomrule
\end{tabular}
\end{center}
\end{table}

\subsection{Matched Comparisons Across Three Widths}
\label{sec:width}
The width study (\texttt{E11}) uses the same five seeds $(17,29,43,59,71)$ at widths 96, 192 and 256. All six wider task--width pilots chose the shared learning rate $0.001$ (Appendix~\ref{app:e11_scale}). Here $\texttt{A}_{-1}$ changes the decay initialization to $-1$ at that shared rate. It is distinct from the validation winner $\texttt{A}^{**}$.

\paragraph{Two streams and the evaluation horizon.}
At round 64, six of the 24 matched $\texttt{D-both}-\texttt{B-lin}$ estimates are positive. No interval lies above zero, 18 include zero and six lie below zero (Table~\ref{tab:scope_e11}). At width 256 the two maze estimates are $-40.90$ and $-29.10\pp$. At the prespecified secondary round 128, width-256 \texttt{D-both} leads on Heldout by $+3.98\pp$ $[+0.47,+8.12]$ and on Original by $+2.38\pp$ $[+0.59,+4.45]$, each with five positive pairs (five-seed $t$-intervals $[-1.08,+9.04]$ and $[-0.35,+5.12]$ span zero). The maze differences are $-50.43$ and $-30.39\pp$, both with negative intervals. We include the three zero-solve fits of width-256 \texttt{D-both} throughout.

\paragraph{Decay initialization.}
At round 64, $\texttt{B-lin}-\texttt{A}$ on Heldout is $+7.89\pp$ at width 192 and $+15.78\pp$ at width 256. The LowClue gaps are $+22.15$ and $+28.28\pp$. On Heldout, replacing the comparator with $\texttt{A}_{-1}$ gives $-0.47\pp$ $[-4.49,+3.44]$ and $+0.23\pp$ $[-4.77,+5.86]$. At round 128 the latter contrast reaches $+14.57\pp$ $[+1.76,+31.17]$. On Maze-15 the round-64 gap to default \texttt{A} is unresolved at width 192 ($+17.23\pp$ $[-3.05,+37.19]$) and positive at width 256 ($+21.56\pp$ $[+7.89,+37.93]$, five positive pairs, five-seed $t$-interval $[-2.01,+45.13]$).

\paragraph{Reversal on SAT.}
At width 256 and round 64, $\texttt{B-lin}-\texttt{A}$ is $-19.80\pp$ $[-33.28,-6.09]$ on SAT-18v and $-13.28\pp$ $[-23.16,-3.48]$ on SAT-24v (four of five seeds negative on each suite; five-seed $t$-intervals $[-40.95,+1.34]$ and $[-27.93,+1.37]$ span zero). The ID difference from \texttt{B-0} is $-17.85\pp$ $[-32.50,-4.10]$ ($t$-interval $[-39.87,+4.16]$). In the two-seed SAT validation pilot (Appendix~\ref{app:e11_scale}), lowering the learning rate to $5\times 10^{-4}$ raised width-256 \texttt{B-lin} only from $349/512$ ($68.16\%$) to $358/512$ ($69.92\%$), still well below \texttt{A}'s $422/512$ ($82.42\%$) at $10^{-3}$. Although seeds 17 and 71 decline, mean \texttt{B-lin} drift from round 24 to 64 is $+6.91\pp$ $[-13.01,+23.05]$ on ID and $+13.87\pp$ $[+1.48,+22.97]$ on OOD. A lower rank can coexist with improving accuracy.

\paragraph{Post hoc width interaction.}
We directly compare the $\texttt{B-lin}-\texttt{B-0}$ gap at each wider setting with the matched width-96 gap. The reduction at width 256 has a negative interval on both mazes and both SAT suites. For example, the gap changes by $-27.58\pp$ $[-44.02,-10.39]$ on SAT-18v. At width 192 only Maze-13 has a negative interval, with a change of $-29.45\pp$ $[-47.81,-13.83]$. All eight Sudoku intervals include zero (Table~\ref{tab:post_width}). These are trends over the three tested widths under a four-head, $5{,}000$-step protocol. Head dimensions, parameter counts and numbers of gate groups change together.

\section{Verifier-Guided Restarts and Estimated Solve Rates at Fixed Cost}
\label{sec:restarts}

\subsection{Restart Protocol}
\label{sec:restart_protocol}

An exact verifier can stop on the first round with $u_{it}=0$. We evaluate eight width-96 models on seven suites, omitting Original and unnormalized two-stream \texttt{Cn} (represented by normalized \texttt{D} and \texttt{D-both}), with ten paired seeds (\texttt{E7}). The 560 model--suite--seed records comprise 350 historical records checked for identical hits, costs and unsolved counts, plus 210 additional records. If the initial 64 rounds produce no valid solution, we take the state $s^*$ at the earliest minimizer of $u_{it}$ over rounds 16--32. We allow up to $K\in\{1,2,4,8,16\}$ further attempts of at most 64 rounds each. We compare three strategies (with CT's thresholds and schedule fixed heuristically during Dev exploration).
\begin{enumerate}
\item \textbf{Conflict-targeted perturbation (CT).} We flag query tokens with hard conflicts or normalized entropy above $0.18$ in Sudoku and mazes, or $0.20$ in SAT. We also flag Sudoku blanks with soft peer collision above $0.20$ and unsatisfied SAT clauses. The fallback for an empty query mask is all queries. Flagged tokens receive weight 1. We independently select one-hop neighbors with probability $0.35$ and give them weight $0.60$. Other weights are zero. For attempt $k=0,\ldots,15$ we use
\begin{equation}
\begin{aligned}
\rho_k &= 0.35 + 0.15\,(k \bmod 4) \in \{0.35, 0.50, 0.65, 0.80\}, \\
\sigma_k &= 0.45 + 0.20\,\bigl(\lfloor k/4\rfloor \bmod 4\bigr) \in \{0.45, 0.65, 0.85, 1.05\},
\end{aligned}
\label{eq:e7_schedule}
\end{equation}
and combine pullback toward the input with Gaussian noise $\varepsilon_{k,i}\sim\mathcal{N}(0,I_{96})$. For token $i$ the restart state is
\begin{equation}
s^{(k)}_{0,i} = \bigl(1 - \rho_k w_{k,i}\bigr)\, s^*_i + (\rho_k w_{k,i})\, x_{0,i} + (\sigma_k w_{k,i})\,\mathrm{rms}(s^*) \odot \varepsilon_{k,i},
\label{eq:e7_interp}
\end{equation}
where $\mathrm{rms}(s^*)$ computes token-averaged root-mean-square norms separately over channels $[0\!:\!32]$ and $[32\!:\!96]$ (clamped below at $0.2$).
\item \textbf{Global noise (GN).} We use Equation~\eqref{eq:e7_interp} and the same noise draws. We distribute the squared mask weights uniformly over a set $\mathcal{U}$ containing all queries for Sudoku and mazes, or all tokens for SAT. For $i\in\mathcal{U}$ we set $w^{\mathrm{GN}}_{k,i}=(\sum_j (w^{\mathrm{CT}}_{k,j})^2/|\mathcal{U}|)^{1/2}$, and use zero elsewhere. The masks match the expected Gaussian energy conditional on state and mask. Realized noise norms may differ. The mask also weights the pullback, so neither its displacement nor the total perturbation norm is fixed.
\item \textbf{Input symmetries (SR).} Exploiting domain-specific problem symmetries filtered by the exact verifier, we restart from a transformed input and map answers back to the original instance. Transformations include band, stack and digit permutations for Sudoku, dihedral transforms, coordinate shifts and start--goal reversal for mazes, and polarity flips and variable, clause and slot permutations for SAT.
\end{enumerate}

\begin{table}[tbp]
\caption{Verifier-guided restarts with 16 attempts and ten paired seeds. In State / gate, Unbound.\ and Contr.\ denote unbounded additive and contractive decay candidates, $n$g counts linear gate groups, 1D is a scalar token gate, and ctr.\ $z$ is a decay-contracted scratch stream. The left block gives CT minus GN in pp. A star marks a pointwise $95\%$ crossed interval excluding zero. The right block compares single-rollout $V_{64}$ with success after SR in percent. Bold in the right block marks the highest mean in each column.}
\label{tab:restarts_c6}
\begin{center}
\scriptsize
\setlength{\tabcolsep}{1.4pt}
\begin{tabular}{@{}llrrrrrrrrrr@{}}
\toprule
 & & \multicolumn{6}{c}{$\texttt{CT} - \texttt{GN}$ at $K=16$ ($\pp$)} & \multicolumn{4}{c}{$K=0$ ($V_{64}$) $\to K=16$ \texttt{SR} ($\%$)} \\
\cmidrule(lr){3-8}\cmidrule(lr){9-12}
Variant & State / gate & \texttt{Held.} & \texttt{LowC.} & \texttt{SAT-18} & \texttt{SAT-24} & \texttt{Mz-13} & \texttt{Mz-15} & \texttt{Held.} & \texttt{LowC.} & \texttt{SAT-24} & \texttt{Mz-15} \\
\midrule
\texttt{G} & Unbound., $32$g & $\mathbf{-2.38^*}$ & $\mathbf{-1.72^*}$ & $\mathbf{-2.81^*}$ & $\mathbf{-5.20^*}$ & $-0.12$ & $\mathbf{-3.79^*}$ & $65.8 \to 99.3$ & $8.1 \to 43.9$ & $43.7 \to 85.2$ & $41.5 \to 89.8$ \\
\texttt{A} & Contr., $30$g & $+0.37$ & $-0.23$ & $\mathbf{+2.38^*}$ & $\mathbf{+3.38^*}$ & $+0.57$ & $\mathbf{-3.96^*}$ & $79.7 \to 99.8$ & $21.7 \to 72.5$ & $57.7 \to 96.6$ & $53.3 \to 97.0$ \\
\texttt{B-lin} & $\LN_{96}$, $29$g & $+0.53$ & $\mathbf{+1.60^*}$ & $\mathbf{+0.80^*}$ & $\mathbf{+1.23^*}$ & $\mathbf{+1.02^*}$ & $-0.16$ & $\mathbf{85.9} \to 99.8$ & $45.3 \to 96.6$ & $\mathbf{74.8} \to \mathbf{99.2}$ & $53.5 \to 96.6$ \\
\texttt{B} & $\LN_{96}$, 1D & $+0.49$ & $\mathbf{+0.90^*}$ & $\mathbf{+4.69^*}$ & $\mathbf{+6.70^*}$ & $\mathbf{+2.44^*}$ & $+1.31$ & $84.5 \to \mathbf{99.8}$ & $40.7 \to 94.0$ & $62.0 \to 95.4$ & $30.6 \to 78.6$ \\
\texttt{B-0} & $\LN_{96}$, $g\equiv 1$ & $\mathbf{+0.70^*}$ & $\mathbf{+0.98^*}$ & $\mathbf{+4.14^*}$ & $\mathbf{+4.71^*}$ & $\mathbf{+1.88^*}$ & $\mathbf{+5.12^*}$ & $84.0 \to 99.7$ & $42.2 \to 95.4$ & $64.4 \to 95.1$ & $62.4 \to \mathbf{97.4}$ \\
\texttt{D} & $\LN_{32}(a)$, ctr.\ $z$ & $\mathbf{+0.82^*}$ & $+1.19$ & $\mathbf{+1.88^*}$ & $\mathbf{+2.36^*}$ & $\mathbf{+1.21^*}$ & $-1.25$ & $84.7 \to 99.8$ & $27.8 \to 81.3$ & $66.7 \to 98.5$ & $44.3 \to 92.4$ \\
\texttt{D-both} & $\LN_{32}(a)$, $\LN_{64}(z)$ & $+0.29$ & $+0.92$ & $\mathbf{+4.08^*}$ & $\mathbf{+6.52^*}$ & $\mathbf{+1.84^*}$ & $+0.12$ & $85.7 \to 99.7$ & $\mathbf{45.9} \to \mathbf{96.7}$ & $63.6 \to 97.6$ & $45.3 \to 92.1$ \\
\texttt{T} & $\LN_{32,64}$, $g\equiv 1$ & $\mathbf{+0.76^*}$ & $+0.59$ & $\mathbf{+5.33^*}$ & $\mathbf{+6.17^*}$ & $\mathbf{+2.21^*}$ & $\mathbf{+4.55^*}$ & $82.9 \to 99.7$ & $41.2 \to 95.7$ & $63.2 \to 95.1$ & $\mathbf{63.9} \to 91.1$ \\
\bottomrule
\end{tabular}
\end{center}
\end{table}

\subsection{How Strategy and Noise Amplitude Affect Success}
\label{sec:restart_findings}

\begin{figure}[tbp]
\begin{center}
\includegraphics[width=0.96\textwidth]{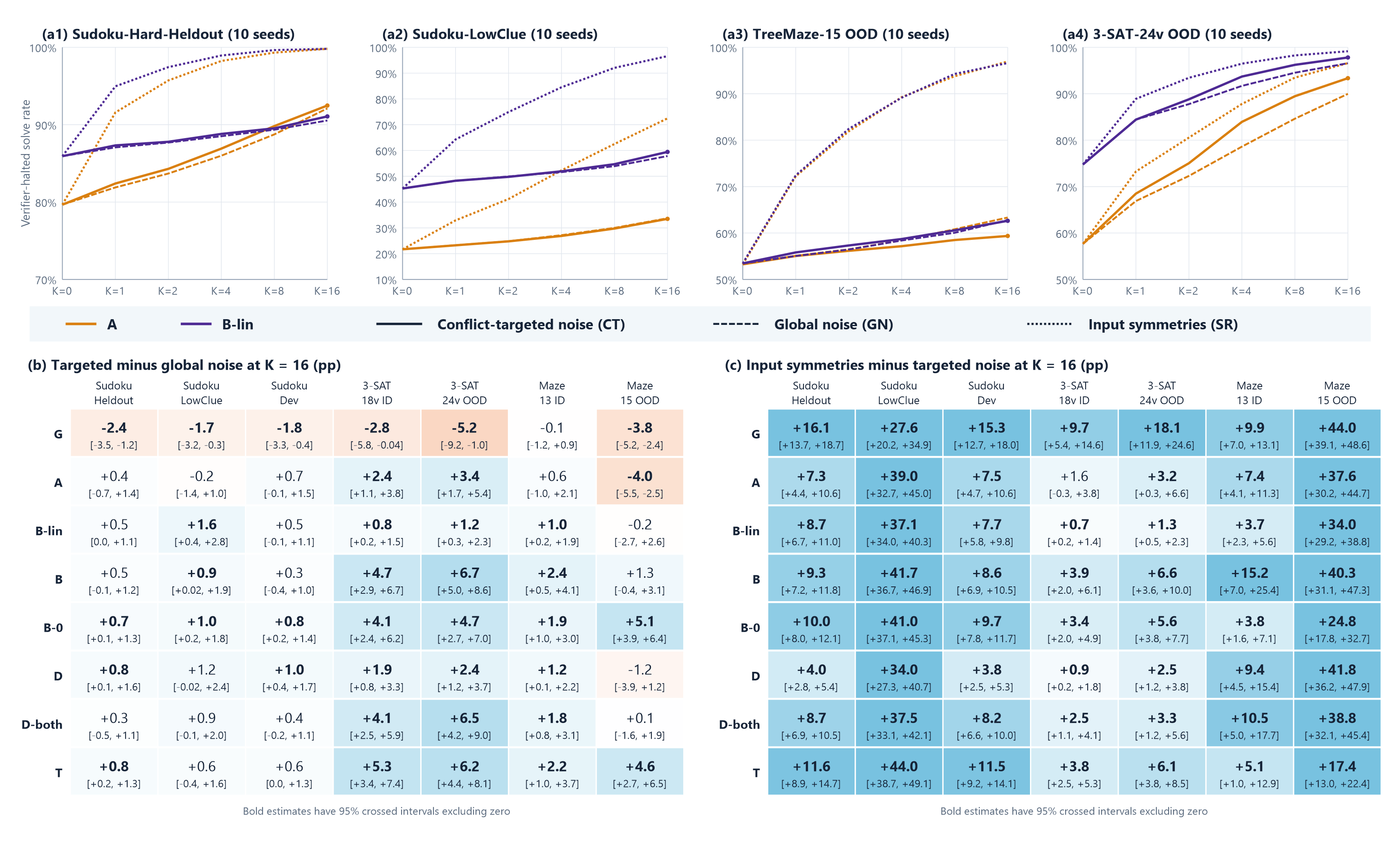}
\end{center}
\caption{Restart results for eight models on seven suites, with ten paired seeds. Panels (a1--a4) show how success changes with the number of attempts for \texttt{A} and \texttt{B-lin}. Panel (b) compares targeted and global perturbation at 16 attempts. Panel (c) compares input symmetries with targeted perturbation at the same limit. Both heatmaps cover all eight models. Bold marks pointwise $95\%$ crossed intervals that exclude zero before rounding.}
\label{fig:restarts}
\end{figure}

At the default amplitude ($\alpha=1$, the sole comparison point for parameter-free SR) and $K=16$, all 56 estimates of $\texttt{SR}-\texttt{CT}$ are positive, with $55/56$ intervals above zero (Table~\ref{tab:restarts_c6} and Figure~\ref{fig:restarts}). The exception is \texttt{A} on SAT-18v, $+1.56\pp$ $[-0.31,+3.85]$. On Heldout, \texttt{A} goes from $51.27\%$ at fixed round 64 to $79.67\%$ with first-hit stopping and $99.80\%$ with 16 symmetry restarts.

For $\texttt{CT}-\texttt{GN}$, $30/56$ intervals are positive, 19 include zero and seven are negative. On the two SAT suites, all 14 intervals for models other than \texttt{G} are positive. Both intervals for \texttt{G} are negative. On Maze-15, targeting hurts \texttt{G} and \texttt{A} and helps \texttt{T} and \texttt{B-0}. Constraint structure, input encoding and masks vary together across tasks. This comparison cannot attribute the pattern to constraint locality alone.

\paragraph{Noise-amplitude dose sweep at fixed pullback.}
We retain $\rho_k$ and the random streams, multiplying only $\sigma_k$ by $\alpha\in\{0.25,0.5,1,2,4\}$. The sweep covers a six-model, six-suite subset of 36 model--suite pairs (21 of which are positive at $\alpha=1$, out of $30/56$ across all 56 pairs above). At $K=16$ within these 36 pairs, as $\alpha$ rises from $0.25$ to $4$, the number of positive CT-minus-GN intervals falls from 30 to 27, 21, 14 and 5. Only $9/36$ individual point-estimate curves are nonincreasing. For example, \texttt{B-lin} on LowClue gives $+1.27$, $+0.82$, $+1.60$, $+0.88$ and $+3.63\pp$ (Table~\ref{tab:app_e7_dose} and Figure~\ref{fig:app_r256_dose}).

\subsection{Measured GPU Costs and Estimated Budget Curves}
\label{sec:compute_fairness}

\paragraph{Measured latency.}
Each model calls one block per round. Sudoku costs range from $14.51$ to $15.27$ MFLOP per instance per round. With a batch of 512 and a final readout, 64 rounds under CUDA Graph take $68.1$ to $154.1$ ms on Heldout and $76.0$ to $171.3$ ms on LowClue (reflecting up to $12\%$ single-seed clock and thermal variation across identical-shape runs; on Maze-15 fixed-64 eager execution is slightly faster than Graph for five of eight models). We timed all eight models on six suites on an idle RTX 5070 with \texttt{bfloat16}. Static Graph and eager measurements use seed 17. Their predictions agree in all 48 cells. Dynamic early-exit compaction uses ten seeds. Checking every four steps gives speedups over fixed eager inference of $1.82$--$2.63$ on Maze-13, $1.41$--$1.85$ on Heldout and $0.92$--$1.20$ on LowClue. Appendix~\ref{app:repro} reports the replay differences.

\begin{figure}[tbp]
\begin{center}
\includegraphics[width=0.95\textwidth]{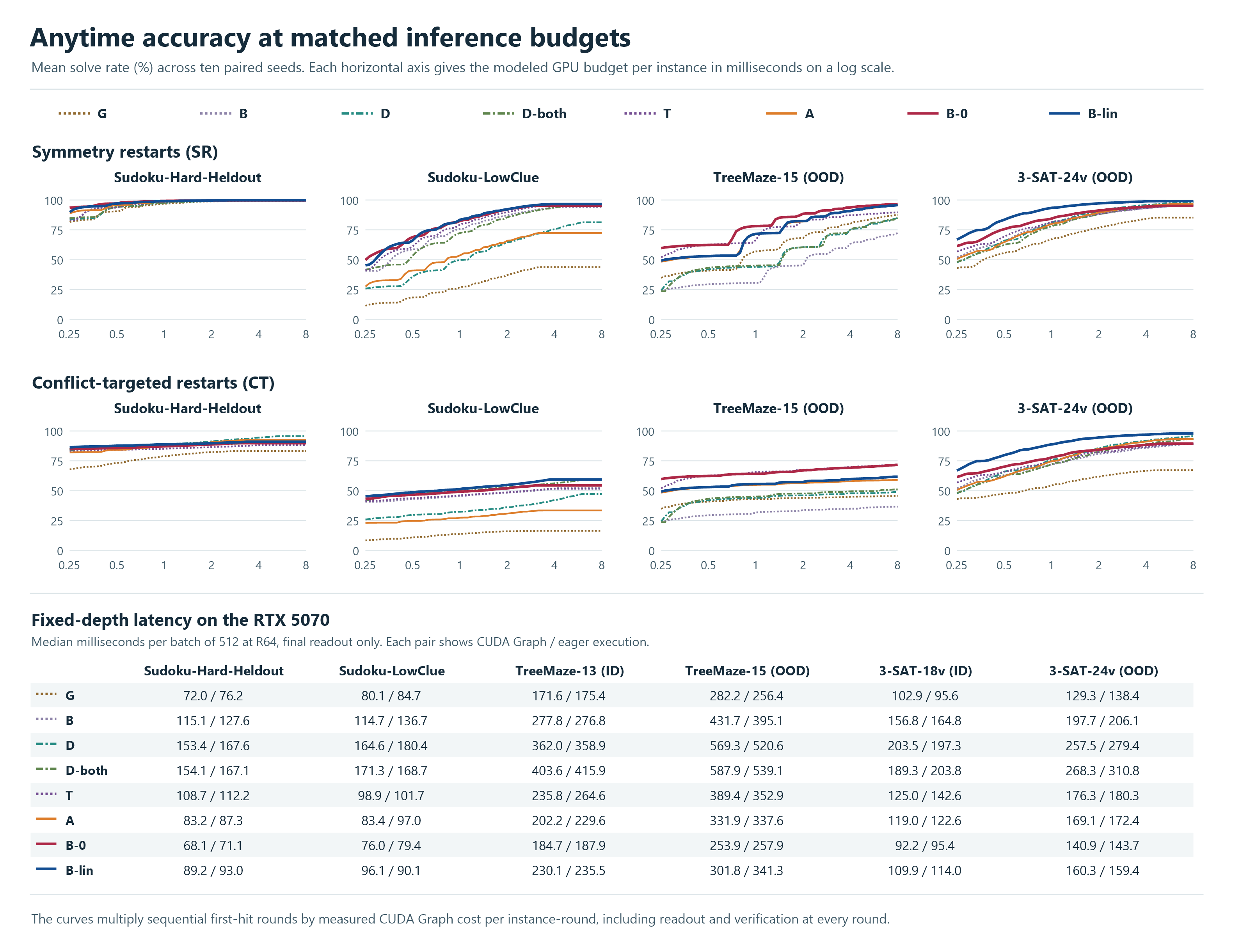}
\end{center}
\caption{Estimated solve rates at equal budgets using measured GPU unit costs. The upper panels price SR and CT trajectories for eight models using batch-512 Graph costs with verification. The lower table reports measured Graph and eager latencies with final readout only for seed 17. Each budget curve uses ten paired seeds. See Table~\ref{tab:compute_pareto} for unit costs and early-exit speedups.}
\label{fig:compute_pareto}
\end{figure}

\paragraph{Estimated success at a specified cost.}
We multiply the sequential number of rounds to first hit by the measured per-instance, per-round GPU cost including verification at batch size 512. We then count the fraction of instances within each budget, including failures in the denominator. These offline estimates omit host-side input transformations and condition on the measured prices. The intervals capture variation in seeds and instances only (Table~\ref{tab:compute_pareto} and Figure~\ref{fig:compute_pareto}).

Under Graph pricing with SR, the $0.25$ ms $\texttt{B-lin}-\texttt{B-0}$ gap is $-3.65\pp$ $[-5.55,-1.74]$ on Heldout and $-10.47\pp$ $[-20.55,-0.39]$ on Maze-15. Both suites have intervals spanning zero at the other five budgets. LowClue has no resolved difference. SAT-24v favors \texttt{B-lin} at all six budgets, starting at $+5.33\pp$ $[+0.16,+10.70]$. At $8$ ms the highest Sudoku point estimates among all eight models belong to \texttt{B} on Heldout and \texttt{D-both} on LowClue. For \emph{CT} on Maze-15 at $8$ ms the gap is $-9.96\pp$ $[-19.34,-0.18]$. Table~\ref{tab:budget_sr} reports the SR and CT contrasts at all six budgets.

The maze example illustrates why the endpoint matters. On Maze-15, \texttt{B-lin} leads \texttt{B-0} by $13.28\pp$ at fixed round 64. Yet $V_{64}$ is $53.46\%$ for \texttt{B-lin} and $62.44\%$ for \texttt{B-0}. A verifier can return answers that the ungated model would later overwrite.

\begin{table}[tbp]
\caption{Measured costs and estimated SR success at equal budgets. LN / Read counts LayerNorm and linear readout-head calls per step. Batch latency (final readout) and unit prices (with verification) use Heldout, seed 17. Early exit at verification stride four over fixed-64 eager inference (EE-$s_4$) and solve rates use ten seeds. Training times extrapolate 200 steps after 20 warm-up steps to 5,000 steps. We retimed training only for \texttt{A}, \texttt{B-lin} and \texttt{B-0}. Bold marks the highest unrounded estimate per budget.}
\label{tab:compute_pareto}
\begin{center}
\scriptsize
\setlength{\tabcolsep}{2.5pt}
\begin{tabular}{@{}lrrrrrrrrrrrrr@{}}
\toprule
 & \multicolumn{7}{c}{Sudoku costs, batch 512 inference, projected training time} & \multicolumn{6}{c}{Estimated SR success (\%) at GPU budget $b$} \\
\cmidrule(lr){2-8}\cmidrule(lr){9-14}
 & & MFLOP & LN / & Graph & Unit $\mu$s & EE-$s_4$ & Train & \multicolumn{2}{c}{\texttt{Heldout}} & \multicolumn{2}{c}{\texttt{LowClue}} & \texttt{SAT-24v} & \texttt{Maze-15} \\
Variant & Params & / rnd & Read & $64$ ms & (eag./gr.) & Held.\,|\,Low & $5$k (s) & $0.5\text{ms}$ & $2\text{ms}$ & $0.5\text{ms}$ & $2\text{ms}$ & $1\text{ms}$ & $2\text{ms}$ \\
\midrule
\texttt{G} & $82{,}697$ & $15.10$ & $4 / 1$ & $72.0$ & $2.85 / 2.61$ & $1.41\times\,|\,0.92\times$ & $71$ & $90.5$ & $98.9$ & $18.4$ & $37.2$ & $67.1$ & $68.1$ \\
\texttt{A} & $82{,}695$ & $15.07$ & $4 / 1$ & $83.2$ & $3.18 / 2.94$ & $1.57\times\,|\,1.14\times$ & $80$ & $95.6$ & $99.5$ & $41.0$ & $65.9$ & $80.0$ & $81.9$ \\
\texttt{B-lin} & $82{,}694$ & $15.05$ & $5 / 1$ & $89.2$ & $3.34 / 3.09$ & $1.69\times\,|\,1.03\times$ & $73$ & $\mathbf{97.1}$ & $99.7$ & $66.2$ & $\mathbf{92.1}$ & $\mathbf{93.4}$ & $82.4$ \\
\texttt{B} & $82{,}306$ & $15.27$ & $7 / 3$ & $115.1$ & $4.26 / 3.89$ & $1.61\times\,|\,1.20\times$ & $104$ & $94.4$ & $99.6$ & $58.8$ & $87.1$ & $80.1$ & $45.3$ \\
\texttt{B-0} & $79{,}689$ & $14.60$ & $4 / 1$ & $68.1$ & $2.72 / 2.49$ & $1.58\times\,|\,1.10\times$ & $57$ & $97.1$ & $\mathbf{99.7}$ & $\mathbf{69.0}$ & $92.1$ & $84.4$ & $\mathbf{88.5}$ \\
\texttt{D} & $82{,}338$ & $15.12$ & $10 / 3$ & $153.4$ & $5.67 / 5.02$ & $1.61\times\,|\,1.17\times$ & $150$ & $94.2$ & $99.1$ & $36.0$ & $64.8$ & $81.3$ & $60.5$ \\
\texttt{D-both} & $82{,}402$ & $15.12$ & $11 / 3$ & $154.1$ & $5.63 / 5.03$ & $1.53\times\,|\,1.11\times$ & $146$ & $94.1$ & $99.4$ & $53.5$ & $85.5$ & $78.0$ & $60.4$ \\
\texttt{T} & $78{,}985$ & $14.51$ & $7 / 1$ & $108.7$ & $4.03 / 3.73$ & $1.85\times\,|\,1.05\times$ & $82$ & $93.6$ & $99.4$ & $61.2$ & $89.7$ & $81.4$ & $82.3$ \\
\bottomrule
\end{tabular}
\end{center}
\end{table}

\section{Conflict and Predictive Uncertainty in the Answer Gate of D}
\label{sec:gate_uncertainty}

In the two-stream model \texttt{D}, the scalar answer gate explicitly takes three uncertainty features as inputs. On Dev at round 32 the raw correlations with hard and soft conflict are $+0.312$ and $+0.550$. The mean gate is $0.952$ on conflicted cells and $0.406$ elsewhere. We ask how much of this association remains after accounting for the features (Appendix~\ref{app:e4_tables}, Figure~\ref{fig:e4_audit}).

Across 35 suite--round combinations, linear adjustment for entropy, $1-p_{\max}$ and step disagreement gives partial correlations with hard conflict ranging from $-0.057$ to $+0.027$. These are ranges of point estimates. Cubic and pairwise-interaction adjustments give $-0.025$ to $+0.018$. Coarsened exact matching on the three features gives matched mean gate differences from $-0.016$ to $+0.012$. Within a low-entropy bin on Dev, finer matching reduces a gap of $+0.256$ to $+0.033$ $[-0.061,+0.139]$.

At round 8 the adjusted soft-conflict correlation reaches $+0.137$. Pre-sigmoid partial correlations with hard conflict range from $-0.027$ to $+0.055$. Ten intervals are positive and eight negative. Adjustment reduces the association without identifying a causal pathway. These results concern \texttt{D}. The grouped gate of \texttt{B-lin} has no explicit $\phi_t$ input.

\section{Limitations and Conclusion}
\label{sec:limitations}

\paragraph{Limitations.}
Our experiments span three synthetic constraint domains with task-structured four-head attention masks, $2{,}048$ training instances per domain, and detached training prefixes up to horizon $24$ (leaving deeper prefix schedules untested), evaluated across three widths (roughly 82k--563k parameters by cap) under a fixed $5{,}000$-step constant-rate budget where total training compute scales with width. Because the wider comparisons use five seed pairs under a shared two-seed pilot learning rate and simultaneously vary width, head dimension, and gate-group count, several wider contrasts span zero under five-seed Student-$t$ intervals (Appendix~\ref{app:bootstrap}), and we did not isolate gate-specific regularization, group count, or matched-rate random token-freezing baselines independently. In the hyperparameter studies, selection targeted validation $R_{64}$ (with the intermediate maze learning rate $0.002$ motivated by earlier \texttt{E9} observations), while reusing fixed test suites across stages, reporting overlapping ten-seed and seven-seed cohorts, unadjusted pointwise intervals, \texttt{bfloat16} rollout quantization versus FP32 perturbation probing, and GPU training nondeterminism limit strictly confirmatory interpretation. Finally, CT's perturbation schedule was fixed heuristically on Dev, SR relies on domain-specific input symmetries checked by an exact, inexpensive verifier on a single GPU (omitting host-side symmetry generation overhead and single-seed GPU clock drift across timing windows), and we did not evaluate learned neural halting heads or open-ended generation tasks without symbolic verifiers.

\paragraph{Conclusion.}
Evaluating looped Transformers beyond their training depth requires separating accuracy at a prescribed iteration, retention of previously found solutions, and cumulative first-hit success under a verifier budget, because these three endpoints rank the same architectures differently. This distinction directly answers when gating helps: relative to ungated post-normalization (\texttt{B-0}), grouped linear gating (\texttt{B-lin}) yields large width-96 round-64 gains on mazes and 3-SAT (while leaving Sudoku intervals spanning zero) and curbs post-horizon maze drift at width 192, yet its round-64 advantage diminishes at width 256 and under tight verifier-halted GPU budgets where \texttt{B-0}'s lower step latency dominates. Likewise, while \texttt{B-lin} exceeds default anchored decay (\texttt{A}) across all eight width-96 suites, architecture-specific validation tuning closes the round-64 gap on Sudoku and mazes and leaves borderline ten-seed 3-SAT round-64 advantages ($7/10$ seeds positive; paired $t$-intervals spanning zero) that widen by round 256. Longer rollouts and wider backbones expose further boundaries: both tuned maze models lose substantial accuracy by round 256 despite a smaller decline for \texttt{B-lin}, and widening to $d=256$ under a shared pilot learning rate reverses the five-seed 3-SAT point ranking in favor of \texttt{A}, whereas pairing any competitive solver with exact verification and symmetry restarts consistently outperforms targeted latent perturbations. Rigorous studies of depth extrapolation in recurrent Transformers should therefore report comparator tuning, evaluation horizon, stopping rule, and per-step execution cost alongside fixed-depth accuracy.

\subsubsection*{Reproducibility Statement}
The arXiv ancillary directory (\texttt{anc/}) includes model definitions, validation and design locks, paired post hoc outcome arrays, experiment summary CSV and JSON files, checksum manifests, and a standalone verifier (\texttt{anc/verify\_ancillary.py}) that checks file digests, parameter counts and backbone initialization (when PyTorch is available), and recomputes the three post hoc analyses from bundled paired outcomes. Full weight archives and raw per-round prediction shards are omitted for size. Appendix~\ref{app:repro} distinguishes historical replay checks from the tests runnable in this package.

\subsubsection*{Broader Impact Statement}
These experiments use synthetic puzzles and no human-subject data. The exact verifiers in this study depend on task-specific rules. In settings without such checks, a transient correct answer may be difficult to identify. The cost estimates apply to the reported hardware and batching conditions.

\bibliography{references}
\bibliographystyle{tmlr}

\clearpage
\appendix
\renewcommand{\thetable}{\Alph{section}.\arabic{table}}
\renewcommand{\thefigure}{\Alph{section}.\arabic{figure}}
\providecommand{\theHtable}{}
\providecommand{\theHfigure}{}
\renewcommand{\theHtable}{\Alph{section}.\arabic{table}}
\renewcommand{\theHfigure}{\Alph{section}.\arabic{figure}}

\section{Data Generation and the First Heldout Evaluation}
\label{app:data}
\setcounter{table}{0}\setcounter{figure}{0}

\paragraph{Split construction and integrity checks.}
For Sudoku, the canonical solution signature modulo ten assigns buckets 0--7 to training, bucket 8 to validation and bucket 9 to evaluation, including Dev. Exact cover checks uniqueness. Maze train and evaluation sets have disjoint dihedral orbits (dataset SHA-256 prefix \texttt{77fba57c51efcd78}). Training paths take 24--52 steps. Maze-13 has 96 queries and paths of 28--52 steps. Maze-15 has 126 queries and paths of 54--88 steps. The SAT generator samples formulas without planting a solution (dataset SHA-256 prefix \texttt{2a0aff432550aafe}). It rejects pure literals, unit clauses and nonunique solutions. The average DPLL decision counts are 9.54 for training, 9.47 for ID and 14.84 for OOD. Appendix~\ref{app:e9_hparam} describes separate validation sets and orbit checks.

\paragraph{Development and held-out Sudoku puzzles (\texttt{E3}).}
We repeatedly evaluated \texttt{Sudoku-Hard-Dev} during exploration. The generator reproduces its 512 boards bit for bit with seed 20261128. After development we used seed 20261130 to construct \texttt{Sudoku-Hard-Heldout} (SHA-256 prefix \texttt{eebc3efe76771695}). Each of its 512 boards belongs to bucket 9, has a unique solution and admits no initial naked or hidden single. The signatures are distinct and disjoint from the 4,710 prior orbits in the two training sets, formal validation and test sets, Original, Dev and LowClue. Mean clue counts are 32.49 on Heldout and 32.63 on Dev (permutation KS $D=0.041$, $p=0.48$).

\begin{figure}[htbp]
\begin{center}
\includegraphics[width=\textwidth]{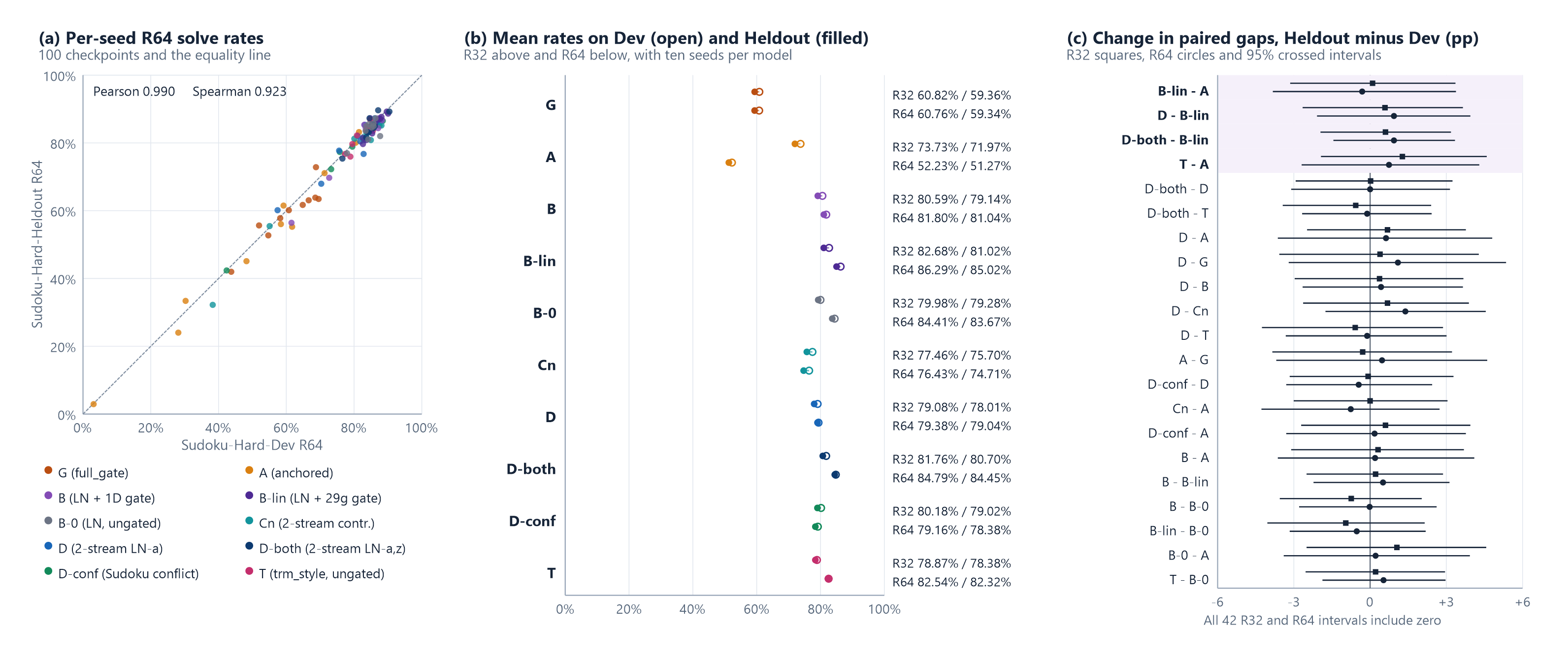}
\end{center}
\caption{First evaluation on Heldout (\texttt{E3}). Ten Sudoku variants and ten seeds give 100 frozen checkpoints. Panel (a) compares individual round-64 solve rates. Panel (b) gives paired means at rounds 32 and 64. Panel (c) shows changes in all 21 model contrasts at those two rounds between Heldout and Dev, with pointwise $95\%$ crossed intervals.}
\label{fig:e3_audit}
\end{figure}

Across checkpoints the Dev and Heldout round-64 rates have Pearson $r=0.990$ and Spearman $\rho=0.923$ (Figure~\ref{fig:e3_audit}). For 21 prespecified pairwise contrasts and three endpoints ($R_{32},R_{64},V_{64}$), all 63 intervals for changes in model contrasts include zero. For example, $\texttt{B-lin}-\texttt{A}$ at round 64 is $+34.06\pp$ on Dev and $+33.75\pp$ on Heldout, a change of $-0.31\pp$ $[-3.83,+3.38]$. This audit reduces concern that the ranking depended on Dev. Subsequent reuse of Heldout leaves room for researcher selection effects.

\section{Architecture Specifications and Parameter Caps}
\label{app:arch}
\setcounter{table}{0}\setcounter{figure}{0}

\paragraph{Input embeddings and task-structured 4-head attention.}
The primary \texttt{E1} models have hidden width $d=96$, four heads ($d_h=24$), feed-forward width 192, GELU activations and no dropout. Appendix~\ref{app:e11_scale} gives the wider variants.
\begin{itemize}
\item \textbf{Sudoku ($L=81$, $C=9$ classes).} $x_0 = 0.5\bigl(\mathrm{Emb}_{\mathrm{digit}}(x) + \mathrm{Emb}_{\mathrm{row}}(r) + \mathrm{Emb}_{\mathrm{col}}(c) + \mathrm{Emb}_{\mathrm{box}}(b)\bigr)$. Heads $0,1,2,3$ attend to same-row, same-column, same-box, and all $81$ cells, respectively.
\item \textbf{TreeMaze ($L=G^2$, $C=5$ classes).} We add cell, row, column and parity embeddings and multiply by $0.5$. The coordinate table has 18 slots per axis. We offset row and column by $\delta_r,\delta_c$. The parity index is $2(r\bmod 2)+(c\bmod 2)$. Heads attend within Manhattan distance 1, within Chebyshev distance 2, along the same row or column, and globally.
\item \textbf{3-SAT ($L=N+M$, $C=2$ classes).} Variable tokens use half the sum of slot and role embeddings (36 slots). Each clause combines three signed literal embeddings scaled by $1/\sqrt{3}$, adds the clause role embedding and scales the result by $0.5$. The first two heads attend along positive and negative variable--clause incidences. The third uses any incidence plus variable co-occurrence in shared clauses. The fourth is global.
\end{itemize}

\paragraph{Decoupled normalization and exact initialization parity.}
The width-96 two-stream block normalizes the 32 answer and 64 scratch channels separately. Together the two affine normalizations have 192 parameters, as does $\LN_{96}$. Instantiating embeddings and the block first in identical order yields identical initial backbone tensors for corresponding seeds within a domain. This was checked on all 210 new \texttt{E1} runs. The shared tensors of \texttt{B-0} and \texttt{B-lin} also match (23 in Sudoku and mazes, 22 in SAT). Before training, setting the latter gate's weights to zero and bias to $+50$ reproduced \texttt{B-0}'s 64-round \texttt{bfloat16} predictions bit for bit. On SAT the extra scratch normalization in \texttt{D-both} would give $82{,}358$ parameters. Reducing the commit head width from 23 to 22 removes 101 parameters.

\begin{table}[htbp]
\caption{Parameter counts for the width-96 architecture family. Each cap is the corresponding \texttt{G} count. The backbones match in parameter count and initialization within each task.}
\label{tab:app_params}
\begin{center}
\scriptsize
\setlength{\tabcolsep}{3.6pt}
\begin{tabular}{lrrrrrrrrrrrr}
\toprule
 & \multicolumn{10}{c}{Evaluated model variants} & \multicolumn{2}{c}{Reference} \\
\cmidrule(lr){2-11}\cmidrule(lr){12-13}
Domain & \texttt{G} & \texttt{A} & \texttt{B} & \texttt{B-lin} & \texttt{B-0} & \texttt{Cn} & \texttt{D} & \texttt{D-both} & \texttt{T} & \texttt{D-conf} & Backbone & Cap \\
\midrule
Sudoku & $82{,}697$ & $82{,}695$ & $82{,}306$ & $82{,}694$ & $79{,}689$ & $82{,}306$ & $82{,}338$ & $82{,}402$ & $78{,}985$ & $82{,}434$ & $78{,}336$ & $82{,}697$ \\
\texttt{TreeMaze} & $82{,}981$ & $82{,}979$ & $82{,}590$ & $82{,}978$ & $79{,}973$ & $82{,}846$ & $82{,}878$ & $82{,}942$ & $79{,}525$ & --- & $79{,}008$ & $82{,}981$ \\
3-SAT & $82{,}306$ & $82{,}304$ & $81{,}814$ & $82{,}303$ & $79{,}298$ & $82{,}262$ & $82{,}294$ & $82{,}257$ & $79{,}042$ & --- & $78{,}624$ & $82{,}306$ \\
\bottomrule
\end{tabular}
\end{center}
\end{table}

\section{Paired Bootstrap and Interpretation of Intervals}
\label{app:bootstrap}
\setcounter{table}{0}\setcounter{figure}{0}

For an instance-level comparison let $D_{si}=Y_{1si}-Y_{0si}$, using the same seed index $s$ and instance $i$ in both conditions. We form four-term interactions before resampling. The mean is $\hat{\Delta}=(SN)^{-1}\sum_{s=1}^S\sum_{i=1}^N D_{si}$. Evaluation suites have $N=512$, with $S\in\{5,7,10\}$ for the width, confirmation-subset and full comparisons. The two-seed learning-rate pilots and three-seed ranking stages are separate from these interval estimates. For the paired solve-rate analyses we use 100,000 percentile draws and the 0.025 and 0.975 quantiles.
\begin{enumerate}
\item \textbf{Seeds.} Resample $S$ whole seed pairs with replacement, holding instances fixed.
\item \textbf{Instances.} Resample $N$ whole instances with replacement, using a common draw across seeds.
\item \textbf{Crossed.} Independently resample seed indices $s^*_u$ and instance indices $i^*_v$. The replicate is $(SN)^{-1}\sum_{u=1}^S\sum_{v=1}^N D_{s^*_u,i^*_v}$. Each replicate keeps all arms and rounds of a contrast paired.
\end{enumerate}
For shared-condition token rates, $a_{si}$ and $b_{si}$ count the two models' events, and $c_{si}$ counts eligible blanks on that seed and puzzle. For example, repair requires both models to be wrong at round 8. We recompute the conditional difference within each sampled seed and then average,
\begin{equation}
 \hat{\Delta}^{*}_{\mathrm{ratio}}=\frac{1}{S}\sum_{u=1}^{S}
 \frac{\sum_{v=1}^{N}(a_{s^*_u,i^*_v}-b_{s^*_u,i^*_v})}
      {\sum_{v=1}^{N}c_{s^*_u,i^*_v}} .
\label{eq:ratio}
\end{equation}
A seed with more eligible blanks does not receive more weight. We distinguish such intervals from descriptive pooled loss fractions and from seed-only intervals for selected nonlinear and matching diagnostics in \texttt{E4}. Sign counts use the order in each column heading. All intervals are pointwise and unadjusted. Reusing checkpoints, suites or seed subsets induces dependence between comparisons. An interval containing zero gives no equivalence or noninferiority guarantee.

\paragraph{Finite-seed coverage, paired Student-$t$ sensitivity, and stage RNG seeds.}
Because resampling $S$ seeds with replacement scales empirical between-seed variance by $(S-1)/S$ without a $t_{S-1}$ critical multiplier, nominal $95\%$ seed-level percentile intervals under i.i.d.\ Gaussian seed effects achieve $84.0\%$, $87.7\%$, and $90.4\%$ empirical coverage at $S=5,7,10$ ($20{,}000$ simulated datasets, $4{,}000$ resamples, seed 20261206). Under two-sided $95\%$ paired Student-$t$ intervals on the per-seed differences ($\mathrm{df}=S-1$), all eight ten-seed width-96 default $\texttt{B-lin}-\texttt{A}$ gaps remain strictly positive (narrowest on Original, $[+1.27,+14.28]$, and Maze-15, $[+3.68,+27.57]$), as do the ten-seed round-256 \texttt{E9+} gaps on Maze-13 ($[+14.22,+52.34]$), Maze-15 ($[+1.69,+23.97]$), SAT-18v ($[+12.01,+53.92]$), and SAT-24v ($[+11.68,+59.49]$). By contrast, borderline ten-seed round-64 \texttt{E9+} SAT gaps ($[-0.93,+12.41]$ on SAT-18v and $[-0.22,+13.78]$ on SAT-24v, each $7/0/3$ in $+/0/-$ seed signs) and five-seed width-256 contrasts---including $\texttt{B-lin}-\texttt{A}$ on SAT-18v ($[-40.95,+1.34]$) and SAT-24v ($[-27.93,+1.37]$, both $1/0/4$), SAT-18v $\texttt{B-lin}-\texttt{B-0}$ ($[-39.87,+4.16]$, $1/0/4$), Maze-15 $\texttt{B-lin}-\texttt{A}$ ($[-2.01,+45.13]$, $5/0/0$), and secondary round-128 $\texttt{D-both}-\texttt{B-lin}$ on Heldout ($[-1.08,+9.04]$, $5/0/0$) and Original ($[-0.35,+5.12]$, $5/0/0$)---span zero under $t_{S-1}$, which is why we pair crossed bootstrap intervals with explicit per-seed sign counts. Minor $0.05\text{--}0.10\pp$ endpoint differences for shared width-96 reference rows across Tables~\ref{tab:five_factor}, \ref{tab:app_e6_contrasts}, and~\ref{tab:app_e11_contrasts} reflect distinct fixed bootstrap RNG seeds per stage (\texttt{E1}, \texttt{E6} seed 20261204, and Stage 3 seed 20261206).

\section{Hardware, Replay and Training Variability}
\label{app:repro}
\setcounter{table}{0}\setcounter{figure}{0}

\paragraph{Archived predictions and replay.}
For the 20 static-mask checkpoints, agreement between archived NVIDIA L4 predictions (batch 64) and the local RTX 5070 replay is $99.860\%$ over $15{,}850{,}880$ seed--round--blank predictions using \texttt{bfloat16}. We use the historical predictions for Table~\ref{tab:static_split} and each local replay as the baseline for its paired intervention. The original batch-128 to batch-512 comparison for the later models found equal $V_{64}$ counts in $349/350$ suite--model--seed cells. The remaining cell (\texttt{D}, Maze-15, seed 29) differed by one instance (249 vs.\ 248). Fixed-round means agreed in $39/42$ suite--model cells and differed by at most $0.08\pp$ in the other three.

\paragraph{Static and dynamic timing checks.}
The new timing study discarded 39 records affected by concurrent activity and remeasured all 48 model--suite cells with exclusive GPU access. Graph and eager predictions matched at fixed batch size; on Maze-15 fixed-64 eager execution was slightly faster than CUDA Graph for five of eight models (\texttt{G}, \texttt{B}, \texttt{D}, \texttt{D-both}, \texttt{T}), and single-seed (seed 17) batch-512 Graph timings varied by $-9\%$ to $+12\%$ between identical-shape Heldout and LowClue runs across measurement windows. We separately compared dynamic compaction at stride one against the static $V_{64}$ reference over ten seeds. Two Maze-15 cells differed by one of $5{,}120$ observations each, one more hit for \texttt{B-lin} and one fewer for \texttt{B}. The equal-budget estimates use the static price model, independently of this dynamic replay. Table~\ref{tab:budget_sr} reports both SR and CT at the six prespecified budgets.

\paragraph{Retraining and seed cohorts.}
Repeated GPU training can yield different weights for a fixed seed. In a historical seed-17 check, two retrainings on Maze-13 yielded $36.1\%$ and $58.8\%$ at round 64 for \texttt{A} (archived $17.0\%$), and $31.8\%$ and $78.3\%$ for \texttt{D} (archived $42.4\%$). When \texttt{E1++} extended the maze and SAT runs, two-sample permutation tests comparing the original and additional five seeds gave $p<0.05$ in 2 of 36 comparisons, including 0 of 12 at round 64. This check has limited power. Our estimates describe the archived fits.

\paragraph{Scope of the ancillary files.}
The replay checks above, including GPU parity tests, were performed during the original experiments. The portable verifier checks bundled data, regenerates numerical tables and replays the paired post hoc resampling. The complete prediction shards are needed to reconstruct its binary outcomes from token predictions.

\paragraph{Experiment identifier index.}
Internal study identifiers used across manuscript headings and result files map as follows: \texttt{E1} denotes the primary width-96 architecture ablation (Section~\ref{sec:minimal_fix}, with \texttt{E1++} denoting the five-seed extension from five to ten seeds on mazes and 3-SAT); \texttt{E3} the first Heldout versus Dev generalization audit (Appendix~\ref{app:data}); \texttt{E4} the scalar answer-gate uncertainty adjustment (Section~\ref{sec:gate_uncertainty} and Appendix~\ref{app:e4_tables}); \texttt{E5} GPU latency and equal-budget Pareto pricing (Section~\ref{sec:compute_fairness}); \texttt{E6} the $2\times 2$ Sudoku data-by-supervision factorial (Section~\ref{sec:protocol} and Appendix~\ref{app:e6_protocol}); \texttt{E7} verifier-guided restarts and the \texttt{E7+} noise-amplitude dose sweep (Section~\ref{sec:restarts} and Appendix~\ref{app:r256_dose}); \texttt{E9} and \texttt{E9+} the two-domain and expanded three-domain validation searches (Section~\ref{sec:scope_boundaries} and Appendix~\ref{app:e9_hparam}); \texttt{E10} late frozen-checkpoint interventions and one-step perturbation probes (Sections~\ref{sec:anchored_autopsy} and~\ref{sec:geometry} and Appendix~\ref{app:e10_tables}); and \texttt{E11} matched width scaling across $d\in\{96,192,256\}$ (Section~\ref{sec:width} and Appendix~\ref{app:e11_scale}). Early exploratory tags \texttt{E2} and \texttt{E8} were superseded prior to lock, and Stage~3 denotes the registered follow-up design lock (\texttt{b158e932b744283e}) grouping \texttt{E9+}, \texttt{R256}, the \texttt{E7} dose sweep, \texttt{E11}, and ten-seed closures.

% BEGIN BUDGET TABLE
\begin{table}[htbp]
\caption{Estimated success at all six prespecified per-instance budgets. Each entry is $\texttt{B-lin}-\texttt{B-0}$ in pp, with a pointwise $95\%$ crossed interval over ten paired seeds and 512 instances. A star marks exclusion of zero. Both policies use measured CUDA Graph unit costs with verification.}
\label{tab:budget_sr}
\begin{center}
\scriptsize
\setlength{\tabcolsep}{4.0pt}
\begin{tabular}{@{}lrrrrr@{}}
\toprule
Policy & ms & Hard-Heldout & LowClue & Maze-15 & SAT-24v \\
\midrule
SR & $0.25$ & $\mathbf{-3.65^*}$ $[-5.55, -1.74]$ & $-4.49$ $[-9.69, +2.29]$ & $\mathbf{-10.47^*}$ $[-20.55, -0.39]$ & $\mathbf{+5.33^*}$ $[+0.16, +10.70]$ \\
SR & $0.5$ & $+0.00$ $[-1.07, +1.09]$ & $-2.77$ $[-7.89, +3.79]$ & $-9.34$ $[-19.63, +1.04]$ & $\mathbf{+7.89^*}$ $[+1.64, +14.32]$ \\
SR & $1$ & $-0.29$ $[-0.90, +0.27]$ & $+0.94$ $[-3.63, +7.38]$ & $-6.56$ $[-16.15, +3.09]$ & $\mathbf{+9.02^*}$ $[+3.67, +14.61]$ \\
SR & $2$ & $-0.02$ $[-0.27, +0.23]$ & $+0.02$ $[-2.71, +4.02]$ & $-6.09$ $[-12.91, +0.94]$ & $\mathbf{+5.88^*}$ $[+1.62, +10.51]$ \\
SR & $4$ & $+0.06$ $[-0.12, +0.29]$ & $+1.17$ $[-1.02, +4.43]$ & $-3.14$ $[-7.79, +1.58]$ & $\mathbf{+4.47^*}$ $[+1.52, +7.83]$ \\
SR & $8$ & $+0.06$ $[-0.12, +0.29]$ & $+1.17$ $[-1.02, +4.43]$ & $-0.80$ $[-3.73, +2.23]$ & $\mathbf{+4.10^*}$ $[+1.37, +7.25]$ \\
\midrule
CT & $0.25$ & $+1.54$ $[-1.25, +4.39]$ & $+2.25$ $[-2.38, +8.09]$ & $\mathbf{-10.47^*}$ $[-20.55, -0.39]$ & $\mathbf{+5.33^*}$ $[+0.16, +10.70]$ \\
CT & $0.5$ & $+2.01$ $[-0.68, +4.73]$ & $+1.99$ $[-2.73, +7.70]$ & $-9.34$ $[-19.63, +1.04]$ & $\mathbf{+9.69^*}$ $[+4.18, +15.51]$ \\
CT & $1$ & $+1.64$ $[-0.90, +4.12]$ & $+2.25$ $[-2.44, +7.89]$ & $-8.52$ $[-18.61, +1.80]$ & $\mathbf{+10.94^*}$ $[+5.78, +16.43]$ \\
CT & $2$ & $+0.96$ $[-1.48, +3.40]$ & $+2.79$ $[-2.15, +8.63]$ & $-9.77$ $[-19.73, +0.47]$ & $\mathbf{+10.33^*}$ $[+5.29, +15.68]$ \\
CT & $4$ & $+1.35$ $[-0.86, +3.48]$ & $\mathbf{+5.04^*}$ $[+0.02, +11.46]$ & $-9.55$ $[-19.20, +0.47]$ & $\mathbf{+8.50^*}$ $[+3.81, +13.52]$ \\
CT & $8$ & $+1.35$ $[-0.86, +3.48]$ & $\mathbf{+5.04^*}$ $[+0.02, +11.46]$ & $\mathbf{-9.96^*}$ $[-19.34, -0.18]$ & $\mathbf{+8.34^*}$ $[+3.91, +13.12]$ \\
\bottomrule
\end{tabular}
\end{center}
\end{table}
% END BUDGET TABLE

\section{Extended Multi-Round Metrics and Full Contrast Tables}
\label{app:e1_tables}
\setcounter{table}{0}\setcounter{figure}{0}

Table~\ref{tab:app_e1_dev_orig} complements Table~\ref{tab:five_factor} with Dev and Original. Table~\ref{tab:app_e1_dynamics} reports fixed-round and first-hit accuracy. The loss percentage there divides by all instances, including those never solved.

\begin{table}[htbp]
\caption{Paired $R_{64}$ contrasts ($\pp$), $95\%$ crossed bootstrap CIs, and per-seed sign counts ($-/0/+$) on \texttt{Sudoku-Hard-Dev} and \texttt{Sudoku-Original} (ten paired seeds, $17\text{--}139$), complementing Table~\ref{tab:five_factor}.}
\label{tab:app_e1_dev_orig}
\begin{center}
\scriptsize
\begin{tabular}{lrrrrrr}
\toprule
 & \multicolumn{3}{c}{\texttt{Sudoku-Hard-Dev} ($10$ seeds)} & \multicolumn{3}{c}{\texttt{Sudoku-Original} ($10$ seeds)} \\
\cmidrule(lr){2-4}\cmidrule(lr){5-7}
Contrast & Diff.\ ($\pp$) & Crossed $95\%$ CI & Seeds ($-/0/+$) & Diff.\ ($\pp$) & Crossed $95\%$ CI & Seeds ($-/0/+$) \\
\midrule
\texttt{B-lin} $-$ \texttt{A} & $\mathbf{+34.06^*}$ & $[+19.84, +49.34]$ & $0 / 0 / 10$ & $\mathbf{+7.77^*}$ & $[+2.95, +13.77]$ & $0 / 0 / 10$ \\
\texttt{D} $-$ \texttt{B-lin} & $\mathbf{-6.91^*}$ & $[-12.91, -2.01]$ & $8 / 0 / 2$ & $-0.90$ & $[-3.11, +0.45]$ & $5 / 2 / 3$ \\
\texttt{B-lin} $-$ \texttt{B} & $+4.49$ & $[-0.20, +10.49]$ & $3 / 0 / 7$ & $+2.01$ & $[-0.57, +6.60]$ & $4 / 2 / 4$ \\
\texttt{B-lin} $-$ \texttt{B-0} & $+1.88$ & $[-0.66, +4.63]$ & $4 / 0 / 6$ & $-0.16$ & $[-0.86, +0.41]$ & $4 / 0 / 6$ \\
\texttt{B} $-$ \texttt{B-0} & $-2.62$ & $[-7.11, +1.09]$ & $5 / 1 / 4$ & $-2.17$ & $[-6.62, +0.23]$ & $3 / 4 / 3$ \\
\texttt{D} $-$ \texttt{B} & $-2.42$ & $[-9.02, +3.34]$ & $5 / 0 / 5$ & $+1.11$ & $[-2.46, +6.05]$ & $6 / 1 / 3$ \\
\texttt{D-both} $-$ \texttt{D} & $+5.41$ & $[-0.29, +11.84]$ & $4 / 0 / 6$ & $+0.23$ & $[-1.56, +2.46]$ & $5 / 1 / 4$ \\
\texttt{D-both} $-$ \texttt{T} & $+2.25$ & $[-1.46, +5.96]$ & $4 / 0 / 6$ & $-0.37$ & $[-1.37, +0.66]$ & $6 / 2 / 2$ \\
\texttt{T} $-$ \texttt{B-0} & $-1.88$ & $[-4.34, +0.41]$ & $8 / 0 / 2$ & $-0.45$ & $[-1.41, +0.31]$ & $3 / 2 / 5$ \\
\texttt{D-both} $-$ \texttt{B-lin} & $-1.50$ & $[-5.10, +1.68]$ & $6 / 0 / 4$ & $-0.66$ & $[-1.82, +0.39]$ & $7 / 0 / 3$ \\
\bottomrule
\end{tabular}
\end{center}
\end{table}

\begin{table}[htbp]
\caption{Multi-round trajectory summary ($R_{24} / R_{32} / R_{64}$, first-hit $V_{64}$, and fraction of all $512$ instances solved at $\le R_{32}$ but lost at $R_{64}$, in $\%$) across ten paired seeds per task (\texttt{E1}).}
\label{tab:app_e1_dynamics}
\begin{center}
\scriptsize
\setlength{\tabcolsep}{2.0pt}
\begin{tabular}{@{}llrrrrrrrrr@{}}
\toprule
Test set ($10$s) & Metric ($\%$) & \texttt{G} & \texttt{A} & \texttt{B} & \texttt{B-lin} & \texttt{B-0} & \texttt{Cn} & \texttt{D} & \texttt{D-both} & \texttt{T} \\
\midrule
\multirow{3}{*}{\texttt{Heldout}} & $R_{24} / R_{32}$ & $56.5 / 59.4$ & $68.1 / 72.0$ & $73.0 / 79.1$ & $75.4 / 81.0$ & $73.2 / 79.3$ & $69.1 / 75.7$ & $71.1 / 78.0$ & $74.9 / 80.7$ & $72.7 / 78.4$ \\
 & $R_{64} / V_{64}$ & $59.3 / 65.8$ & $51.3 / 79.7$ & $81.0 / 84.5$ & $\mathbf{85.0} / \mathbf{85.9}$ & $83.7 / 84.0$ & $74.7 / 82.5$ & $79.0 / 84.7$ & $84.5 / 85.7$ & $82.3 / 82.9$ \\
 & Lost ($\le\!32 \to 64$) & $5.80$ & $26.74$ & $3.38$ & $0.84$ & $\mathbf{0.33}$ & $7.25$ & $5.02$ & $1.13$ & $0.51$ \\
\midrule
\multirow{3}{*}{\texttt{LowClue}} & $R_{24} / R_{32}$ & $5.2 / 5.6$ & $14.3 / 14.7$ & $18.4 / 27.9$ & $21.1 / 32.1$ & $18.0 / 28.7$ & $14.7 / 20.1$ & $16.0 / 20.2$ & $23.3 / 34.1$ & $20.3 / 29.2$ \\
 & $R_{64} / V_{64}$ & $4.2 / 8.1$ & $3.6 / 21.7$ & $37.0 / 40.7$ & $43.4 / 45.3$ & $42.0 / 42.2$ & $21.6 / 28.7$ & $18.5 / 27.8$ & $\mathbf{44.6} / \mathbf{45.9}$ & $40.9 / 41.2$ \\
 & Lost ($\le\!32 \to 64$) & $3.50$ & $16.64$ & $2.79$ & $1.64$ & $\mathbf{0.18}$ & $5.92$ & $7.97$ & $1.04$ & $0.23$ \\
\midrule
\multirow{3}{*}{\texttt{TreeMaze-13}} & $R_{24} / R_{32}$ & $75.5 / 74.4$ & $80.5 / 78.2$ & $65.0 / 64.3$ & $87.4 / 87.0$ & $84.9 / 77.1$ & $77.5 / 77.6$ & $80.9 / 80.4$ & $77.6 / 76.6$ & $80.0 / 72.9$ \\
 & $R_{64} / V_{64}$ & $58.5 / 85.1$ & $52.2 / 87.1$ & $57.3 / 71.8$ & $\mathbf{83.3} / 91.7$ & $51.2 / \mathbf{92.9}$ & $70.9 / 82.7$ & $74.0 / 85.6$ & $66.1 / 83.9$ & $52.6 / 88.9$ \\
 & Lost ($\le\!32 \to 64$) & $26.11$ & $34.55$ & $14.39$ & $\mathbf{8.32}$ & $41.50$ & $11.70$ & $11.48$ & $17.58$ & $35.90$ \\
\midrule
\multirow{3}{*}{\texttt{TreeMaze-15}} & $R_{24} / R_{32}$ & $30.3 / 30.8$ & $41.9 / 40.0$ & $22.6 / 22.3$ & $43.5 / 42.9$ & $49.0 / 44.0$ & $32.6 / 32.8$ & $36.7 / 36.6$ & $37.8 / 37.7$ & $49.0 / 42.8$ \\
 & $R_{64} / V_{64}$ & $21.7 / 41.5$ & $20.5 / 53.3$ & $17.5 / 30.6$ & $\mathbf{36.1} / 53.5$ & $22.9 / 62.4$ & $28.9 / 39.3$ & $31.3 / 44.3$ & $32.1 / 45.3$ & $24.0 / \mathbf{63.9}$ \\
 & Lost ($\le\!32 \to 64$) & $18.83$ & $31.62$ & $12.73$ & $16.99$ & $38.81$ & $\mathbf{10.04}$ & $12.70$ & $12.91$ & $38.96$ \\
\midrule
\multirow{3}{*}{\texttt{3-SAT-18v}} & $R_{24} / R_{32}$ & $44.0 / 50.0$ & $48.2 / 56.0$ & $55.1 / 62.0$ & $64.2 / 71.7$ & $56.4 / 63.8$ & $54.9 / 62.2$ & $56.7 / 64.1$ & $57.4 / 64.1$ & $56.0 / 63.7$ \\
 & $R_{64} / V_{64}$ & $56.7 / 58.9$ & $55.5 / 71.9$ & $72.3 / 74.1$ & $\mathbf{84.2} / \mathbf{86.2}$ & $73.8 / 75.9$ & $64.4 / 79.3$ & $76.1 / 79.2$ & $75.7 / 76.1$ & $75.4 / 75.6$ \\
 & Lost ($\le\!32 \to 64$) & $1.84$ & $15.88$ & $1.70$ & $1.86$ & $1.97$ & $14.22$ & $2.89$ & $0.39$ & $\mathbf{0.08}$ \\
\midrule
\multirow{3}{*}{\texttt{3-SAT-24v}} & $R_{24} / R_{32}$ & $29.4 / 35.1$ & $34.8 / 42.0$ & $38.8 / 46.9$ & $45.5 / 55.6$ & $40.5 / 49.4$ & $38.5 / 46.9$ & $39.4 / 48.0$ & $41.3 / 49.8$ & $40.6 / 49.4$ \\
 & $R_{64} / V_{64}$ & $41.7 / 43.7$ & $44.7 / 57.7$ & $61.0 / 62.0$ & $\mathbf{73.0} / \mathbf{74.8}$ & $62.9 / 64.4$ & $51.6 / 65.1$ & $64.0 / 66.7$ & $63.0 / 63.6$ & $63.1 / 63.2$ \\
 & Lost ($\le\!32 \to 64$) & $1.64$ & $12.42$ & $0.96$ & $1.62$ & $1.31$ & $12.75$ & $2.38$ & $0.51$ & $\mathbf{0.04}$ \\
\bottomrule
\end{tabular}
\end{center}
\end{table}

\section{Exact Verifiers and Unique Solutions}
\label{app:verifiers}
\setcounter{table}{0}\setcounter{figure}{0}

For a prediction $\hat y_t$ and the public input $x$ of instance $i$, write $u_{it}$ for the violation count. The verifier uses the problem rules without access to the target.
\begin{enumerate}
\item \textbf{Sudoku.} Fix given cells to their clues. Sum the number of missing digits over all 27 rows, columns and boxes. A zero count requires a valid completion extending the given grid.
\item \textbf{TreeMaze.} An open or start cell can point to a neighbor or be off the path. The verifier checks boundary and wall violations, the source and target degrees, and flow conservation. It also follows the pointers from start to goal and checks that the traversed length accounts for every active edge. This excludes disconnected cycles. On the spanning tree the valid directed path is unique.
\item \textbf{3-SAT.} Count clauses whose three literals are all false under the predicted assignment. A zero count requires that every clause be satisfied.
\end{enumerate}
The benchmarks have unique valid solutions, so $u_{it}=0$ is equivalent to predicting the exact solution for that instance. Ground truth is used to audit this equivalence, with no false positives recorded in the restart checks. The resulting first-hit rate is $V_T=N^{-1}\sum_i \mathbb{I}[\min_{1\le t\le T}u_{it}=0]$ within a seed. Fixed-round evaluations continue regardless of earlier hits.

\section{Uncertainty Adjustment for the Scalar Answer Gate (\texorpdfstring{\texttt{E4}}{E4})}
\label{app:e4_tables}
\setcounter{table}{0}\setcounter{figure}{0}

\begin{figure}[tbp]
\begin{center}
\includegraphics[width=\textwidth]{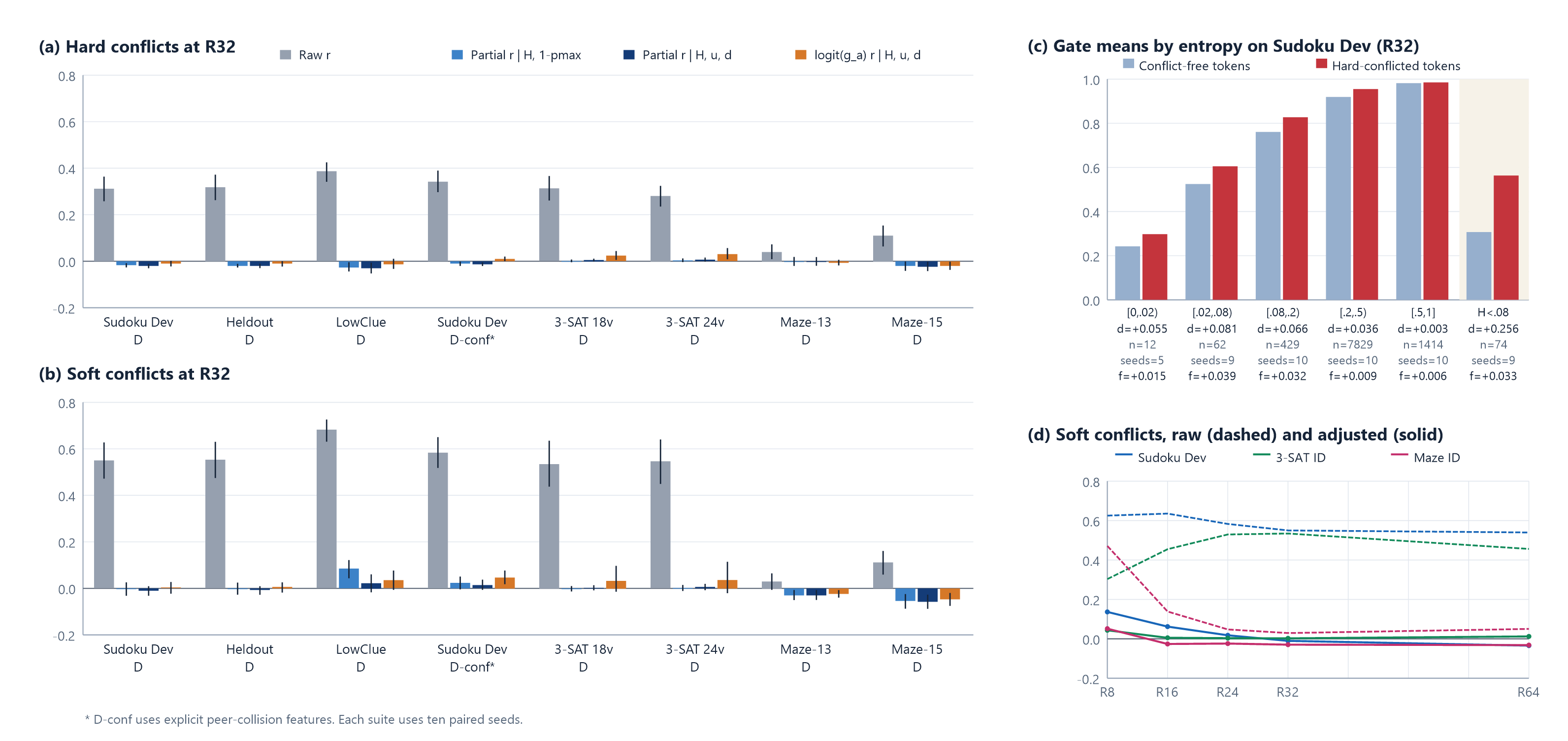}
\end{center}
\caption{Gate diagnostics on ten seeds per domain. Panels (a, b) compare raw, adjusted and pre-sigmoid correlations at round 32. Panel (c) gives the raw gate difference $d$ within each Dev entropy bin, the number $n$ of conflicted tokens, the number of contributing seeds and the difference $f$ after finer matching. The rightmost group pools the first two bins. Panel (d) compares raw and adjusted soft-conflict correlations across rounds.}
\label{fig:e4_audit}
\end{figure}

The 35 suite--round results in Section~\ref{sec:gate_uncertainty} concern \texttt{D}, evaluated across rounds $\{8,16,24,32,64\}$ on seven test suites with ten paired seeds per domain. Table~\ref{tab:app_e4} also shows auxiliary controls on Sudoku (\texttt{D-conf}, Appendix~\ref{app:conflict_variant}). For each bin in Figure~\ref{fig:e4_audit}c, we average both groups over the same seeds with at least one conflicted and one conflict-free token in that bin. The eligible seeds can vary between bins. The finer match splits each bin into eight equal-width sub-bins and weights differences by the number of conflicted tokens in matched sub-bins. Coarsened exact matching (CEM) gives a matched mean gate difference across joint $(H, 1-p_{\max}, \mathrm{disagree})$ strata. We draw no causal interpretation from the matched groups.

\begin{table}[tbp]
\caption{Scalar gate and hard conflict at round 32. The partial correlation $r_{\perp}$ controls for $H$, $1-p_{\max}$ and step disagreement. Repr.\ only and Feat.\ only hold one input at its mean. CEM reports matched gate differences. \texttt{D-conf} additionally receives explicit peer-collision features.}
\label{tab:app_e4}
\begin{center}
\scriptsize
\setlength{\tabcolsep}{2.8pt}
\begin{tabular}{llrrrrrrr}
\toprule
Suite $\cdot$ Variant & Seeds & Raw $r$ & Lin.\ $r_{\perp}$ & Cubic $r_{\perp}$ & CEM $\Delta$ & Repr.\ only & Feat.\ only & $\mathrm{logit}(g_a)\,r_{\perp}$ \\
\midrule
\texttt{Sud.-Dev} $\cdot$ \texttt{D} & $10$ & $+0.312$ & $-0.021$ & $+0.002$ & $+0.0098$ & $+0.004$ & $-0.003$ & $-0.011$ {\tiny$[-0.022,+0.001]$} \\
\texttt{Sud.-Held.} $\cdot$ \texttt{D} & $10$ & $+0.318$ & $-0.020$ & $+0.002$ & $+0.0091$ & $+0.004$ & $+0.005$ & $\mathbf{-0.011^*}$ {\tiny$[-0.023,-0.000]$} \\
\texttt{Sud.-LowC.} $\cdot$ \texttt{D} & $10$ & $+0.387$ & $-0.031$ & $+0.011$ & $+0.0106$ & $+0.012$ & $+0.001$ & $-0.012$ {\tiny$[-0.033,+0.010]$} \\
\texttt{Sud.-Dev} $\cdot$ \texttt{D-conf} & $10$ & $+0.342$ & $-0.012$ & $+0.006$ & $+0.0133$ & $+0.004$ & $+0.312$ & $\mathbf{+0.010^*}$ {\tiny$[+0.000,+0.020]$} \\
\texttt{Sud.-Held.} $\cdot$ \texttt{D-conf} & $10$ & $+0.347$ & $-0.019$ & $+0.005$ & $+0.0107$ & $+0.003$ & $+0.285$ & $+0.003$ {\tiny$[-0.012,+0.019]$} \\
\texttt{3-SAT-18v} $\cdot$ \texttt{D} & $10$ & $+0.313$ & $+0.005$ & $+0.001$ & $+0.0005$ & $+0.001$ & $+0.000$ & $\mathbf{+0.024^*}$ {\tiny$[+0.006,+0.044]$} \\
\texttt{3-SAT-24v} $\cdot$ \texttt{D} & $10$ & $+0.280$ & $+0.007$ & $+0.003$ & $+0.0011$ & $+0.003$ & $-0.003$ & $\mathbf{+0.031^*}$ {\tiny$[+0.009,+0.057]$} \\
\texttt{TreeMaze-13} $\cdot$ \texttt{D} & $10$ & $+0.040$ & $-0.004$ & $+0.000$ & $-0.0024$ & $+0.000$ & $-0.001$ & $-0.006$ {\tiny$[-0.018,+0.006]$} \\
\texttt{TreeMaze-15} $\cdot$ \texttt{D} & $10$ & $+0.110$ & $-0.022$ & $-0.024$ & $-0.0109$ & $-0.025$ & $-0.000$ & $\mathbf{-0.020^*}$ {\tiny$[-0.037,-0.002]$} \\
\bottomrule
\end{tabular}
\end{center}
\end{table}

The ten-seed SAT analysis uses ordered accumulation of clause products. The historical extension preserves all 6,100 archived scalar values. An independent check reproduced 5,400 bit for bit. The other 700 SAT soft-conflict scalars are sensitive to FP32 atomic accumulation order. The maximum absolute discrepancy from the archive was $7.06\times10^{-8}$ with atomic accumulation and $6.22\times10^{-8}$ with ordered accumulation. We observed no sign reversals. The ordered calculation, the preserved historical scalars and exact prediction checks have different reproducibility criteria.

\section{Late Interventions and Finite Perturbations (\texorpdfstring{\texttt{E10}}{E10})}
\label{app:e10_tables}
\setcounter{table}{0}\setcounter{figure}{0}

Table~\ref{tab:app_e10_iv} reports round-64 effects and pointwise $95\%$ crossed intervals relative to native updates (in Figure~\ref{fig:anchored_collapse}c, \texttt{Fix readout row space} holds the discriminative readout subspace at $s_{24}$ and closely tracks stopping, e.g., $+16.8\pp$ $[+3.9,+30.8]$ on Heldout and $+28.3\pp$ $[+19.9,+36.8]$ on Maze-13). Appendix~\ref{app:posthoc} compares interventions post hoc.

For Table~\ref{tab:app_geometry}, we average query-token diagnostics over rounds 24--64. The finite perturbation probe instead samples rounds 24, 32, 48 and 64. With $F$ denoting one complete update, its gain is $\lVert F(s+\epsilon)-F(s)\rVert/\lVert\epsilon\rVert$. We evaluate the norm over the entire state of each instance in FP32. The random direction is scaled to a relative batch norm of $0.01$. The radial probe uses $\epsilon=0.01s$. Neither probe evaluates the full Jacobian.

\begin{table}[htbp]
\caption{Round-64 effects in pp of interventions during rounds 25--64 (ten paired seeds), with second rows giving pointwise $95\%$ crossed intervals. A star marks an interval excluding zero before rounding. The lower rows give non-query clamps in \texttt{D} and \texttt{D-both}.}
\label{tab:app_e10_iv}
\begin{center}
\scriptsize
\setlength{\tabcolsep}{2.2pt}
\begin{tabular}{@{}llrrrrrrr@{}}
\toprule
Model & Intervention ($R_{25\text{--}64}$) & \texttt{Dev} & \texttt{Heldout} & \texttt{LowClue} & \texttt{Maze-13} & \texttt{Maze-15} & \texttt{SAT-18v} & \texttt{SAT-24v} \\
\midrule
\multirow{17}{*}{\texttt{A}} & Baseline $R_{24} \to R_{64}$ ($\%$) & $69.0 \to 52.2$ & $68.1 \to 51.3$ & $14.3 \to 3.6$ & $80.5 \to 52.2$ & $41.9 \to 20.5$ & $48.2 \to 55.5$ & $34.8 \to 44.7$ \\
 & Freeze low-ent.\ ($H<0.05$) & $\mathbf{+23.2^*}$ & $\mathbf{+23.0^*}$ & $\mathbf{+9.7^*}$ & $\mathbf{+17.3^*}$ & $\mathbf{+10.9^*}$ & $\mathbf{+16.1^*}$ & $\mathbf{+12.6^*}$ \\
 &  & {\tiny$[+12.7,+35.0]$} & {\tiny$[+12.4,+34.5]$} & {\tiny$[+4.8,+15.1]$} & {\tiny$[+11.1,+23.8]$} & {\tiny$[+7.6,+14.2]$} & {\tiny$[+5.2,+28.9]$} & {\tiny$[+3.5,+23.2]$} \\
 & Freeze low-ent.\ ($H<0.20$) & $\mathbf{+21.3^*}$ & $\mathbf{+21.6^*}$ & $\mathbf{+12.8^*}$ & $\mathbf{+24.0^*}$ & $\mathbf{+16.6^*}$ & $\mathbf{+16.1^*}$ & $\mathbf{+12.4^*}$ \\
 &  & {\tiny$[+8.3,+36.2]$} & {\tiny$[+9.1,+35.2]$} & {\tiny$[+8.6,+17.5]$} & {\tiny$[+16.0,+32.3]$} & {\tiny$[+12.5,+20.6]$} & {\tiny$[+5.1,+28.9]$} & {\tiny$[+3.3,+23.0]$} \\
 & Halve step size ($g\leftarrow g/2$) & $\mathbf{+17.1^*}$ & $\mathbf{+16.2^*}$ & $\mathbf{+7.4^*}$ & $\mathbf{+18.0^*}$ & $\mathbf{+13.5^*}$ & $+7.6$ & $+4.8$ \\
 &  & {\tiny$[+10.6,+23.5]$} & {\tiny$[+9.8,+22.6]$} & {\tiny$[+3.2,+12.0]$} & {\tiny$[+13.0,+23.0]$} & {\tiny$[+10.9,+15.9]$} & {\tiny$[-2.4,+18.9]$} & {\tiny$[-3.1,+13.9]$} \\
 & Clamp non-query to $s_{24}$ & $\mathbf{+25.8^*}$ & $\mathbf{+26.7^*}$ & $\mathbf{+15.6^*}$ & $\mathbf{+7.3^*}$ & $\mathbf{+3.6^*}$ & $\mathbf{-24.1^*}$ & $\mathbf{-23.1^*}$ \\
 &  & {\tiny$[+15.7,+37.3]$} & {\tiny$[+16.6,+37.8]$} & {\tiny$[+8.3,+23.3]$} & {\tiny$[+3.6,+12.1]$} & {\tiny$[+1.4,+6.1]$} & {\tiny$[-33.1,-15.9]$} & {\tiny$[-30.3,-15.9]$} \\
 & Rescale cand.\ to $R_{24}$ RMS & $\mathbf{+4.7^*}$ & $\mathbf{+5.4^*}$ & $\mathbf{+2.4^*}$ & $\mathbf{-3.5^*}$ & $\mathbf{-2.1^*}$ & $\mathbf{-4.0^*}$ & $\mathbf{-5.1^*}$ \\
 &  & {\tiny$[+2.4,+7.6]$} & {\tiny$[+2.4,+9.5]$} & {\tiny$[+0.4,+5.2]$} & {\tiny$[-6.4,-1.0]$} & {\tiny$[-3.0,-1.0]$} & {\tiny$[-7.4,-1.1]$} & {\tiny$[-8.7,-1.9]$} \\
 & Lock block+gate $\LN_{96}$ $\mu/\sigma$ & $\mathbf{-50.2^*}$ & $\mathbf{-49.0^*}$ & $\mathbf{-3.5^*}$ & $\mathbf{-21.8^*}$ & $\mathbf{-11.7^*}$ & $\mathbf{-33.2^*}$ & $\mathbf{-31.5^*}$ \\
 &  & {\tiny$[-63.2,-35.5]$} & {\tiny$[-62.4,-34.4]$} & {\tiny$[-7.4,-0.3]$} & {\tiny$[-31.1,-13.1]$} & {\tiny$[-15.2,-8.6]$} & {\tiny$[-42.9,-24.2]$} & {\tiny$[-39.7,-23.6]$} \\
 & Lock readout $\LN_{96}$ only & $-0.1$ & $-0.2$ & $+0.0$ & $+0.2$ & $-0.0$ & $+0.6$ & $+0.4$ \\
 &  & {\tiny$[-0.4,+0.0]$} & {\tiny$[-0.5,+0.1]$} & {\tiny$[-0.1,+0.1]$} & {\tiny$[-0.3,+0.6]$} & {\tiny$[-0.4,+0.4]$} & {\tiny$[-0.1,+2.1]$} & {\tiny$[-0.1,+1.5]$} \\
 & Freeze readout nullspace & $\mathbf{-36.3^*}$ & $\mathbf{-37.2^*}$ & $\mathbf{-2.9^*}$ & $\mathbf{-16.5^*}$ & $\mathbf{-9.7^*}$ & $\mathbf{-15.9^*}$ & $\mathbf{-16.1^*}$ \\
 &  & {\tiny$[-45.0,-26.4]$} & {\tiny$[-46.8,-26.4]$} & {\tiny$[-6.3,-0.2]$} & {\tiny$[-25.5,-7.1]$} & {\tiny$[-16.2,-3.7]$} & {\tiny$[-26.2,-6.4]$} & {\tiny$[-24.2,-7.7]$} \\
\midrule
\multirow{6}{*}{\texttt{D}} & Clamp non-query ($a$ \& $z$) & $\mathbf{+5.5^*}$ & $\mathbf{+5.0^*}$ & $\mathbf{+9.7^*}$ & $+0.3$ & $-0.2$ & $\mathbf{-29.6^*}$ & $\mathbf{-33.2^*}$ \\
 &  & {\tiny$[+1.7,+10.3]$} & {\tiny$[+1.3,+9.4]$} & {\tiny$[+5.5,+15.4]$} & {\tiny$[-1.3,+1.7]$} & {\tiny$[-1.0,+0.6]$} & {\tiny$[-33.9,-25.1]$} & {\tiny$[-36.8,-29.5]$} \\
 & Clamp non-query $a$ only & $\mathbf{+3.9^*}$ & $\mathbf{+3.3^*}$ & $\mathbf{+2.8^*}$ & $+0.2$ & $+0.0$ & $\mathbf{-33.3^*}$ & $\mathbf{-34.6^*}$ \\
 &  & {\tiny$[+1.2,+7.3]$} & {\tiny$[+0.7,+6.6]$} & {\tiny$[+1.6,+4.5]$} & {\tiny$[-0.3,+0.7]$} & {\tiny$[-0.4,+0.4]$} & {\tiny$[-42.3,-25.3]$} & {\tiny$[-41.5,-27.9]$} \\
 & Clamp non-query $z$ only & $\mathbf{+4.6^*}$ & $\mathbf{+4.5^*}$ & $\mathbf{+8.5^*}$ & $+0.2$ & $+0.0$ & $\mathbf{-8.7^*}$ & $\mathbf{-9.9^*}$ \\
 &  & {\tiny$[+1.3,+8.7]$} & {\tiny$[+1.3,+8.5]$} & {\tiny$[+4.4,+14.1]$} & {\tiny$[-1.1,+1.4]$} & {\tiny$[-0.7,+0.8]$} & {\tiny$[-21.5,-1.3]$} & {\tiny$[-20.5,-3.6]$} \\
\midrule
\multirow{4}{*}{\texttt{D-both}} & Clamp non-query ($a$ \& $z$) & $+0.7$ & $+0.4$ & $\mathbf{+1.2^*}$ & --- & --- & --- & --- \\
 &  & {\tiny$[-0.1,+1.6]$} & {\tiny$[-0.3,+1.2]$} & {\tiny$[+0.2,+2.4]$} &  &  &  &  \\
 & Clamp non-query $z$ only & $+0.1$ & $-0.2$ & $+0.7$ & --- & --- & --- & --- \\
 &  & {\tiny$[-0.9,+1.2]$} & {\tiny$[-1.1,+0.5]$} & {\tiny$[-0.6,+2.1]$} &  &  &  &  \\
\bottomrule
\end{tabular}
\end{center}
\end{table}

\begin{table}[htbp]
\caption{Query-token averages over rounds 24--64 and full-state perturbation gains $\rho$ at four rounds (ten seeds). Lost given solved is the mean across seeds of the fraction incorrect at round 64 among instances solved by round 32.}
\label{tab:app_geometry}
\begin{center}
\scriptsize
\setlength{\tabcolsep}{3.8pt}
\begin{tabular}{llrrrrrrrrr}
\toprule
Suite & Variant & $\cos(s,\Delta)$ & $\lVert\Delta\rVert/\lVert s\rVert$ & $\bar{g}$ & $\mathrm{ch\_std}$ & Rel.\ disp. & LN gain & $\rho_{\mathrm{rand}}$ & $\rho_{\mathrm{radial}}$ & Lost $|$ solved \\
\midrule
\multirow{7}{*}{\texttt{Sudoku-Dev}} & \texttt{A} & $+0.976$ & $0.172$ & $0.839$ & $0.135$ & $0.0250$ & --- & $0.901$ & $0.867$ & $35.3\%$ \\
 & \texttt{B-lin} & $+0.987$ & $1.079$ & $0.664$ & $0.112$ & $0.0152$ & $0.490$ & $0.782$ & $0.467$ & $1.3\%$ \\
 & \texttt{B-0} & $+0.984$ & $1.138$ & $1.000$ & $0.000$ & $0.0308$ & $0.481$ & $0.665$ & $0.190$ & $0.2\%$ \\
 & \texttt{B} & $+0.982$ & $0.937$ & $0.595$ & $0.000$ & $0.0134$ & $0.523$ & $0.809$ & $0.561$ & $4.8\%$ \\
 & \texttt{D} & $+0.914$ & $0.294$ & $0.719$ & $0.242$ & $0.0181$ & $0.642$ & $0.906$ & $0.807$ & $7.2\%$ \\
 & \texttt{D-both} & $+0.970$ & $1.056$ & $0.708$ & $0.155$ & $0.0145$ & $0.503$ & $0.771$ & $0.489$ & $1.8\%$ \\
 & \texttt{T} & $+0.968$ & $1.135$ & $1.000$ & $0.000$ & $0.0155$ & $0.493$ & $0.661$ & $0.146$ & $0.5\%$ \\
\midrule
\multirow{7}{*}{\texttt{TreeMaze-13}} & \texttt{A} & $+0.879$ & $0.225$ & $0.451$ & $0.340$ & $0.0119$ & --- & $0.921$ & $0.888$ & $41.1\%$ \\
 & \texttt{B-lin} & $+0.886$ & $2.018$ & $0.301$ & $0.305$ & $0.0061$ & $0.346$ & $0.861$ & $0.778$ & $\mathbf{9.2\%}$ \\
 & \texttt{B-0} & $+0.988$ & $1.617$ & $1.000$ & $0.000$ & $0.0255$ & $0.387$ & $0.525$ & $0.271$ & $46.2\%$ \\
 & \texttt{B} & $+0.933$ & $2.168$ & $0.129$ & $0.000$ & $0.0063$ & $0.337$ & $0.923$ & $0.891$ & $19.6\%$ \\
 & \texttt{D} & $+0.811$ & $0.306$ & $0.352$ & $0.352$ & $0.0129$ & $0.369$ & $1.000$ & $0.874$ & $14.5\%$ \\
 & \texttt{D-both} & $+0.866$ & $2.129$ & $0.352$ & $0.334$ & $0.0163$ & $0.357$ & $0.828$ & $0.739$ & $22.9\%$ \\
 & \texttt{T} & $+0.984$ & $1.618$ & $1.000$ & $0.000$ & $0.0163$ & $0.391$ & $0.521$ & $0.242$ & $44.3\%$ \\
\midrule
\multirow{4}{*}{\texttt{3-SAT-18v}} & \texttt{A} & $+0.739$ & $0.216$ & $0.627$ & $0.344$ & $0.0784$ & --- & $0.912$ & $0.886$ & $27.7\%$ \\
 & \texttt{B-lin} & $+0.836$ & $2.323$ & $0.581$ & $0.315$ & $0.1180$ & $0.327$ & $0.680$ & $0.458$ & $2.5\%$ \\
 & \texttt{B-0} & $+0.866$ & $2.008$ & $1.000$ & $0.000$ & $0.1306$ & $0.365$ & $0.500$ & $0.211$ & $3.1\%$ \\
 & \texttt{T} & $+0.890$ & $1.793$ & $1.000$ & $0.000$ & $0.1027$ & $0.375$ & $0.541$ & $0.226$ & $0.1\%$ \\
\bottomrule
\end{tabular}
\end{center}
\end{table}

\section{Explicit Conflict Features in Sudoku}
\label{app:conflict_variant}
\setcounter{table}{0}\setcounter{figure}{0}

The Sudoku control \texttt{D-conf} ($82{,}434$ parameters) adds three expected collision features to both gates of \texttt{D}. For each row, column or box peer set $\mathcal{N}_u(i)$, the feature is $\frac{1}{2}\sum_{j\in\mathcal{N}_u(i)}\sum_{c=1}^{9}p_i(c)p_j(c)$. Here $p_i(c)$ denotes the probability of digit $c$ at cell $i$, which is excluded from its own peer sets.

Across ten seeds the round-64 differences from \texttt{D} are $-0.66\pp$ $[-10.29,+7.50]$ on Heldout, $-0.21\pp$ $[-9.71,+8.28]$ on Dev, $+5.86\pp$ on LowClue and $+0.25\pp$ on Original. All four intervals span zero. This control leaves open whether other conflict information or encodings would help.

\section{Data Difficulty and Training Protocol in Sudoku (\texorpdfstring{\texttt{E6}}{E6})}
\label{app:e6_protocol}
\setcounter{table}{0}\setcounter{figure}{0}

\begin{figure}[htbp]
\begin{center}
\includegraphics[width=\textwidth]{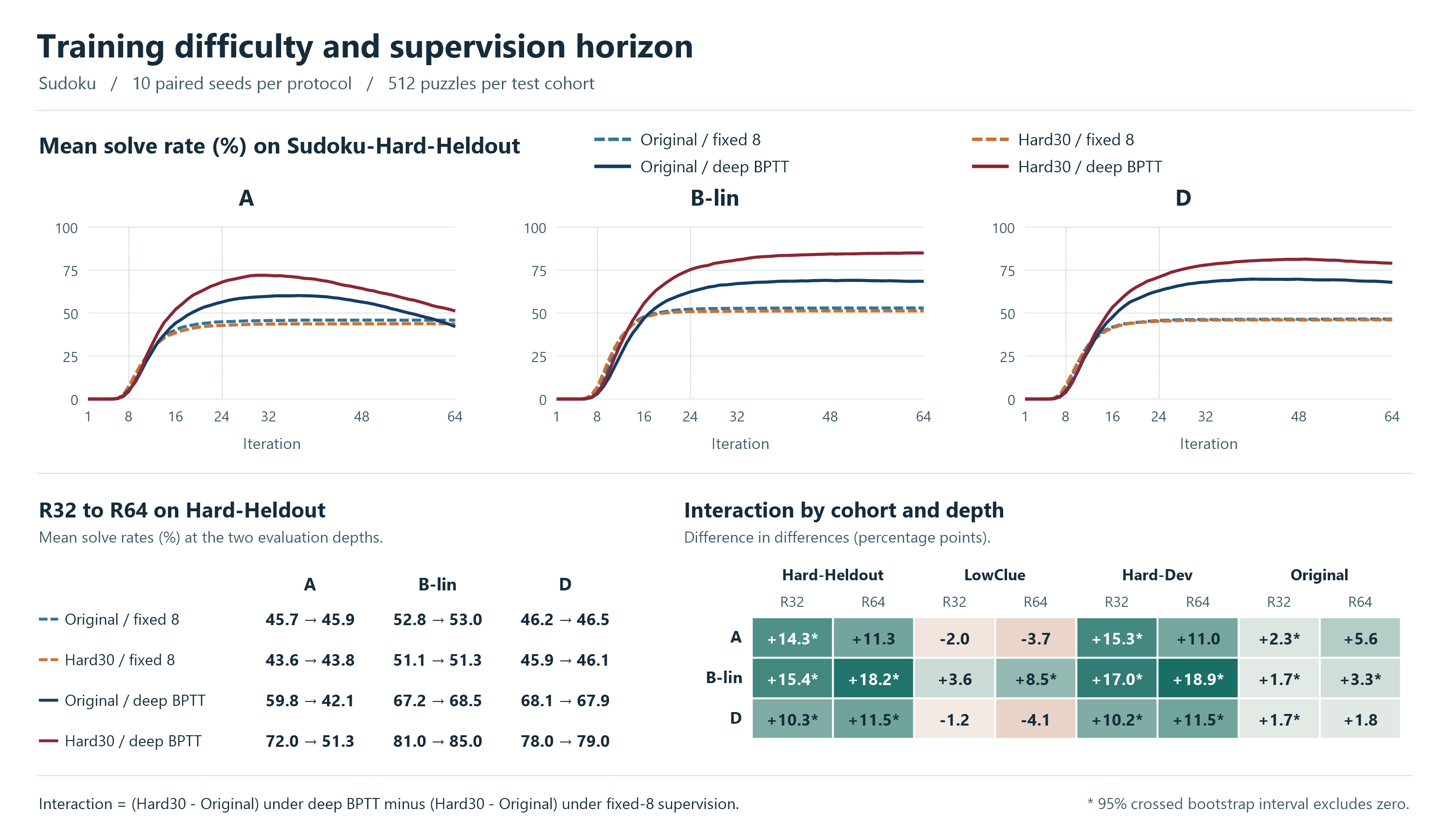}
\end{center}
\caption{Sudoku training protocol and data difficulty. The upper panels trace Heldout solve rates through round 64. The lower panels compare rounds 32 and 64 and show the interaction in pp across all four suites. Each cell uses ten paired seeds. Stars mark pointwise $95\%$ crossed intervals excluding zero.}
\label{fig:e6_interaction}
\end{figure}

\paragraph{Factorial design.}
The $2\times2$ design crosses \texttt{orig} (2,048 standard boards) and \texttt{hard30} (1,434 standard and 614 singles-stalled boards) with \texttt{loss8} and \texttt{deep\_bptt} (Section~\ref{sec:protocol}). The former uses only round-8 supervision. The latter changes prefix sampling, supervision depth, intermediate loss and the monotonicity penalty. The 120 fits comprise 80 new runs and 40 archived checkpoints, for three architectures, four protocols and ten paired seeds. Four suites yield 480 model--suite evaluations (Figure~\ref{fig:e6_interaction}, Tables~\ref{tab:app_e6_means} and~\ref{tab:app_e6_contrasts}). Bootstrap resampling uses seed 20261204. The later validation winners were outside this factorial.

\paragraph{Fixed round-8 supervision.}
The three Heldout $R_{64}$ estimates for \texttt{hard30} minus \texttt{orig} are $-2.15\pp$ $[-6.05,+1.82]$ for \texttt{A}, $-1.72\pp$ $[-5.66,+2.19]$ for \texttt{B-lin} and $-0.39\pp$ $[-4.28,+3.55]$ for \texttt{D}. Although round-8 blank cross-entropy falls in each model, the fraction of its own wrong blanks that keep the same wrong digit through round 64 rises, from $48.17\%$ to $52.73\%$, $44.48\%$ to $49.92\%$ and $48.90\%$ to $52.41\%$, respectively. These fractions condition on different error sets. Under \texttt{orig} with \texttt{loss8}, $R_{64}-R_{24}$ on Heldout is $+0.96\pp$ $[+0.43, +1.62]$, $+0.70\pp$ $[+0.25, +1.15]$ and $+0.78\pp$ $[+0.35, +1.37]$ in the same order.

\paragraph{Interaction with the deep training protocol.}
The within-architecture contrast is $(\texttt{hard30}-\texttt{orig})_{\texttt{deep\_bptt}}-(\texttt{hard30}-\texttt{orig})_{\texttt{loss8}}$. On Heldout its round-32 estimates are $+14.28$, $+15.45$ and $+10.29\pp$ for \texttt{A}, \texttt{B-lin} and \texttt{D}. All three intervals are positive. At round 64 the point estimate for \texttt{A} is smaller and the interval wider ($+11.31\pp$ $[-5.76,+27.17]$). Under \texttt{hard30} with \texttt{deep\_bptt}, $R_{64}-R_{24}$ is $-16.82\pp$ $[-30.88, -3.91]$ for \texttt{A}, $+9.61\pp$ $[+7.73, +11.56]$ for \texttt{B-lin} and $+7.95\pp$ $[+2.93, +12.36]$ for \texttt{D}. On LowClue only the \texttt{B-lin} interaction has a positive interval at round 64 ($+8.54\pp$ $[+2.15,+15.92]$).

\paragraph{Training on standard boards alone.}
Under \texttt{orig} with \texttt{deep\_bptt}, $R_{64}-R_{24}$ for \texttt{A} is $-14.37\pp$ $[-24.88, -4.77]$ on Heldout, $-7.79\pp$ $[-10.39, -5.21]$ on LowClue and $-10.94\pp$ $[-17.64, -5.33]$ on Original. For \texttt{B-lin} we find $+6.04\pp$ $[+4.30, +7.93]$ on Heldout and $+13.34\pp$ $[+9.65, +17.40]$ on LowClue. The round-64 gap on Original is $+9.53\pp$ $[+3.75, +16.43]$. Thus default \texttt{A} can lose accuracy after round 24 even without the harder training examples.

\begin{table}[htbp]
\caption{Ten-seed protocol outcomes across all $48$ ($\text{cohort}\times\text{architecture}\times\text{data}\times\text{supervision}$) cells (\texttt{E6}, ten paired seeds, $17\text{--}139$). Solve rates and $V_{64}$ are in $\%$, $R_{64}\!-\!R_{24}$ in $\pp$, $\mathrm{CE}_8$ in nats per blank, and Fixed$_8$ is the descriptive percentage of each model's $R_8$ blank errors retaining the identical wrong digit across $R_9\text{--}R_{64}$.}
\label{tab:app_e6_means}
\begin{center}
\footnotesize
\setlength{\tabcolsep}{2.7pt}
\begin{tabular}{lllrrrrrrrr}
\toprule
Cohort & Arch. & Protocol & $R_8$ & $R_{24}$ & $R_{32}$ & $R_{64}$ & $R_{64}\!-\!R_{24}$ & $V_{64}$ & $\mathrm{CE}_8$ & Fixed$_8$ \\
\midrule
\multirow{12}{*}{\texttt{Heldout}} & \multirow{4}{*}{\texttt{A}} & \texttt{orig}$+$\texttt{loss8} & $6.02$ & $44.98$ & $45.68$ & $45.94$ & $+0.96$ & $46.00$ & $0.946$ & $48.17$ \\
 & & \texttt{hard30}$+$\texttt{loss8} & $7.58$ & $42.81$ & $43.59$ & $43.79$ & $+0.98$ & $43.93$ & $0.903$ & $52.73$ \\
 & & \texttt{orig}$+$\texttt{deep} & $5.29$ & $56.48$ & $59.79$ & $42.11$ & $-14.37$ & $64.67$ & $0.604$ & $17.95$ \\
 & & \texttt{hard30}$+$\texttt{deep} & $4.57$ & $68.09$ & $71.97$ & $51.27$ & $-16.82$ & $79.67$ & $0.502$ & $7.85$ \\
 & \multirow{4}{*}{\texttt{B-lin}} & \texttt{orig}$+$\texttt{loss8} & $5.64$ & $52.29$ & $52.77$ & $52.99$ & $+0.70$ & $53.16$ & $0.767$ & $44.48$ \\
 & & \texttt{hard30}$+$\texttt{loss8} & $7.15$ & $50.90$ & $51.13$ & $51.27$ & $+0.37$ & $51.29$ & $0.698$ & $49.92$ \\
 & & \texttt{orig}$+$\texttt{deep} & $3.09$ & $62.46$ & $67.21$ & $68.50$ & $+6.04$ & $71.54$ & $0.526$ & $20.38$ \\
 & & \texttt{hard30}$+$\texttt{deep} & $3.67$ & $75.41$ & $81.02$ & $\mathbf{85.02}$ & $+9.61$ & $\mathbf{85.94}$ & $0.463$ & $11.37$ \\
 & \multirow{4}{*}{\texttt{D}} & \texttt{orig}$+$\texttt{loss8} & $6.00$ & $45.72$ & $46.23$ & $46.50$ & $+0.78$ & $46.56$ & $0.912$ & $48.90$ \\
 & & \texttt{hard30}$+$\texttt{loss8} & $8.16$ & $45.27$ & $45.88$ & $46.11$ & $+0.84$ & $46.13$ & $0.848$ & $52.41$ \\
 & & \texttt{orig}$+$\texttt{deep} & $4.77$ & $63.07$ & $68.07$ & $67.93$ & $+4.86$ & $73.16$ & $0.567$ & $16.36$ \\
 & & \texttt{hard30}$+$\texttt{deep} & $4.04$ & $71.09$ & $78.01$ & $79.04$ & $+7.95$ & $84.71$ & $0.479$ & $8.87$ \\
\midrule
\multirow{12}{*}{\texttt{LowClue}} & \multirow{4}{*}{\texttt{A}} & \texttt{orig}$+$\texttt{loss8} & $0.00$ & $9.98$ & $10.88$ & $11.04$ & $+1.05$ & $11.05$ & $1.504$ & $44.89$ \\
 & & \texttt{hard30}$+$\texttt{loss8} & $0.02$ & $10.55$ & $12.23$ & $12.79$ & $+2.25$ & $12.83$ & $1.339$ & $45.70$ \\
 & & \texttt{orig}$+$\texttt{deep} & $0.00$ & $13.36$ & $15.39$ & $5.57$ & $-7.79$ & $18.55$ & $0.983$ & $15.90$ \\
 & & \texttt{hard30}$+$\texttt{deep} & $0.00$ & $14.32$ & $14.73$ & $3.61$ & $-10.70$ & $21.70$ & $0.865$ & $13.64$ \\
 & \multirow{4}{*}{\texttt{B-lin}} & \texttt{orig}$+$\texttt{loss8} & $0.00$ & $12.40$ & $12.95$ & $13.14$ & $+0.74$ & $13.16$ & $1.388$ & $46.37$ \\
 & & \texttt{hard30}$+$\texttt{loss8} & $0.02$ & $14.55$ & $15.41$ & $15.68$ & $+1.13$ & $15.78$ & $1.080$ & $45.84$ \\
 & & \texttt{orig}$+$\texttt{deep} & $0.00$ & $19.02$ & $26.00$ & $32.36$ & $+13.34$ & $33.38$ & $0.923$ & $23.98$ \\
 & & \texttt{hard30}$+$\texttt{deep} & $0.00$ & $21.11$ & $32.09$ & $\mathbf{43.44}$ & $+22.32$ & $\mathbf{45.27}$ & $0.843$ & $21.37$ \\
 & \multirow{4}{*}{\texttt{D}} & \texttt{orig}$+$\texttt{loss8} & $0.02$ & $10.61$ & $11.13$ & $11.27$ & $+0.66$ & $11.27$ & $1.454$ & $45.21$ \\
 & & \texttt{hard30}$+$\texttt{loss8} & $0.02$ & $11.04$ & $12.07$ & $12.44$ & $+1.41$ & $12.44$ & $1.247$ & $47.16$ \\
 & & \texttt{orig}$+$\texttt{deep} & $0.00$ & $15.47$ & $20.49$ & $21.41$ & $+5.94$ & $26.88$ & $0.950$ & $20.73$ \\
 & & \texttt{hard30}$+$\texttt{deep} & $0.00$ & $16.02$ & $20.18$ & $18.48$ & $+2.46$ & $27.77$ & $0.855$ & $19.51$ \\
\midrule
\multirow{12}{*}{\texttt{Hard-Dev}} & \multirow{4}{*}{\texttt{A}} & \texttt{orig}$+$\texttt{loss8} & $5.49$ & $46.13$ & $46.84$ & $47.17$ & $+1.04$ & $47.23$ & $0.919$ & $46.96$ \\
 & & \texttt{hard30}$+$\texttt{loss8} & $8.34$ & $43.46$ & $43.96$ & $44.08$ & $+0.62$ & $44.16$ & $0.903$ & $53.03$ \\
 & & \texttt{orig}$+$\texttt{deep} & $4.65$ & $58.16$ & $61.33$ & $44.28$ & $-13.89$ & $65.76$ & $0.591$ & $17.10$ \\
 & & \texttt{hard30}$+$\texttt{deep} & $5.29$ & $69.02$ & $73.73$ & $52.23$ & $-16.80$ & $80.10$ & $0.494$ & $8.06$ \\
 & \multirow{4}{*}{\texttt{B-lin}} & \texttt{orig}$+$\texttt{loss8} & $5.27$ & $52.30$ & $52.71$ & $52.97$ & $+0.66$ & $53.05$ & $0.776$ & $43.81$ \\
 & & \texttt{hard30}$+$\texttt{loss8} & $8.55$ & $50.59$ & $51.02$ & $51.17$ & $+0.59$ & $51.21$ & $0.690$ & $49.75$ \\
 & & \texttt{orig}$+$\texttt{deep} & $2.89$ & $63.07$ & $67.36$ & $69.18$ & $+6.11$ & $71.56$ & $0.524$ & $18.96$ \\
 & & \texttt{hard30}$+$\texttt{deep} & $4.69$ & $76.97$ & $82.68$ & $\mathbf{86.29}$ & $+9.32$ & $\mathbf{87.38}$ & $0.450$ & $10.32$ \\
 & \multirow{4}{*}{\texttt{D}} & \texttt{orig}$+$\texttt{loss8} & $6.56$ & $46.41$ & $47.01$ & $47.21$ & $+0.80$ & $47.23$ & $0.883$ & $48.13$ \\
 & & \texttt{hard30}$+$\texttt{loss8} & $8.75$ & $45.66$ & $46.21$ & $46.33$ & $+0.66$ & $46.33$ & $0.837$ & $52.30$ \\
 & & \texttt{orig}$+$\texttt{deep} & $4.38$ & $65.64$ & $69.65$ & $68.79$ & $+3.14$ & $73.75$ & $0.564$ & $16.45$ \\
 & & \texttt{hard30}$+$\texttt{deep} & $5.14$ & $73.28$ & $79.08$ & $79.38$ & $+6.09$ & $85.49$ & $0.470$ & $8.68$ \\
\midrule
\multirow{12}{*}{\texttt{Original}} & \multirow{4}{*}{\texttt{A}} & \texttt{orig}$+$\texttt{loss8} & $81.48$ & $95.37$ & $95.39$ & $95.41$ & $+0.04$ & $95.41$ & $0.101$ & $29.49$ \\
 & & \texttt{hard30}$+$\texttt{loss8} & $81.02$ & $94.02$ & $94.12$ & $94.16$ & $+0.14$ & $94.16$ & $0.113$ & $35.13$ \\
 & & \texttt{orig}$+$\texttt{deep} & $83.61$ & $98.16$ & $98.22$ & $87.23$ & $-10.94$ & $98.50$ & $0.063$ & $7.46$ \\
 & & \texttt{hard30}$+$\texttt{deep} & $83.65$ & $99.10$ & $99.22$ & $91.58$ & $-7.52$ & $99.63$ & $0.054$ & $1.60$ \\
 & \multirow{4}{*}{\texttt{B-lin}} & \texttt{orig}$+$\texttt{loss8} & $83.46$ & $96.60$ & $96.56$ & $96.50$ & $-0.10$ & $96.64$ & $0.078$ & $26.84$ \\
 & & \texttt{hard30}$+$\texttt{loss8} & $82.75$ & $95.68$ & $95.76$ & $95.78$ & $+0.10$ & $95.80$ & $0.077$ & $30.37$ \\
 & & \texttt{orig}$+$\texttt{deep} & $83.24$ & $99.00$ & $98.81$ & $96.76$ & $-2.25$ & $99.18$ & $0.051$ & $6.80$ \\
 & & \texttt{hard30}$+$\texttt{deep} & $85.12$ & $99.63$ & $99.69$ & $\mathbf{99.36}$ & $-0.27$ & $\mathbf{99.84}$ & $0.046$ & $1.49$ \\
 & \multirow{4}{*}{\texttt{D}} & \texttt{orig}$+$\texttt{loss8} & $82.32$ & $95.53$ & $95.55$ & $95.55$ & $+0.02$ & $95.61$ & $0.094$ & $31.28$ \\
 & & \texttt{hard30}$+$\texttt{loss8} & $81.89$ & $94.51$ & $94.53$ & $94.53$ & $+0.02$ & $94.53$ & $0.103$ & $36.06$ \\
 & & \texttt{orig}$+$\texttt{deep} & $83.67$ & $98.79$ & $98.87$ & $97.68$ & $-1.11$ & $99.20$ & $0.056$ & $4.55$ \\
 & & \texttt{hard30}$+$\texttt{deep} & $84.02$ & $99.59$ & $99.57$ & $98.46$ & $-1.13$ & $99.77$ & $0.049$ & $1.17$ \\
\bottomrule
\end{tabular}
\end{center}
\end{table}

\begin{table}[htbp]
\caption{Paired protocol effects, interactions and architecture gaps in pp for ten seeds. Brackets give pointwise $95\%$ crossed intervals. Signs count negative, zero and positive pairs. A star indicates an interval excluding zero.}
\label{tab:app_e6_contrasts}
\begin{center}
\scriptsize
\setlength{\tabcolsep}{2.4pt}
\begin{tabular}{llrrrrrr}
\toprule
 & & \multicolumn{3}{c}{$R_{32}$ ($10$ paired seeds)} & \multicolumn{3}{c}{$R_{64}$ ($10$ paired seeds)} \\
\cmidrule(lr){3-5}\cmidrule(lr){6-8}
Cohort $\cdot$ Arch.\ / Pair & Contrast & Diff. & Crossed $95\%$ CI & $-/0/+$ & Diff. & Crossed $95\%$ CI & $-/0/+$ \\
\midrule
\multirow{3}{*}{\texttt{Heldout} $\cdot$ \texttt{A}} & $(\texttt{hard30}-\texttt{orig})_{\texttt{loss8}}$ & $-2.09$ & $[-5.96, +1.82]$ & $6/0/4$ & $-2.15$ & $[-6.05, +1.82]$ & $6/0/4$ \\
 & $(\texttt{hard30}-\texttt{orig})_{\texttt{deep}}$ & $\mathbf{+12.19^*}$ & $[+7.25, +16.70]$ & $1/0/9$ & $+9.16$ & $[-8.03, +25.23]$ & $4/0/6$ \\
 & $2\times 2$ Interaction $\mathrm{DiD}$ & $\mathbf{+14.28^*}$ & $[+9.20, +19.38]$ & $0/0/10$ & $+11.31$ & $[-5.76, +27.17]$ & $4/0/6$ \\
\multirow{3}{*}{\texttt{Heldout} $\cdot$ \texttt{B-lin}} & $(\texttt{hard30}-\texttt{orig})_{\texttt{loss8}}$ & $-1.64$ & $[-5.55, +2.21]$ & $7/0/3$ & $-1.72$ & $[-5.66, +2.19]$ & $7/0/3$ \\
 & $(\texttt{hard30}-\texttt{orig})_{\texttt{deep}}$ & $\mathbf{+13.81^*}$ & $[+10.08, +17.75]$ & $0/0/10$ & $\mathbf{+16.52^*}$ & $[+12.89, +20.41]$ & $0/0/10$ \\
 & $2\times 2$ Interaction $\mathrm{DiD}$ & $\mathbf{+15.45^*}$ & $[+9.61, +21.72]$ & $0/0/10$ & $\mathbf{+18.24^*}$ & $[+12.17, +24.67]$ & $0/0/10$ \\
\multirow{3}{*}{\texttt{Heldout} $\cdot$ \texttt{D}} & $(\texttt{hard30}-\texttt{orig})_{\texttt{loss8}}$ & $-0.35$ & $[-4.18, +3.55]$ & $6/0/4$ & $-0.39$ & $[-4.28, +3.55]$ & $6/0/4$ \\
 & $(\texttt{hard30}-\texttt{orig})_{\texttt{deep}}$ & $\mathbf{+9.94^*}$ & $[+6.68, +13.18]$ & $0/0/10$ & $\mathbf{+11.11^*}$ & $[+4.79, +16.99]$ & $1/0/9$ \\
 & $2\times 2$ Interaction $\mathrm{DiD}$ & $\mathbf{+10.29^*}$ & $[+5.98, +14.71]$ & $0/0/10$ & $\mathbf{+11.50^*}$ & $[+5.35, +17.97]$ & $1/0/9$ \\
\midrule
\multirow{3}{*}{\texttt{LowClue} $\cdot$ \texttt{A}} & $(\texttt{hard30}-\texttt{orig})_{\texttt{loss8}}$ & $+1.35$ & $[-1.70, +4.34]$ & $1/0/9$ & $+1.76$ & $[-1.33, +4.86]$ & $1/1/8$ \\
 & $(\texttt{hard30}-\texttt{orig})_{\texttt{deep}}$ & $-0.66$ & $[-6.86, +5.25]$ & $4/0/6$ & $-1.95$ & $[-6.29, +1.76]$ & $5/2/3$ \\
 & $2\times 2$ Interaction $\mathrm{DiD}$ & $-2.01$ & $[-8.20, +3.79]$ & $4/1/5$ & $-3.71$ & $[-8.91, +1.19]$ & $8/0/2$ \\
\multirow{3}{*}{\texttt{LowClue} $\cdot$ \texttt{B-lin}} & $(\texttt{hard30}-\texttt{orig})_{\texttt{loss8}}$ & $+2.46$ & $[-0.21, +5.23]$ & $3/0/7$ & $+2.54$ & $[-0.16, +5.33]$ & $3/0/7$ \\
 & $(\texttt{hard30}-\texttt{orig})_{\texttt{deep}}$ & $\mathbf{+6.09^*}$ & $[+1.13, +11.60]$ & $2/0/8$ & $\mathbf{+11.07^*}$ & $[+5.55, +17.40]$ & $1/0/9$ \\
 & $2\times 2$ Interaction $\mathrm{DiD}$ & $+3.63$ & $[-2.79, +10.55]$ & $4/0/6$ & $\mathbf{+8.54^*}$ & $[+2.15, +15.92]$ & $1/0/9$ \\
\multirow{3}{*}{\texttt{LowClue} $\cdot$ \texttt{D}} & $(\texttt{hard30}-\texttt{orig})_{\texttt{loss8}}$ & $+0.94$ & $[-1.99, +3.91]$ & $5/1/4$ & $+1.17$ & $[-1.88, +4.26]$ & $5/0/5$ \\
 & $(\texttt{hard30}-\texttt{orig})_{\texttt{deep}}$ & $-0.31$ & $[-9.53, +8.34]$ & $3/0/7$ & $-2.93$ & $[-14.04, +6.84]$ & $3/1/6$ \\
 & $2\times 2$ Interaction $\mathrm{DiD}$ & $-1.25$ & $[-10.66, +8.14]$ & $4/0/6$ & $-4.10$ & $[-14.55, +5.20]$ & $5/0/5$ \\
\midrule
\texttt{Hard-Dev} $\cdot$ \texttt{A} & $2\times 2$ Interaction $\mathrm{DiD}$ & $\mathbf{+15.27^*}$ & $[+9.61, +21.15]$ & $0/0/10$ & $+11.04$ & $[-5.86, +26.46]$ & $3/0/7$ \\
\texttt{Hard-Dev} $\cdot$ \texttt{B-lin} & $2\times 2$ Interaction $\mathrm{DiD}$ & $\mathbf{+17.01^*}$ & $[+11.64, +22.68]$ & $0/0/10$ & $\mathbf{+18.91^*}$ & $[+13.91, +24.00]$ & $0/0/10$ \\
\texttt{Hard-Dev} $\cdot$ \texttt{D} & $2\times 2$ Interaction $\mathrm{DiD}$ & $\mathbf{+10.23^*}$ & $[+6.02, +14.45]$ & $0/0/10$ & $\mathbf{+11.46^*}$ & $[+5.00, +17.95]$ & $1/0/9$ \\
\texttt{Original} $\cdot$ \texttt{A} & $2\times 2$ Interaction $\mathrm{DiD}$ & $\mathbf{+2.27^*}$ & $[+0.59, +4.04]$ & $1/0/9$ & $+5.61$ & $[-2.81, +14.10]$ & $3/0/7$ \\
\texttt{Original} $\cdot$ \texttt{B-lin} & $2\times 2$ Interaction $\mathrm{DiD}$ & $\mathbf{+1.68^*}$ & $[+0.14, +3.32]$ & $3/0/7$ & $\mathbf{+3.32^*}$ & $[+0.74, +6.31]$ & $2/0/8$ \\
\texttt{Original} $\cdot$ \texttt{D} & $2\times 2$ Interaction $\mathrm{DiD}$ & $\mathbf{+1.72^*}$ & $[+0.35, +3.11]$ & $0/1/9$ & $+1.80$ & $[-1.05, +4.59]$ & $2/0/8$ \\
\midrule
\multirow{4}{*}{\texttt{Heldout} $\cdot$ \texttt{B-lin}$-$\texttt{A}} & \texttt{orig}$+$\texttt{loss8} & $\mathbf{+7.09^*}$ & $[+3.85, +10.33]$ & $0/0/10$ & $\mathbf{+7.05^*}$ & $[+3.75, +10.37]$ & $0/0/10$ \\
 & \texttt{hard30}$+$\texttt{loss8} & $\mathbf{+7.54^*}$ & $[+4.59, +10.41]$ & $0/0/10$ & $\mathbf{+7.48^*}$ & $[+4.51, +10.39]$ & $0/0/10$ \\
 & \texttt{orig}$+$\texttt{deep\_bptt} & $\mathbf{+7.42^*}$ & $[+3.71, +11.13]$ & $1/0/9$ & $\mathbf{+26.39^*}$ & $[+15.80, +37.48]$ & $0/0/10$ \\
 & \texttt{hard30}$+$\texttt{deep\_bptt} & $\mathbf{+9.04^*}$ & $[+4.36, +14.26]$ & $0/0/10$ & $\mathbf{+33.75^*}$ & $[+19.26, +49.00]$ & $0/0/10$ \\
\multirow{4}{*}{\texttt{LowClue} $\cdot$ \texttt{B-lin}$-$\texttt{A}} & \texttt{orig}$+$\texttt{loss8} & $+2.07$ & $[-0.16, +4.28]$ & $2/1/7$ & $+2.11$ & $[-0.18, +4.38]$ & $2/0/8$ \\
 & \texttt{hard30}$+$\texttt{loss8} & $\mathbf{+3.18^*}$ & $[+0.94, +5.43]$ & $1/0/9$ & $\mathbf{+2.89^*}$ & $[+0.59, +5.20]$ & $1/0/9$ \\
 & \texttt{orig}$+$\texttt{deep\_bptt} & $\mathbf{+10.61^*}$ & $[+5.10, +15.70]$ & $1/0/9$ & $\mathbf{+26.80^*}$ & $[+21.05, +32.54]$ & $0/0/10$ \\
 & \texttt{hard30}$+$\texttt{deep\_bptt} & $\mathbf{+17.36^*}$ & $[+10.02, +24.69]$ & $0/0/10$ & $\mathbf{+39.82^*}$ & $[+34.82, +44.38]$ & $0/0/10$ \\
\bottomrule
\end{tabular}
\end{center}
\end{table}

\clearpage
\section{Validation Selection and Paired Confirmation}
\label{app:e9_hparam}
\setcounter{table}{0}\setcounter{figure}{0}

\subsection{Earlier Sudoku and Maze Search (\texorpdfstring{\texttt{E9}}{E9})}
\begin{figure}[tbp]
\begin{center}
\includegraphics[width=\textwidth]{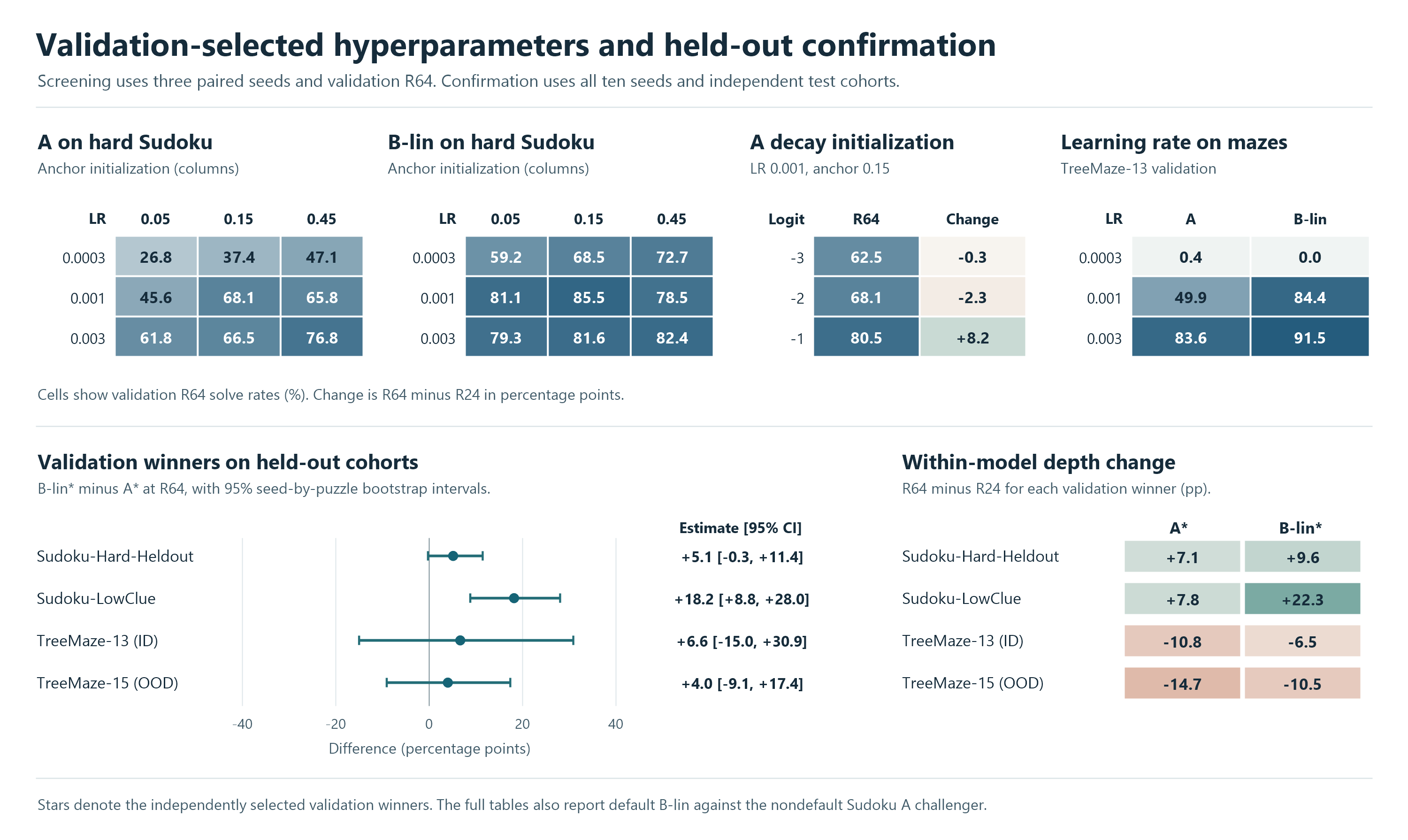}
\end{center}
\caption{Earlier validation search (\texttt{E9}). Upper panels show three-seed validation rates at round 64 for the Sudoku grid, the decay sweep and the maze learning rates. Lower panels give the ten-seed selected-model gap (overlapping the three screening seeds; Table~\ref{tab:app_e9_confirm} adds the disjoint seven-seed subset on the fixed evaluation suites) with crossed intervals and within-model changes from round 24 to round 64.}
\label{fig:e9_validation}
\end{figure}

\begin{figure}[htbp]
\begin{center}
\includegraphics[width=0.92\textwidth]{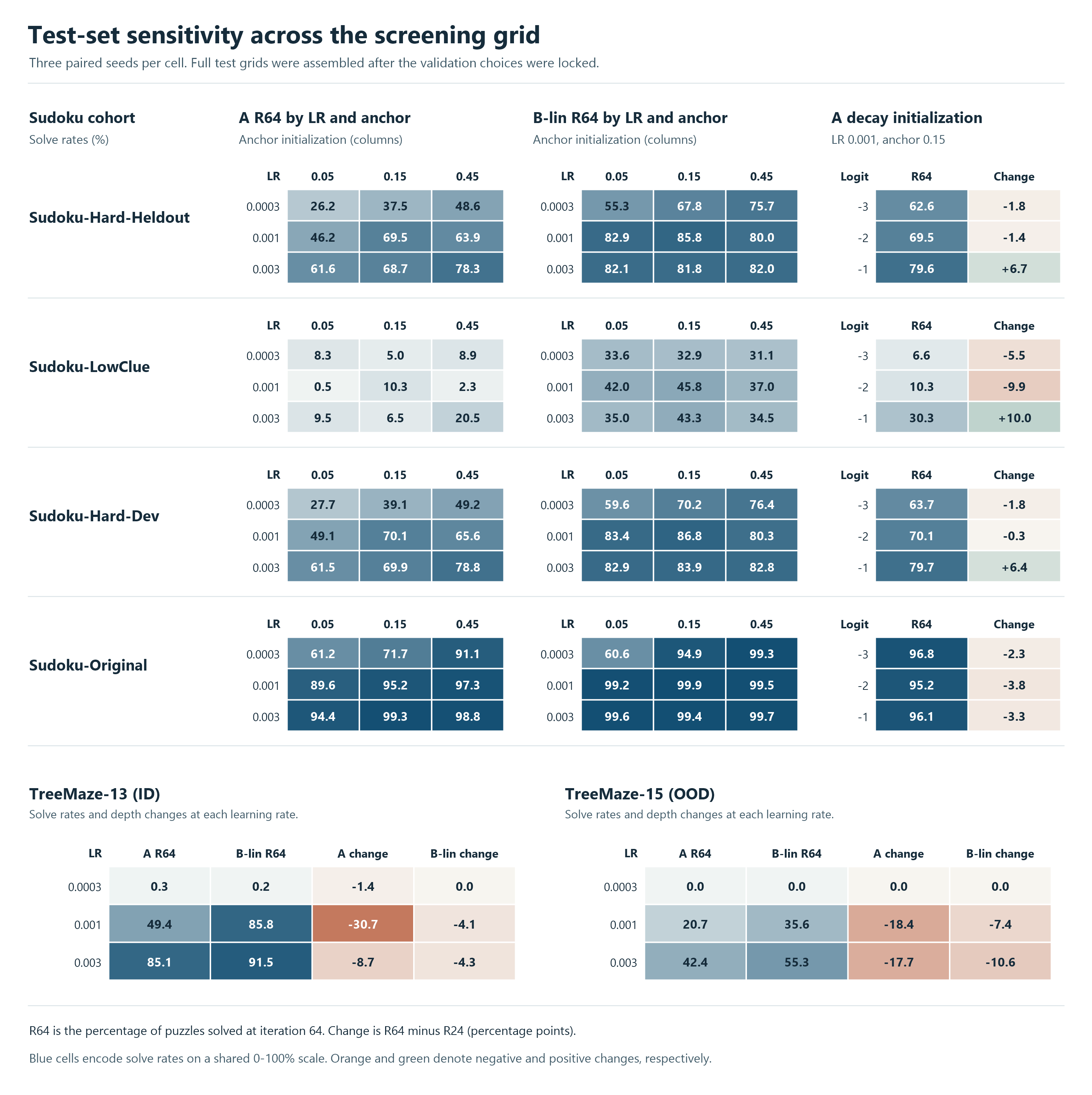}
\end{center}
\caption{Earlier post-lock test sensitivity for seeds 17, 29 and 43. The three-seed mean for \texttt{B-lin} exceeds \texttt{A} in every shared Sudoku cell on Heldout, LowClue and Dev, and in $8/9$ cells on near-saturated \texttt{Sudoku-Original}, where $(3\times 10^{-4}, 0.05)$ gives $60.61\%$ vs.\ $61.20\%$. The lower panels report maze round-64 performance and drift by learning rate.}
\label{fig:e9_test_grid}
\end{figure}

The earlier search ranked configurations separately for each architecture and domain using two validation sets.
\begin{enumerate}
\item \textbf{Sudoku-Hard-Val.} We used seed 20261204 and bucket 8 (SHA-256 prefix \texttt{15d6782e5fdd18e0}). All 256 puzzles have a unique exact-cover solution, stall under singles and occupy distinct solution orbits. They have zero orbit overlap with the eight earlier sets (5,222 distinct prior orbits across 6,656 boards). Clue counts have minimum, median, mean and maximum $27 / 32 / 32.54 / 43$. Mean stalled cells number $25.85$.
\item \textbf{TreeMaze-13-Val.} Seed 20261205 gives 256 distinct $13\times13$ tree mazes (SHA-256 prefix \texttt{2ffb597acb9b49a1}) with 28--52 path steps, mean $39.21$ and at least five junctions. The 16 transformations combining $D_4$ with endpoint swapping give zero orbit overlap with the 2,048 training and 512 ID test mazes.
\end{enumerate}
The 26 candidates in Table~\ref{tab:app_e9_screen} include a Sudoku grid of learning rates $\{0.0003,0.001,0.003\}$ and $\gamma_0\in\{0.05,0.15,0.45\}$ for both models. For \texttt{A} the grid uses $\lambda_0=-2$. Two additional settings use $-3$ and $-1$ at $(0.001,0.15)$. For mazes the earlier search varies only learning rate. Each candidate uses 256 independent validation instances and 768 seed--instance observations across seeds 17, 29 and 43. Ranking uses integer round-64 solve counts, with a preference for defaults in ties. Neither formal validation nor test scores enter this ranking. After locking the winners, we completed the ten-seed cohorts, then evaluated confirmation and the three-seed sensitivity panels (Figures~\ref{fig:e9_validation} and~\ref{fig:e9_test_grid}).

\paragraph{Sudoku ranking and the learned decay coefficient.}
The nine shared grid cells all favor \texttt{B-lin} by mean validation rate. Its default wins with $657/768$. The best \texttt{A} point in that grid scores $590/768$. The additional $\lambda_0=-1$ run wins the earlier \texttt{A} search at $618/768$. The learned channel mean of $\sigma(\lambda)$ is $0.082$ for initialization $-3$, $0.171$ for $-2$ and $0.320$ for $-1$. The effective update depends on $g_t$ as well (Equation~\eqref{eq:decay}). The Heldout mean query gate at round 64 is $0.849$ for default \texttt{A}, $0.720$ for $\texttt{A}^*$ and $0.626$ for $\texttt{B-lin}^*$.

The Heldout $R_{64}$ gap of $+5.12\pp$ $[-0.27,+11.45]$ across ten pairs becomes $+4.63\pp$ $[-1.73,+12.64]$ on the seven seeds excluded from ranking. Two $\texttt{A}^*$ seeds fall by more than ten points from round 32 to 64. For seed $43$ we observe $81.84\%\to 70.51\%$ and for seed $71$ we observe $75.00\%\to 63.28\%$. The percentages of \emph{all} seed--instance pairs solved by round 32 but incorrect at round 64 are $5.33\%$ for $\texttt{A}^*$ and $0.84\%$ for $\texttt{B-lin}^*$ on Heldout and $8.48\%$ and $1.64\%$ on LowClue. The LowClue differences are $+18.16\pp$ $[+8.79,+28.03]$ on ten pairs and $+19.31\pp$ $[+9.07,+29.55]$ on seven.

\paragraph{Mazes at the earlier selected learning rate.}
The rate $0.003$ wins for both $\texttt{A}^*$ ($642/768$) and $\texttt{B-lin}^*$ ($703/768$). We retain both zero-solve fits, seed 59 for $\texttt{A}^*$ and seed 97 for $\texttt{B-lin}^*$. A zero exact-solve rate alone cannot establish numerical divergence. On Maze-13 the ten-pair $R_{64}$ gap is $+6.64\pp$ $[-15.02,+30.86]$ and on Maze-15 it is $+3.98\pp$ $[-9.10,+17.36]$. The fractions of all Maze-13 observations solved by round 32 and lost at round 64 are $13.87\%$ and $9.22\%$ for the two winners (Table~\ref{tab:app_e9_confirm}).

\begin{table}[htbp]
\caption{Earlier grid (\texttt{E9}). Each of 26 configurations uses 256 independent validation instances and 768 seed--instance observations. A dash indicates that \texttt{B-lin} has no decay parameter. Bold identifies each locked validation winner. The last columns give post-lock three-seed test $R_{64}$ in percent with drift in pp for Heldout and LowClue or Maze-13 and Maze-15.}
\label{tab:app_e9_screen}
\begin{center}
\scriptsize
\setlength{\tabcolsep}{2.1pt}
\begin{tabular}{llrrrrrrrrr}
\toprule
Domain / Sweep & Arch. & $\mathrm{lr}$ & $\gamma_0$ & $\lambda_0$ & Val.\ solves & Val.\ $R_{64}$ & Val.\ $\Delta_{64\!-\!24}$ & Val.\ $\bar{g}_{64}$ & ID $R_{64}$ ($\Delta$) & OOD $R_{64}$ ($\Delta$) \\
\midrule
\multirow{9}{*}{Sudoku $3\times 3$} & \multirow{9}{*}{\texttt{A}} & $0.0003$ & $0.05$ & $-2.0$ & $206 / 768$ & $26.82$ & $-30.21$ & $0.863$ & $26.24$ {\scriptsize$(-35.5)$} & $8.33$ {\scriptsize$(+1.2)$} \\
 & & $0.0003$ & $0.15$ & $-2.0$ & $287 / 768$ & $37.37$ & $-22.01$ & $0.873$ & $37.50$ {\scriptsize$(-23.1)$} & $5.01$ {\scriptsize$(-1.9)$} \\
 & & $0.0003$ & $0.45$ & $-2.0$ & $362 / 768$ & $47.14$ & $-13.02$ & $0.879$ & $48.57$ {\scriptsize$(-12.0)$} & $8.85$ {\scriptsize$(+1.8)$} \\
 & & $0.001$ & $0.05$ & $-2.0$ & $350 / 768$ & $45.57$ & $-20.83$ & $0.831$ & $46.22$ {\scriptsize$(-21.3)$} & $0.52$ {\scriptsize$(-8.3)$} \\
 & & $0.001$ & $0.15$ & $-2.0$ & $523 / 768$ & $68.10$ & $-2.34$ & $0.839$ & $69.47$ {\scriptsize$(-1.4)$} & $10.29$ {\scriptsize$(-9.9)$} \\
 & & $0.001$ & $0.45$ & $-2.0$ & $505 / 768$ & $65.76$ & $-1.04$ & $0.871$ & $63.87$ {\scriptsize$(-3.6)$} & $2.28$ {\scriptsize$(-11.2)$} \\
 & & $0.003$ & $0.05$ & $-2.0$ & $475 / 768$ & $61.85$ & $-5.60$ & $0.672$ & $61.59$ {\scriptsize$(-6.8)$} & $9.51$ {\scriptsize$(-4.6)$} \\
 & & $0.003$ & $0.15$ & $-2.0$ & $511 / 768$ & $66.54$ & $+0.00$ & $0.689$ & $68.68$ {\scriptsize$(+0.6)$} & $6.51$ {\scriptsize$(-3.1)$} \\
 & & $0.003$ & $0.45$ & $-2.0$ & $590 / 768$ & $76.82$ & $+8.85$ & $0.714$ & $78.26$ {\scriptsize$(+9.9)$} & $20.51$ {\scriptsize$(+0.1)$} \\
\multirow{2}{*}{Sudoku $\lambda_0$} & \texttt{A} & $0.001$ & $0.15$ & $-3.0$ & $480 / 768$ & $62.50$ & $-0.26$ & $0.829$ & $62.63$ {\scriptsize$(-1.8)$} & $6.58$ {\scriptsize$(-5.5)$} \\
 & $\mathbf{\texttt{A}^*}$ & $0.001$ & $0.15$ & $-1.0$ & $\mathbf{618 / 768}$ & $\mathbf{80.47}$ & $+8.20$ & $0.732$ & $79.56$ {\scriptsize$(+6.7)$} & $30.27$ {\scriptsize$(+10.0)$} \\
\midrule
\multirow{9}{*}{Sudoku $3\times 3$} & \multirow{4}{*}{\texttt{B-lin}} & $0.0003$ & $0.05$ & --- & $455 / 768$ & $59.24$ & $-0.78$ & $0.881$ & $55.34$ {\scriptsize$(-5.4)$} & $33.59$ {\scriptsize$(+19.1)$} \\
 & & $0.0003$ & $0.15$ & --- & $526 / 768$ & $68.49$ & $+10.94$ & $0.903$ & $67.77$ {\scriptsize$(+8.2)$} & $32.88$ {\scriptsize$(+19.9)$} \\
 & & $0.0003$ & $0.45$ & --- & $558 / 768$ & $72.66$ & $+12.76$ & $0.907$ & $75.72$ {\scriptsize$(+14.5)$} & $31.12$ {\scriptsize$(+19.9)$} \\
 & & $0.001$ & $0.05$ & --- & $623 / 768$ & $81.12$ & $+11.59$ & $0.672$ & $82.94$ {\scriptsize$(+10.8)$} & $41.99$ {\scriptsize$(+22.6)$} \\
 & $\mathbf{\texttt{B-lin}^*}$ & $0.001$ & $0.15$ & --- & $\mathbf{657 / 768}$ & $\mathbf{85.55}$ & $+12.24$ & $0.589$ & $85.81$ {\scriptsize$(+10.4)$} & $45.77$ {\scriptsize$(+25.8)$} \\
 & \multirow{4}{*}{\texttt{B-lin}} & $0.001$ & $0.45$ & --- & $603 / 768$ & $78.52$ & $+9.51$ & $0.719$ & $80.01$ {\scriptsize$(+10.7)$} & $36.98$ {\scriptsize$(+20.3)$} \\
 & & $0.003$ & $0.05$ & --- & $609 / 768$ & $79.30$ & $+10.68$ & $0.595$ & $82.10$ {\scriptsize$(+11.5)$} & $35.03$ {\scriptsize$(+17.9)$} \\
 & & $0.003$ & $0.15$ & --- & $627 / 768$ & $81.64$ & $+12.89$ & $0.675$ & $81.84$ {\scriptsize$(+11.6)$} & $43.29$ {\scriptsize$(+21.5)$} \\
 & & $0.003$ & $0.45$ & --- & $633 / 768$ & $82.42$ & $+10.03$ & $0.718$ & $82.03$ {\scriptsize$(+11.1)$} & $34.51$ {\scriptsize$(+18.7)$} \\
\midrule
\multirow{6}{*}{\texttt{TreeMaze} $\mathrm{lr}$} & \texttt{A} & $0.0003$ & $0.15$ & $-2.0$ & $3 / 768$ & $0.39$ & $-1.04$ & $0.614$ & $0.26$ {\scriptsize$(-1.4)$} & $0.00$ {\scriptsize$(+0.0)$} \\
 & \texttt{A} & $0.001$ & $0.15$ & $-2.0$ & $383 / 768$ & $49.87$ & $-30.99$ & $0.470$ & $49.41$ {\scriptsize$(-30.7)$} & $20.70$ {\scriptsize$(-18.4)$} \\
 & $\mathbf{\texttt{A}^*}$ & $0.003$ & $0.15$ & $-2.0$ & $\mathbf{642 / 768}$ & $\mathbf{83.59}$ & $-9.24$ & $0.275$ & $85.09$ {\scriptsize$(-8.7)$} & $42.38$ {\scriptsize$(-17.7)$} \\
 & \texttt{B-lin} & $0.0003$ & $0.15$ & --- & $0 / 768$ & $0.00$ & $+0.00$ & $0.467$ & $0.20$ {\scriptsize$(+0.0)$} & $0.00$ {\scriptsize$(+0.0)$} \\
 & \texttt{B-lin} & $0.001$ & $0.15$ & --- & $648 / 768$ & $84.38$ & $-2.99$ & $0.261$ & $85.81$ {\scriptsize$(-4.1)$} & $35.61$ {\scriptsize$(-7.4)$} \\
 & $\mathbf{\texttt{B-lin}^*}$ & $0.003$ & $0.15$ & --- & $\mathbf{703 / 768}$ & $\mathbf{91.54}$ & $-3.65$ & $0.209$ & $91.47$ {\scriptsize$(-4.3)$} & $55.27$ {\scriptsize$(-10.6)$} \\
\bottomrule
\end{tabular}
\end{center}
\end{table}

\begin{table}[htbp]
\caption{Earlier selected configurations (\texttt{E9}). Ten pairs include the seven confirmation seeds excluded from validation ranking. Model rows report $R_{24}/R_{32}$, $R_{64}$ in percent and drift in pp. Contrast rows give gaps in pp. Intervals and $-/0/+$ counts concern drift or the round-64 gap. A star on a number indicates an interval excluding zero.}
\label{tab:app_e9_confirm}
\begin{center}
\scriptsize
\setlength{\tabcolsep}{1.6pt}
\begin{tabular}{@{}llrrrrrrr@{}}
\toprule
 & & \multicolumn{4}{c}{All $10$ paired seeds ($17\text{--}139$)} & \multicolumn{3}{c}{$7$ confirmation seeds ($59\text{--}139$)} \\
\cmidrule(lr){3-6}\cmidrule(l){7-9}
Cohort & Model / Contrast & $R_{24} / R_{32}$ & $R_{64}$ ($\Delta_{64\!-\!24}$) & Crossed $95\%$ CI & $-/0/+$ & $R_{64}$ ($\Delta_{64\!-\!24}$) & Crossed $95\%$ CI & $-/0/+$ \\
\midrule
\multirow{3}{*}{\texttt{Heldout}} & $\texttt{A}^*$ ($\lambda_0=-1.0$) & $72.85 / 79.36$ & $79.90$ ($\mathbf{+7.05^*}$) & $[+1.82, +11.72]$ & $3/0/7$ & $80.05$ ($\mathbf{+7.20^*}$) & $[+0.81, +12.67]$ & $2/0/5$ \\
 & $\texttt{B-lin}^* \equiv \texttt{B-lin}_{\mathrm{def}}$ & $75.41 / 81.02$ & $85.02$ ($\mathbf{+9.61^*}$) & $[+7.73, +11.56]$ & $0/0/10$ & $84.68$ ($\mathbf{+9.26^*}$) & $[+7.11, +11.47]$ & $0/0/7$ \\
 & $\texttt{B-lin}^* - \texttt{A}^*$ & $+2.56^* / {+1.66}$ & $+5.12\pp$ & $[-0.27, +11.45]$ & $3/0/7$ & $+4.63\pp$ & $[-1.73, +12.64]$ & $2/0/5$ \\
\midrule
\multirow{3}{*}{\texttt{LowClue}} & $\texttt{A}^*$ ($\lambda_0=-1.0$) & $17.44 / 25.21$ & $25.27$ ($\mathbf{+7.83^*}$) & $[+0.70, +14.80]$ & $4/0/6$ & $23.13$ ($+6.89$) & $[-2.06, +15.99]$ & $3/0/4$ \\
 & $\texttt{B-lin}^* \equiv \texttt{B-lin}_{\mathrm{def}}$ & $21.11 / 32.09$ & $43.44$ ($\mathbf{+22.32^*}$) & $[+18.26, +26.33]$ & $0/0/10$ & $42.44$ ($\mathbf{+20.81^*}$) & $[+15.88, +25.89]$ & $0/0/7$ \\
 & $\texttt{B-lin}^* - \texttt{A}^*$ & $+3.67 / {+6.88^*}$ & $\mathbf{+18.16\pp^*}$ & $[+8.79, +28.03]$ & $0/0/10$ & $\mathbf{+19.31\pp^*}$ & $[+9.07, +29.55]$ & $0/0/7$ \\
\midrule
\multirow{5}{*}{\texttt{Maze-13}} & $\texttt{A}^*$ ($\mathrm{lr}=0.003$) & $83.11 / 82.17$ & $72.29$ ($\mathbf{-10.82^*}$) & $[-16.43, -5.98]$ & $9/1/0$ & $66.80$ ($\mathbf{-11.72^*}$) & $[-19.39, -4.91]$ & $6/1/0$ \\
 & $\texttt{B-lin}^*$ ($\mathrm{lr}=0.003$) & $85.39 / 84.45$ & $78.93$ ($\mathbf{-6.46^*}$) & $[-10.18, -3.20]$ & $9/1/0$ & $73.55$ ($\mathbf{-7.39^*}$) & $[-12.28, -3.04]$ & $6/1/0$ \\
 & $\texttt{B-lin}_{\mathrm{def}}$ ($\mathrm{lr}=0.001$) & $87.36 / 87.01$ & $83.30$ ($\mathbf{-4.06^*}$) & $[-6.25, -2.07]$ & $9/0/1$ & $82.23$ ($\mathbf{-4.05^*}$) & $[-6.89, -1.48]$ & $6/0/1$ \\
 & $\texttt{B-lin}^* - \texttt{A}^*$ & $+2.29 / {+2.29}$ & $+6.64\pp$ & $[-15.02, +30.86]$ & $3/0/7$ & $+6.75\pp$ & $[-24.02, +41.27]$ & $3/0/4$ \\
 & $\texttt{B-lin}_{\mathrm{def}} - \texttt{A}^*$ & $+4.26 / {+4.84}$ & $+11.02\pp$ & $[-2.13, +30.74]$ & $6/0/4$ & $+15.43\pp$ & $[-2.87, +42.38]$ & $4/0/3$ \\
\midrule
\multirow{5}{*}{\texttt{Maze-15}} & $\texttt{A}^*$ ($\mathrm{lr}=0.003$) & $51.21 / 49.45$ & $36.52$ ($\mathbf{-14.69^*}$) & $[-19.49, -9.73]$ & $9/1/0$ & $34.01$ ($\mathbf{-13.39^*}$) & $[-19.53, -7.25]$ & $6/1/0$ \\
 & $\texttt{B-lin}^*$ ($\mathrm{lr}=0.003$) & $51.02 / 48.96$ & $40.51$ ($\mathbf{-10.51^*}$) & $[-15.68, -5.92]$ & $9/1/0$ & $34.18$ ($\mathbf{-10.46^*}$) & $[-17.41, -4.77]$ & $6/1/0$ \\
 & $\texttt{B-lin}_{\mathrm{def}}$ ($\mathrm{lr}=0.001$) & $43.48 / 42.85$ & $36.13$ ($\mathbf{-7.34^*}$) & $[-10.74, -3.93]$ & $8/1/1$ & $36.36$ ($\mathbf{-7.31^*}$) & $[-11.86, -2.79]$ & $5/1/1$ \\
 & $\texttt{B-lin}^* - \texttt{A}^*$ & $-0.20 / {-0.49}$ & $+3.98\pp$ & $[-9.10, +17.36]$ & $4/0/6$ & $+0.17\pp$ & $[-16.52, +18.78]$ & $4/0/3$ \\
 & $\texttt{B-lin}_{\mathrm{def}} - \texttt{A}^*$ & $-7.73 / {-6.60}$ & $-0.39\pp$ & $[-9.51, +10.02]$ & $6/0/4$ & $+2.34\pp$ & $[-9.40, +15.71]$ & $4/0/3$ \\
\bottomrule
\end{tabular}
\end{center}
\end{table}

\clearpage
\clearpage
\subsection{Expanded Three-Domain Search (\texorpdfstring{\texttt{E9+}}{E9+})}
\label{app:e9plus}

\paragraph{Validation formulas and signed-incidence audit.}
The Stage 3 design lock has SHA-256 prefix \texttt{b158e932b744283e}. Seed 20261206 produced 256 \texttt{3-SAT-18v-Val} formulas with 18 variables and 78 clauses (array SHA-256 prefix \texttt{8fcbb2948d7a3b9d}). DPLL and exhaustive verification over 262,144 assignments per formula confirmed uniqueness. There were no pure variables or unit clauses. DPLL averaged 9.48 decisions. In the unique satisfying assignments $49.13\%$ of variables were true. We normalized signs using the unique assignment and tested exact isomorphism of the signed variable--clause incidence graphs. Validation contains 256 distinct complete CNFs in 256 distinct orbits. Neither exact CNFs nor their signed orbits overlap the 2,048 training or 512 ID formulas.

\paragraph{Candidate pools and deterministic ranking.}
The expanded search retains the shared Sudoku grid for all three domains, adding the rate $0.002$ on mazes in response to the earlier \texttt{E9} observations. We evaluate $\lambda_0\in\{-3,-2,-1,0,+1\}$ for \texttt{A} at $(0.001,0.15)$ in each domain. For mazes and SAT we also center this sweep on the winning rate and anchor in the $\lambda_0=-2$ grid when distinct, here $(0.003,0.05)$ in both domains. We deduplicate existing cells. The resulting \texttt{A} and \texttt{B-lin} pool sizes are 13 and 9 on Sudoku, 20 and 12 on mazes, and 17 and 9 on SAT. The decay axis applies only to \texttt{A}.

We rank by integer validation $R_{64}$ solve totals across 256 independent validation instances and 768 seed--instance observations (seeds 17, 29 and 43). Ties favor the smallest distance to defaults, with learning rate $\eta$,
\begin{equation}
 d_0=\left|\log_{10}(\eta/0.001)\right|
      +\left|\frac{\log(\gamma_0/0.15)}{\log 3}\right|
      +\frac{1}{2}|\lambda_0+2| .
\label{eq:rank}
\end{equation}
The last term is zero for \texttt{B-lin}. Distances within $10^{-12}$ are tied. Remaining ties favor smaller $\eta$, then smaller $\gamma_0$, then smaller $\lambda_0$. The selection lock (SHA-256 prefix \texttt{b6ec60228a07d1d1}) preceded confirmation training and the new test evaluations. We complete each winner to ten seeds. For a maze winner outside the $0.002$ subset we also complete that subset's highest-ranked candidate (Table~\ref{tab:app_e9p_sweep}).

\begin{figure}[htbp]
\begin{center}
\includegraphics[width=0.95\textwidth]{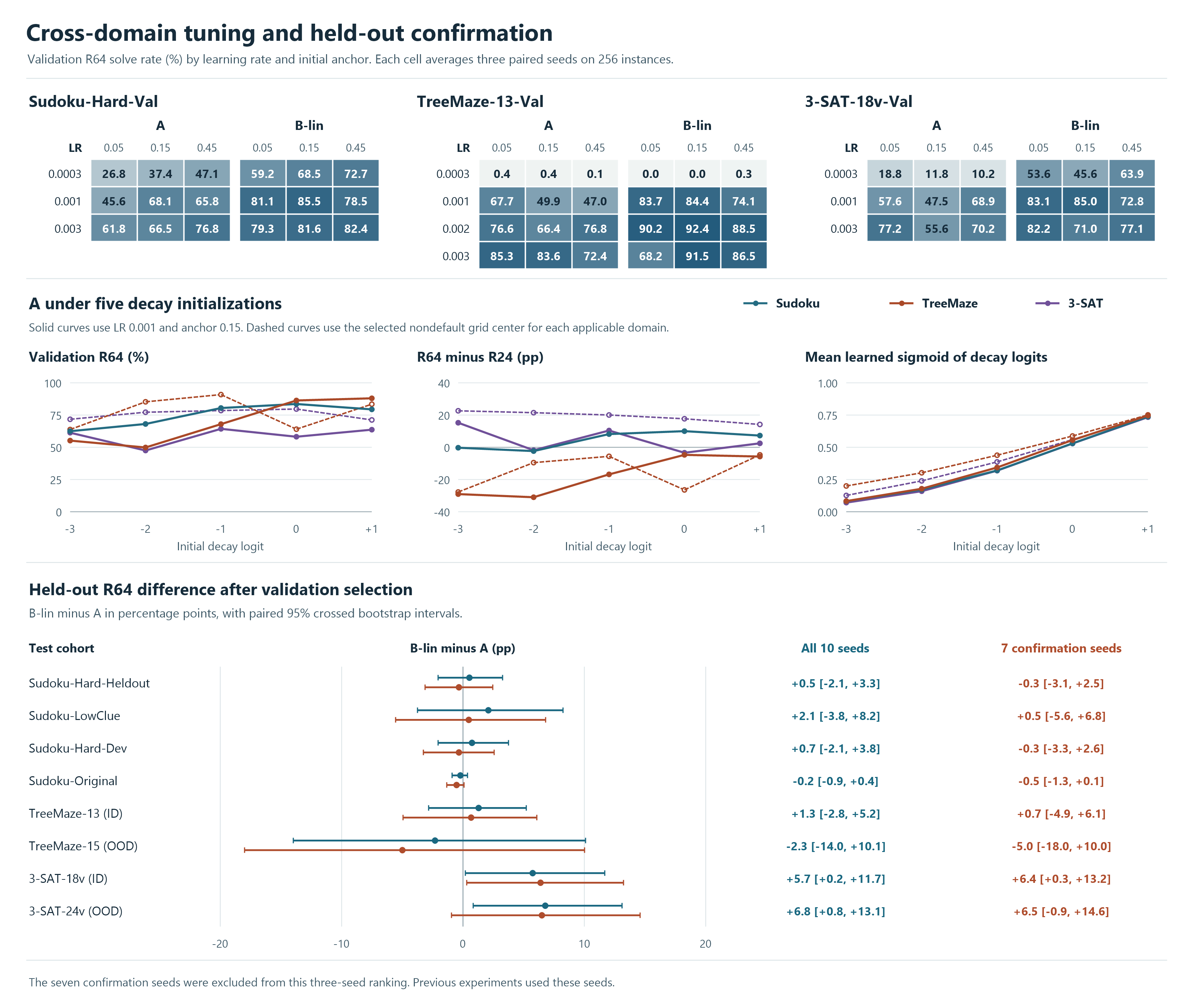}
\end{center}
\caption{Expanded validation search (\texttt{E9+}). The heatmaps and decay sweeps use three validation seeds. The forest plot reports round-64 confirmation across all ten seeds (overlapping the three screening seeds) alongside the seven seeds excluded from ranking on fixed evaluation suites, including Hard-Dev. Table~\ref{tab:app_e9p_confirm} reports the secondary round-256 results.}
\label{fig:app_e9plus}
\end{figure}

\begin{table}[htbp]
\caption{Locked winners, the additional maze check and five-point decay sweeps for \texttt{A}. Each rate, $\overline{\sigma(\lambda)}$ and $\bar{g}_{64}$ entry averages across the three screening seeds on 256 validation instances (768 observations; e.g., $0.172$ at $\lambda_0=-2$ vs.\ $0.171$ across all ten seeds). Bold in the sweeps identifies the overall \texttt{A} winner. Dashes indicate an inapplicable decay parameter.}
\label{tab:app_e9p_sweep}
\begin{center}
\scriptsize
\setlength{\tabcolsep}{3.0pt}
\begin{tabular}{@{}lllrrrrrrr@{}}
\toprule
Domain & Arch & Role / Sweep & $\mathrm{lr} / \gamma_0 / \lambda_0$ & Rank & Solved & Val $R_{64}$ ($\%$) & $R_{64}\!-\!R_{24}$ & $\overline{\sigma(\lambda)}$ & $\bar{g}_{64}$ \\
\midrule
Sudoku & \texttt{A} & \textbf{winner} & $0.001 / 0.15$ / $0$ & $1$ & $642 / 768$ & $83.59$ & $+10.03$ & $0.530$ & $0.629$ \\
Sudoku & \texttt{B-lin} & \textbf{winner} & $0.001 / 0.15$ / --- & $1$ & $657 / 768$ & $85.55$ & $+12.24$ & --- & $0.589$ \\
\texttt{TreeMaze} & \texttt{A} & \textbf{winner} & $0.003 / 0.05$ / $-1$ & $1$ & $698 / 768$ & $90.89$ & $-5.60$ & $0.439$ & $0.201$ \\
\texttt{TreeMaze} & \texttt{A} & \texttt{maze\_002} & $0.002 / 0.45$ / $-2$ & $7$ & $590 / 768$ & $76.82$ & $-15.10$ & $0.250$ & $0.372$ \\
\texttt{TreeMaze} & \texttt{B-lin} & \textbf{winner} & $0.002 / 0.15$ / --- & $1$ & $710 / 768$ & $92.45$ & $-1.17$ & --- & $0.200$ \\
3-SAT & \texttt{A} & \textbf{winner} & $0.003 / 0.05$ / $0$ & $1$ & $612 / 768$ & $79.69$ & $+17.71$ & $0.560$ & $0.368$ \\
3-SAT & \texttt{B-lin} & \textbf{winner} & $0.001 / 0.15$ / --- & $1$ & $653 / 768$ & $85.03$ & $+24.09$ & --- & $0.595$ \\
\midrule
Sudoku & \texttt{A} & $\lambda_0$ sweep & $0.001 / 0.15 / -3$ & $8$ & $480 / 768$ & $62.50$ & $-0.26$ & $0.082$ & $0.829$ \\
Sudoku & \texttt{A} & $\lambda_0$ sweep & $0.001 / 0.15 / -2$ & $5$ & $523 / 768$ & $68.10$ & $-2.34$ & $0.172$ & $0.839$ \\
Sudoku & \texttt{A} & $\lambda_0$ sweep & $0.001 / 0.15 / -1$ & $2$ & $618 / 768$ & $80.47$ & $+8.20$ & $0.320$ & $0.732$ \\
Sudoku & \texttt{A} & $\lambda_0$ sweep & $0.001 / 0.15 / +0$ & $1$ & $642 / 768$ & $\mathbf{83.59}$ & $+10.03$ & $0.530$ & $0.629$ \\
Sudoku & \texttt{A} & $\lambda_0$ sweep & $0.001 / 0.15 / +1$ & $3$ & $610 / 768$ & $79.43$ & $+7.29$ & $0.738$ & $0.547$ \\
\texttt{TreeMaze} & \texttt{A} & $\lambda_0$ sweep & $0.001 / 0.15 / -3$ & $15$ & $424 / 768$ & $55.21$ & $-29.04$ & $0.083$ & $0.519$ \\
\texttt{TreeMaze} & \texttt{A} & $\lambda_0$ sweep & $0.001 / 0.15 / -2$ & $16$ & $383 / 768$ & $49.87$ & $-30.99$ & $0.179$ & $0.470$ \\
\texttt{TreeMaze} & \texttt{A} & $\lambda_0$ sweep & $0.001 / 0.15 / -1$ & $10$ & $522 / 768$ & $67.97$ & $-16.80$ & $0.344$ & $0.346$ \\
\texttt{TreeMaze} & \texttt{A} & $\lambda_0$ sweep & $0.001 / 0.15 / +0$ & $3$ & $663 / 768$ & $86.33$ & $-4.69$ & $0.556$ & $0.301$ \\
\texttt{TreeMaze} & \texttt{A} & $\lambda_0$ sweep & $0.001 / 0.15 / +1$ & $2$ & $676 / 768$ & $88.02$ & $-5.73$ & $0.747$ & $0.270$ \\
\texttt{TreeMaze} & \texttt{A} & $\lambda_0$ sweep & $0.003 / 0.05 / -3$ & $14$ & $490 / 768$ & $63.80$ & $-27.73$ & $0.200$ & $0.296$ \\
\texttt{TreeMaze} & \texttt{A} & $\lambda_0$ sweep & $0.003 / 0.05 / -2$ & $4$ & $655 / 768$ & $85.29$ & $-9.51$ & $0.302$ & $0.251$ \\
\texttt{TreeMaze} & \texttt{A} & $\lambda_0$ sweep & $0.003 / 0.05 / -1$ & $1$ & $698 / 768$ & $\mathbf{90.89}$ & $-5.60$ & $0.439$ & $0.201$ \\
\texttt{TreeMaze} & \texttt{A} & $\lambda_0$ sweep & $0.003 / 0.05 / +0$ & $13$ & $492 / 768$ & $64.06$ & $-26.43$ & $0.588$ & $0.220$ \\
\texttt{TreeMaze} & \texttt{A} & $\lambda_0$ sweep & $0.003 / 0.05 / +1$ & $6$ & $641 / 768$ & $83.46$ & $-4.69$ & $0.751$ & $0.237$ \\
3-SAT & \texttt{A} & $\lambda_0$ sweep & $0.001 / 0.15 / -3$ & $10$ & $471 / 768$ & $61.33$ & $+15.23$ & $0.071$ & $0.654$ \\
3-SAT & \texttt{A} & $\lambda_0$ sweep & $0.001 / 0.15 / -2$ & $14$ & $365 / 768$ & $47.53$ & $-1.82$ & $0.160$ & $0.634$ \\
3-SAT & \texttt{A} & $\lambda_0$ sweep & $0.001 / 0.15 / -1$ & $8$ & $494 / 768$ & $64.32$ & $+10.42$ & $0.319$ & $0.617$ \\
3-SAT & \texttt{A} & $\lambda_0$ sweep & $0.001 / 0.15 / +0$ & $11$ & $447 / 768$ & $58.20$ & $-3.39$ & $0.529$ & $0.530$ \\
3-SAT & \texttt{A} & $\lambda_0$ sweep & $0.001 / 0.15 / +1$ & $9$ & $489 / 768$ & $63.67$ & $+2.47$ & $0.734$ & $0.496$ \\
3-SAT & \texttt{A} & $\lambda_0$ sweep & $0.003 / 0.05 / -3$ & $4$ & $551 / 768$ & $71.74$ & $+22.66$ & $0.127$ & $0.424$ \\
3-SAT & \texttt{A} & $\lambda_0$ sweep & $0.003 / 0.05 / -2$ & $3$ & $593 / 768$ & $77.21$ & $+21.48$ & $0.240$ & $0.429$ \\
3-SAT & \texttt{A} & $\lambda_0$ sweep & $0.003 / 0.05 / -1$ & $2$ & $603 / 768$ & $78.52$ & $+20.05$ & $0.387$ & $0.319$ \\
3-SAT & \texttt{A} & $\lambda_0$ sweep & $0.003 / 0.05 / +0$ & $1$ & $612 / 768$ & $\mathbf{79.69}$ & $+17.71$ & $0.560$ & $0.368$ \\
3-SAT & \texttt{A} & $\lambda_0$ sweep & $0.003 / 0.05 / +1$ & $5$ & $547 / 768$ & $71.22$ & $+14.19$ & $0.738$ & $0.416$ \\
\bottomrule
\end{tabular}
\end{center}
\end{table}

\paragraph{Conditional confirmation and the intermediate maze rate.}
Figure~\ref{fig:app_e9plus} summarizes the three-seed search and round-64 confirmation, and Table~\ref{tab:app_e9p_confirm} covers all eight suites, including Dev. The seven confirmation seeds $(59,71,83,97,109,127,139)$ did not participate in this round of three-seed validation ranking. These indices had prior experimental use. The intervals condition on the selected tuples and omit uncertainty from repeating the search.

The new $\texttt{A}^{**}$ Heldout change from round 64 to 256 is $-0.57\pp$ $[-2.30,+0.86]$ (with ten-seed Heldout round-64 mean query gates of $0.6294$ for $\texttt{A}^{**}$ and $0.6255$ for $\texttt{B-lin}^{**}$, distinct from the three-seed validation mean $0.6290$ in Table~\ref{tab:app_e9p_sweep}). For Original both selected models have negative changes, $-1.76\pp$ $[-3.81,-0.23]$ for $\texttt{A}^{**}$ and $-1.39\pp$ $[-2.71,-0.31]$ for $\texttt{B-lin}^{**}$. Between-model Sudoku intervals include zero at both depths in both seed groups.

On mazes the intermediate rate wins for \texttt{B-lin}, while the overall \texttt{A} winner uses $0.003$. The best \texttt{A} at $0.002$ ranks seventh ($590/768$). Its Maze-13 $R_{64}$ rates for ten and seven pairs are $69.88\%$ and $65.40\%$, falling to $3.05\%$ and $4.07\%$ at round 256. The corresponding Maze-15 rates are $34.12\%$ and $27.76\%$, falling to $0.29\%$ and $0.42\%$. The two overall winners have no zero-solve seed at round 64 in this sample. The design cannot attribute that observation to adding one learning rate.

On SAT, the selected \texttt{A} has ten-seed mean $\sigma(\lambda)=0.561$. For SAT-24v the seven-pair round-64 interval $[-0.95,+14.59]$ includes zero. At round 256 the seven-pair intervals are positive for both SAT suites. In the full search and confirmation records, 13 run--suite observations scored zero exact solves at round 64, all on validation, including five frozen records. All 13 have finite logged training losses and gradient norms.

\begin{table}[htbp]
\caption{Expanded selection (\texttt{E9+}). The primary round-64 and secondary round-256 gaps are $\texttt{B-lin}^{**}-\texttt{A}^{**}$ in pp. Rates are percentages. The decay column applies to \texttt{A} only. The $n=10$ pairs include the seven excluded from ranking. Signs count seeds. Stars on differences mark crossed intervals excluding zero.}
\label{tab:app_e9p_confirm}
\begin{center}
\scriptsize
\setlength{\tabcolsep}{1.8pt}
\begin{tabular}{@{}llrrrrrrrr@{}}
\toprule
Suite & $n$ & $\texttt{A}^{**}$ $R_{64}$ & $\texttt{B-lin}^{**}$ $R_{64}$ & $R_{64}$ gap $[95\%\text{ CI}]$ & $+/0/-$ & $\overline{\sigma(\lambda)}$ & $\texttt{A}^{**}\!/\!\texttt{B-lin}^{**}$ $R_{256}$ & $R_{256}$ gap $[95\%\text{ CI}]$ & $+/0/-$ \\
\midrule
\multirow{2}{*}{\texttt{Heldout}} & $10$ & $84.49$ & $85.02$ & $+0.53$ $[-2.05, +3.26]$ & $5/0/5$ & $0.530$ & $83.93 / 84.06$ & $+0.14$ $[-3.61, +4.36]$ & $4/0/6$ \\
 & $7$ & $85.02$ & $84.68$ & $-0.33$ $[-3.12, +2.46]$ & $3/0/4$ & $0.529$ & $85.07 / 82.87$ & $-2.20$ $[-5.64, +1.06]$ & $2/0/5$ \\
\midrule
\multirow{2}{*}{\texttt{LowClue}} & $10$ & $41.35$ & $43.44$ & $+2.09$ $[-3.75, +8.24]$ & $5/0/5$ & $0.530$ & $39.61 / 43.96$ & $+4.36$ $[-4.43, +13.75]$ & $4/0/6$ \\
 & $7$ & $41.96$ & $42.44$ & $+0.47$ $[-5.55, +6.81]$ & $3/0/4$ & $0.529$ & $41.85 / 41.29$ & $-0.56$ $[-8.31, +7.48]$ & $2/0/5$ \\
\midrule
\multirow{2}{*}{\texttt{Hard-Dev}} & $10$ & $85.55$ & $86.29$ & $+0.74$ $[-2.05, +3.75]$ & $5/0/5$ & $0.530$ & $85.04 / 85.33$ & $+0.29$ $[-3.52, +4.51]$ & $3/2/5$ \\
 & $7$ & $86.38$ & $86.05$ & $-0.33$ $[-3.26, +2.57]$ & $3/0/4$ & $0.529$ & $85.99 / 84.40$ & $-1.59$ $[-5.27, +1.95]$ & $1/2/4$ \\
\midrule
\multirow{2}{*}{\texttt{Original}} & $10$ & $99.57$ & $99.36$ & $-0.21$ $[-0.90, +0.37]$ & $3/3/4$ & $0.530$ & $97.81 / 97.97$ & $+0.16$ $[-2.48, +3.01]$ & $6/1/3$ \\
 & $7$ & $99.64$ & $99.11$ & $-0.53$ $[-1.34, +0.08]$ & $0/3/4$ & $0.529$ & $97.80 / 97.13$ & $-0.67$ $[-3.93, +3.24]$ & $3/1/3$ \\
\midrule
\multirow{2}{*}{\texttt{Maze-13}} & $10$ & $84.45$ & $85.74$ & $+1.29$ $[-2.83, +5.21]$ & $7/0/3$ & $0.441$ & $27.91 / 61.19$ & $\mathbf{+33.28^*}$ $[+16.66, +48.30]$ & $9/0/1$ \\
 & $7$ & $81.53$ & $82.20$ & $+0.67$ $[-4.94, +6.08]$ & $4/0/3$ & $0.442$ & $33.09 / 56.58$ & $\mathbf{+23.49^*}$ $[+5.19, +38.14]$ & $6/0/1$ \\
\midrule
\multirow{2}{*}{\texttt{Maze-15}} & $10$ & $49.08$ & $46.78$ & $-2.30$ $[-13.98, +10.10]$ & $4/0/6$ & $0.441$ & $8.09 / 20.92$ & $\mathbf{+12.83^*}$ $[+4.00, +22.62]$ & $8/0/2$ \\
 & $7$ & $46.23$ & $41.24$ & $-4.99$ $[-18.00, +10.02]$ & $2/0/5$ & $0.442$ & $10.69 / 16.43$ & $+5.75$ $[-1.34, +13.20]$ & $5/0/2$ \\
\midrule
\multirow{2}{*}{\texttt{SAT-18v}} & $10$ & $78.48$ & $84.22$ & $\mathbf{+5.74^*}$ $[+0.20, +11.68]$ & $7/0/3$ & $0.561$ & $53.42 / 86.39$ & $\mathbf{+32.97^*}$ $[+15.82, +50.37]$ & $9/0/1$ \\
 & $7$ & $78.24$ & $84.63$ & $\mathbf{+6.39^*}$ $[+0.31, +13.23]$ & $5/0/2$ & $0.562$ & $67.61 / 85.99$ & $\mathbf{+18.39^*}$ $[+4.88, +33.68]$ & $6/0/1$ \\
\midrule
\multirow{2}{*}{\texttt{SAT-24v}} & $10$ & $66.21$ & $72.99$ & $\mathbf{+6.78^*}$ $[+0.84, +13.11]$ & $7/0/3$ & $0.561$ & $45.57 / 81.15$ & $\mathbf{+35.59^*}$ $[+15.70, +55.25]$ & $8/0/2$ \\
 & $7$ & $66.07$ & $72.57$ & $+6.50$ $[-0.95, +14.59]$ & $4/0/3$ & $0.562$ & $59.21 / 79.27$ & $\mathbf{+20.06^*}$ $[+2.68, +39.79]$ & $5/0/2$ \\
\bottomrule
\end{tabular}
\end{center}
\end{table}
\clearpage
\section{Long Rollouts, Noise Amplitude and Width}
\label{app:r256_e11}
\setcounter{table}{0}\setcounter{figure}{0}

\subsection{Rollouts Through Round 256 and the Noise Sweep}
\label{app:r256_dose}

\paragraph{Fixed round and first-hit endpoints.}
The long-rollout study covers 800 width-96 model--seed--suite trajectories. The main model family contributes 720 (nine variants, eight suites and ten seeds). The earlier \texttt{E9} winners add 80. A checkpoint can contribute to multiple suites. Of the 800 prefixes through round 64, $786$ agree bit for bit with historical arrays. The remaining $14$ agree with separate batch-128 controls newly constructed for Sudoku $\texttt{A}^*$ on Dev and Original for seeds 59 through 139. Round 256 is $10.67$ times the longest training path of 24 rounds and $32$ times the eight-step gradient window.

Table~\ref{tab:app_r256} compares fixed rounds for selected models. The earlier $\texttt{A}^*$ declines from round 64 to 256 by $7.56\pp$ on Heldout and $8.73\pp$ on LowClue. Default \texttt{B-lin} changes little on these two suites, but declines on Original. On Maze-13, it falls from $83.30\%$ to $49.36\%$. Table~\ref{tab:app_r256_loss} distinguishes lost counts, unconditional and conditional losses, and the cumulative rates $V_{64}$, $V_{128}$ and $V_{256}$. Conditioning here pools observations solved by round 32. The finite horizon cannot establish a fixed point.

\paragraph{Noise-amplitude dose sweep at fixed pullback.}
The six models are \texttt{G}, \texttt{A}, \texttt{B-lin}, \texttt{B-0}, \texttt{D} and \texttt{T}. We use Heldout, LowClue and both ID and OOD suites for mazes and SAT, giving 360 triples across ten seeds. The sweep changes only $\sigma_k$ to $\alpha\sigma_k$ in Equation~\eqref{eq:e7_interp}. It preserves $\rho_k$, per-instance random streams, attempt order and chunk sizes. The maximum relative discrepancy in mask squared norms is $2.59\times10^{-7}$. This matches conditional expected Gaussian energy. Both the input pullback and noise depend on the mask. Realized norms can differ.

The $\alpha=1$ results match the earlier records bit for bit. The $K=4$ and 8 evaluations use prefixes of the same 16 attempts. Table~\ref{tab:app_e7_dose} counts intervals, so a decreasing positive count need not imply a decreasing effect for every model. At $\alpha=0.5$ no interval is wholly negative, although the point estimate for \texttt{G} on Maze-15 is $-0.45\pp$. Doses and attempt limits reuse the same instances.

\begin{figure}[htbp]
\begin{center}
\includegraphics[width=0.95\textwidth]{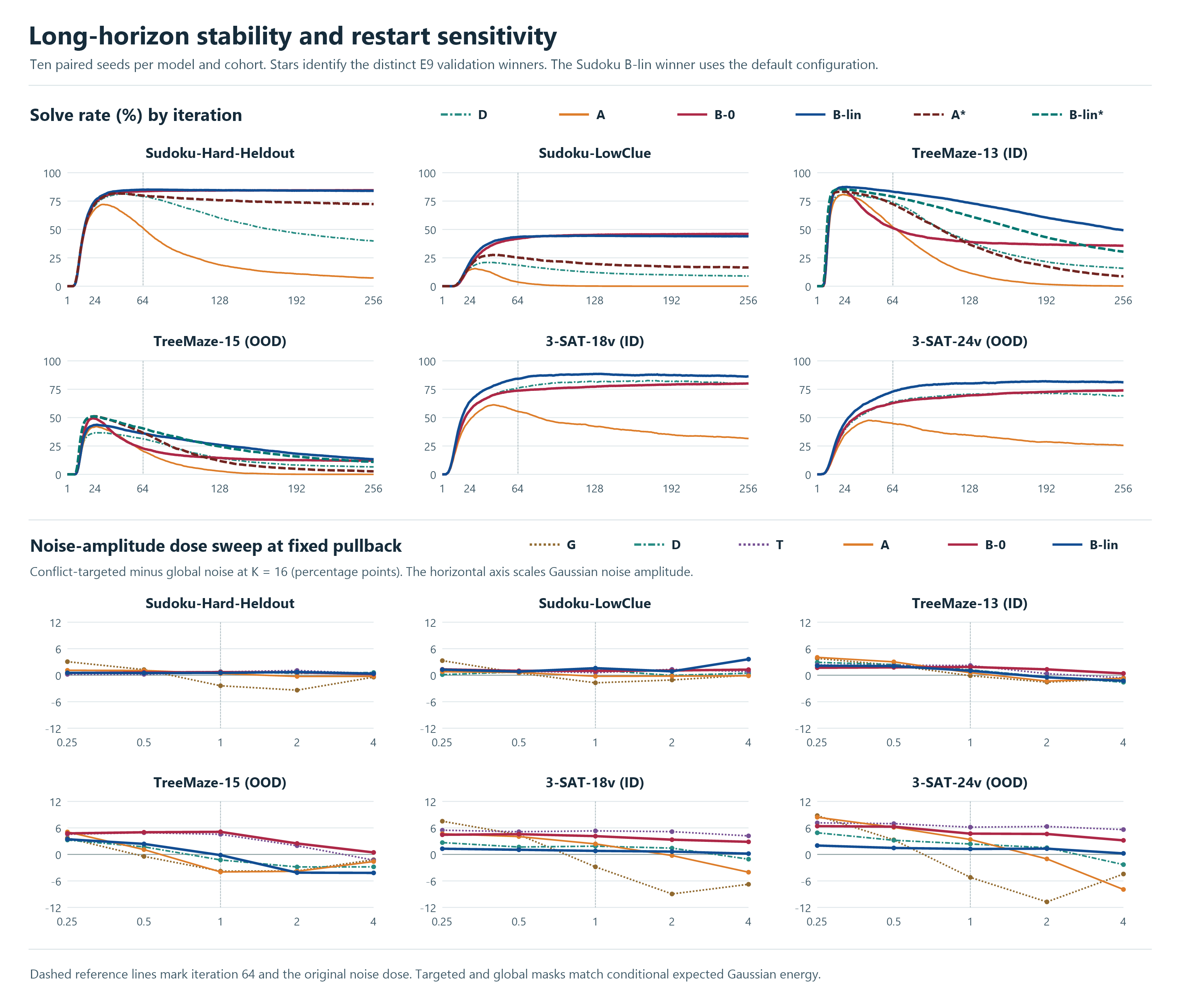}
\end{center}
\caption{Long rollouts (top) and the noise-amplitude sweep (bottom). The upper panels include the earlier maze winner $\texttt{B-lin}^*$ alongside \texttt{A}, $\texttt{A}^*$, \texttt{B-lin}, \texttt{B-0} and \texttt{D} where available. The lower panels show CT minus GN at 16 attempts for the six-model subset. Both studies use ten paired seeds.}
\label{fig:app_r256_dose}
\end{figure}

\begin{table}[htbp]
\caption{Dose sweep for 36 model--suite combinations and ten paired seeds. Each triple counts intervals above zero, including zero and below zero for CT minus GN. The last three columns give Heldout differences in pp at 16 attempts with $95\%$ crossed intervals. Stars mark exclusion of zero before rounding.}
\label{tab:app_e7_dose}
\begin{center}
\scriptsize
\setlength{\tabcolsep}{3.0pt}
\begin{tabular}{@{}rrrrrrr@{}}
\toprule
Dose $\alpha$ & $K=4$ & $K=8$ & $K=16$ & \texttt{Heldout} \texttt{A} & \texttt{Heldout} \texttt{B-lin} & \texttt{Heldout} \texttt{B-0} \\
\midrule
$0.25\times$ & $26/10/0$ & $31/5/0$ & $30/6/0$ & $\mathbf{+1.11^*}$ $[+0.31, +2.07]$ & $+0.55$ $[+0.00, +1.13]$ & $+0.53$ $[+0.00, +1.05]$ \\
$0.5\times$ & $23/13/0$ & $27/9/0$ & $27/9/0$ & $\mathbf{+1.07^*}$ $[+0.27, +1.89]$ & $+0.49$ $[-0.02, +1.07]$ & $\mathbf{+0.64^*}$ $[+0.06, +1.27]$ \\
$1\times$ & $17/17/2$ & $20/13/3$ & $21/9/6$ & $+0.37$ $[-0.70, +1.43]$ & $+0.53$ $[+0.00, +1.09]$ & $\mathbf{+0.70^*}$ $[+0.10, +1.35]$ \\
$2\times$ & $12/16/8$ & $13/14/9$ & $14/12/10$ & $-0.27$ $[-1.29, +0.66]$ & $\mathbf{+0.72^*}$ $[+0.04, +1.46]$ & $+0.66$ $[-0.12, +1.48]$ \\
$4\times$ & $6/18/12$ & $6/18/12$ & $5/20/11$ & $-0.25$ $[-1.13, +0.62]$ & $+0.37$ $[-0.53, +1.37]$ & $+0.25$ $[-0.47, +1.00]$ \\
\bottomrule
\end{tabular}
\end{center}
\end{table}

\begin{table}[htbp]
\caption{Ten-seed long rollouts. Rates are percentages. Changes from round 64 to 256 are in pp with crossed intervals. The final columns report query RMS and gate means at round 256. A star on a model identifies the earlier validation winner. A star on an estimate marks an interval excluding zero.}
\label{tab:app_r256}
\begin{center}
\scriptsize
\setlength{\tabcolsep}{3.2pt}
\begin{tabular}{@{}llrrrrrrr@{}}
\toprule
Suite & Model & $R_{24}$ & $R_{64}$ & $R_{128}$ & $R_{256}$ & $R_{256}\!-\!R_{64}$ $[95\%\text{ CI}]$ & $\mathrm{RMS}_{256}$ & $\bar{g}_{256}$ \\
\midrule
\texttt{Heldout} & \texttt{A} & $68.09$ & $51.27$ & $18.89$ & $7.34$ & $\mathbf{-43.93^*}$ $[-57.46, -30.08]$ & $2.002$ & $0.868$ \\
\texttt{Heldout} & \texttt{B-lin} & $75.41$ & $85.02$ & $84.55$ & $84.06$ & $-0.96$ $[-2.71, +0.57]$ & $0.886$ & $0.581$ \\
\texttt{Heldout} & \texttt{B-0} & $73.24$ & $83.67$ & $84.34$ & $84.55$ & $\mathbf{+0.88^*}$ $[+0.25, +1.54]$ & $0.887$ & \texttt{open} \\
\texttt{Heldout} & $\texttt{A}^*$ & $72.85$ & $79.90$ & $75.82$ & $72.34$ & $\mathbf{-7.56^*}$ $[-11.70, -3.77]$ & $1.813$ & $0.708$ \\
\midrule
\texttt{LowClue} & \texttt{A} & $14.32$ & $3.61$ & $0.14$ & $0.00$ & $\mathbf{-3.61^*}$ $[-7.83, -0.33]$ & $1.654$ & $0.895$ \\
\texttt{LowClue} & \texttt{B-lin} & $21.11$ & $43.44$ & $44.43$ & $43.96$ & $+0.53$ $[-2.79, +3.42]$ & $0.888$ & $0.840$ \\
\texttt{LowClue} & \texttt{B-0} & $17.97$ & $41.95$ & $45.21$ & $46.04$ & $\mathbf{+4.08^*}$ $[+2.56, +5.84]$ & $0.894$ & \texttt{open} \\
\texttt{LowClue} & $\texttt{A}^*$ & $17.44$ & $25.27$ & $19.71$ & $16.54$ & $\mathbf{-8.73^*}$ $[-14.08, -3.98]$ & $1.205$ & $0.839$ \\
\midrule
\texttt{Hard-Dev} & \texttt{A} & $69.02$ & $52.23$ & $21.33$ & $8.67$ & $\mathbf{-43.55^*}$ $[-56.48, -30.21]$ & $2.019$ & $0.866$ \\
\texttt{Hard-Dev} & \texttt{B-lin} & $76.97$ & $86.29$ & $86.00$ & $85.33$ & $-0.96$ $[-2.64, +0.43]$ & $0.886$ & $0.578$ \\
\texttt{Hard-Dev} & \texttt{B-0} & $74.30$ & $84.41$ & $85.08$ & $85.33$ & $\mathbf{+0.92^*}$ $[+0.41, +1.50]$ & $0.887$ & \texttt{open} \\
\texttt{Hard-Dev} & $\texttt{A}^*$ & $73.40$ & $79.32$ & $76.23$ & $73.18$ & $\mathbf{-6.13^*}$ $[-10.08, -2.50]$ & $1.823$ & $0.706$ \\
\midrule
\texttt{Original} & \texttt{A} & $99.10$ & $91.58$ & $62.34$ & $41.95$ & $\mathbf{-49.63^*}$ $[-66.52, -34.28]$ & $2.983$ & $0.766$ \\
\texttt{Original} & \texttt{B-lin} & $99.63$ & $99.36$ & $98.69$ & $97.97$ & $\mathbf{-1.39^*}$ $[-2.71, -0.31]$ & $0.883$ & $0.431$ \\
\texttt{Original} & \texttt{B-0} & $99.38$ & $99.51$ & $99.34$ & $99.36$ & $-0.16$ $[-0.47, +0.00]$ & $0.883$ & \texttt{open} \\
\texttt{Original} & $\texttt{A}^*$ & $99.45$ & $97.44$ & $96.11$ & $95.45$ & $\mathbf{-1.99^*}$ $[-3.79, -0.57]$ & $2.481$ & $0.579$ \\
\midrule
\texttt{Maze-13} & \texttt{A} & $80.51$ & $52.19$ & $11.62$ & $0.21$ & $\mathbf{-51.97^*}$ $[-63.30, -40.23]$ & $7.129$ & $0.429$ \\
\texttt{Maze-13} & \texttt{B-lin} & $87.36$ & $83.30$ & $73.34$ & $49.36$ & $\mathbf{-33.95^*}$ $[-46.80, -22.44]$ & $0.904$ & $0.208$ \\
\texttt{Maze-13} & \texttt{B-0} & $84.94$ & $51.15$ & $39.06$ & $35.72$ & $\mathbf{-15.43^*}$ $[-21.46, -10.39]$ & $0.916$ & \texttt{open} \\
\texttt{Maze-13} & $\texttt{A}^*$ & $83.11$ & $72.29$ & $36.66$ & $8.75$ & $\mathbf{-63.54^*}$ $[-78.38, -45.25]$ & $14.871$ & $0.273$ \\
\texttt{Maze-13} & $\texttt{B-lin}^*$ & $85.39$ & $78.93$ & $61.80$ & $30.41$ & $\mathbf{-48.52^*}$ $[-64.49, -30.78]$ & $1.017$ & $0.160$ \\
\midrule
\texttt{Maze-15} & \texttt{A} & $41.91$ & $20.51$ & $2.81$ & $0.00$ & $\mathbf{-20.51^*}$ $[-27.97, -13.36]$ & $7.093$ & $0.432$ \\
\texttt{Maze-15} & \texttt{B-lin} & $43.48$ & $36.13$ & $25.90$ & $13.32$ & $\mathbf{-22.81^*}$ $[-27.05, -18.83]$ & $0.904$ & $0.211$ \\
\texttt{Maze-15} & \texttt{B-0} & $49.04$ & $22.85$ & $14.51$ & $12.17$ & $\mathbf{-10.68^*}$ $[-15.49, -6.21]$ & $0.914$ & \texttt{open} \\
\texttt{Maze-15} & $\texttt{A}^*$ & $51.21$ & $36.52$ & $11.88$ & $2.70$ & $\mathbf{-33.83^*}$ $[-42.62, -23.75]$ & $14.463$ & $0.273$ \\
\texttt{Maze-15} & $\texttt{B-lin}^*$ & $51.02$ & $40.51$ & $24.59$ & $10.90$ & $\mathbf{-29.61^*}$ $[-38.73, -19.49]$ & $1.017$ & $0.158$ \\
\midrule
\texttt{SAT-18v} & \texttt{A} & $48.20$ & $55.47$ & $42.19$ & $31.60$ & $\mathbf{-23.87^*}$ $[-37.85, -9.45]$ & $12.254$ & $0.618$ \\
\texttt{SAT-18v} & \texttt{B-lin} & $64.24$ & $84.22$ & $88.46$ & $86.39$ & $+2.17$ $[-3.57, +7.97]$ & $0.952$ & $0.591$ \\
\texttt{SAT-18v} & \texttt{B-0} & $56.45$ & $73.79$ & $77.25$ & $80.10$ & $\mathbf{+6.31^*}$ $[+1.54, +10.16]$ & $0.940$ & \texttt{open} \\
\midrule
\texttt{SAT-24v} & \texttt{A} & $34.79$ & $44.75$ & $34.45$ & $25.55$ & $\mathbf{-19.20^*}$ $[-32.29, -4.49]$ & $11.333$ & $0.620$ \\
\texttt{SAT-24v} & \texttt{B-lin} & $45.51$ & $72.99$ & $80.14$ & $81.15$ & $\mathbf{+8.16^*}$ $[+1.91, +14.06]$ & $0.957$ & $0.591$ \\
\texttt{SAT-24v} & \texttt{B-0} & $40.47$ & $62.85$ & $69.55$ & $73.95$ & $\mathbf{+11.09^*}$ $[+6.48, +15.10]$ & $0.950$ & \texttt{open} \\
\bottomrule
\end{tabular}
\end{center}
\end{table}

\begin{table}[htbp]
\caption{Early solutions lost and cumulative first hits (ten paired seeds). Each loss entry reports a count followed by percentages of all 5,120 observations and of those solved by round 32. The last three columns report percentages with at least one success by each horizon.}
\label{tab:app_r256_loss}
\begin{center}
\scriptsize
\setlength{\tabcolsep}{2.0pt}
\begin{tabular}{@{}llrrrrrrr@{}}
\toprule
Suite & Model & Solved $\le\!R_{32}$ & Lost $R_{64}$ & Lost $R_{128}$ & Lost $R_{256}$ & $V_{64}$ & $V_{128}$ & $V_{256}$ \\
\midrule
\texttt{Heldout} & \texttt{A} & $3846$ & $1369$ {\scriptsize$(26.74/35.60)$} & $2924$ {\scriptsize$(57.11/76.03)$} & $3478$ {\scriptsize$(67.93/90.43)$} & $79.67$ & $79.88$ & $79.88$ \\
\texttt{Heldout} & \texttt{B-lin} & $4168$ & $43$ {\scriptsize$(0.84/1.03)$} & $98$ {\scriptsize$(1.91/2.35)$} & $133$ {\scriptsize$(2.60/3.19)$} & $85.94$ & $86.68$ & $86.89$ \\
\texttt{Heldout} & \texttt{B-0} & $4073$ & $17$ {\scriptsize$(0.33/0.42)$} & $25$ {\scriptsize$(0.49/0.61)$} & $28$ {\scriptsize$(0.55/0.69)$} & $84.02$ & $84.86$ & $85.14$ \\
\texttt{Heldout} & $\texttt{A}^*$ & $4096$ & $273$ {\scriptsize$(5.33/6.67)$} & $494$ {\scriptsize$(9.65/12.06)$} & $647$ {\scriptsize$(12.64/15.80)$} & $85.45$ & $86.19$ & $86.35$ \\
\texttt{LowClue} & $\texttt{A}^*$ & $1357$ & $434$ {\scriptsize$(8.48/31.98)$} & $667$ {\scriptsize$(13.03/49.15)$} & $780$ {\scriptsize$(15.23/57.48)$} & $34.98$ & $36.43$ & $36.60$ \\
\texttt{Hard-Dev} & $\texttt{A}^*$ & $4087$ & $272$ {\scriptsize$(5.31/6.66)$} & $461$ {\scriptsize$(9.00/11.28)$} & $605$ {\scriptsize$(11.82/14.80)$} & $84.86$ & $85.84$ & $86.00$ \\
\texttt{Original} & $\texttt{A}^*$ & $5101$ & $114$ {\scriptsize$(2.23/2.23)$} & $182$ {\scriptsize$(3.55/3.57)$} & $216$ {\scriptsize$(4.22/4.23)$} & $99.69$ & $99.69$ & $99.69$ \\
\texttt{Maze-13} & \texttt{A} & $4412$ & $1769$ {\scriptsize$(34.55/40.10)$} & $3829$ {\scriptsize$(74.79/86.79)$} & $4401$ {\scriptsize$(85.96/99.75)$} & $87.13$ & $87.48$ & $87.52$ \\
\texttt{Maze-13} & \texttt{B-lin} & $4653$ & $426$ {\scriptsize$(8.32/9.16)$} & $941$ {\scriptsize$(18.38/20.22)$} & $2166$ {\scriptsize$(42.30/46.55)$} & $91.70$ & $92.15$ & $92.42$ \\
\texttt{Maze-13} & \texttt{B-0} & $4722$ & $2125$ {\scriptsize$(41.50/45.00)$} & $2742$ {\scriptsize$(53.55/58.07)$} & $2912$ {\scriptsize$(56.88/61.67)$} & $92.87$ & $93.01$ & $93.03$ \\
\texttt{Maze-13} & $\texttt{A}^*$ & $4399$ & $710$ {\scriptsize$(13.87/16.14)$} & $2538$ {\scriptsize$(49.57/57.69)$} & $3958$ {\scriptsize$(77.30/89.97)$} & $86.25$ & $86.60$ & $86.72$ \\
\texttt{Maze-13} & $\texttt{B-lin}^*$ & $4501$ & $472$ {\scriptsize$(9.22/10.49)$} & $1349$ {\scriptsize$(26.35/29.97)$} & $2951$ {\scriptsize$(57.64/65.56)$} & $88.20$ & $88.36$ & $88.40$ \\
\texttt{Maze-15} & \texttt{A} & $2620$ & $1619$ {\scriptsize$(31.62/61.79)$} & $2488$ {\scriptsize$(48.59/94.96)$} & $2620$ {\scriptsize$(51.17/100.00)$} & $53.26$ & $53.52$ & $53.52$ \\
\texttt{Maze-15} & \texttt{B-lin} & $2658$ & $870$ {\scriptsize$(16.99/32.73)$} & $1398$ {\scriptsize$(27.30/52.60)$} & $2012$ {\scriptsize$(39.30/75.70)$} & $53.46$ & $54.08$ & $54.36$ \\
\texttt{Maze-15} & \texttt{B-0} & $3123$ & $1987$ {\scriptsize$(38.81/63.62)$} & $2410$ {\scriptsize$(47.07/77.17)$} & $2529$ {\scriptsize$(49.39/80.98)$} & $62.44$ & $62.91$ & $62.99$ \\
\texttt{Maze-15} & $\texttt{A}^*$ & $3021$ & $1199$ {\scriptsize$(23.42/39.69)$} & $2432$ {\scriptsize$(47.50/80.50)$} & $2888$ {\scriptsize$(56.41/95.60)$} & $60.33$ & $60.72$ & $60.80$ \\
\texttt{Maze-15} & $\texttt{B-lin}^*$ & $3091$ & $1077$ {\scriptsize$(21.04/34.84)$} & $1866$ {\scriptsize$(36.45/60.37)$} & $2546$ {\scriptsize$(49.73/82.37)$} & $61.99$ & $62.46$ & $62.64$ \\
\texttt{SAT-18v} & \texttt{A} & $2881$ & $813$ {\scriptsize$(15.88/28.22)$} & $1502$ {\scriptsize$(29.34/52.13)$} & $1837$ {\scriptsize$(35.88/63.76)$} & $71.89$ & $80.37$ & $84.55$ \\
\texttt{SAT-18v} & \texttt{B-lin} & $3693$ & $95$ {\scriptsize$(1.86/2.57)$} & $228$ {\scriptsize$(4.45/6.17)$} & $384$ {\scriptsize$(7.50/10.40)$} & $86.17$ & $93.69$ & $96.54$ \\
\texttt{SAT-18v} & \texttt{B-0} & $3289$ & $101$ {\scriptsize$(1.97/3.07)$} & $162$ {\scriptsize$(3.16/4.93)$} & $168$ {\scriptsize$(3.28/5.11)$} & $75.88$ & $81.23$ & $84.75$ \\
\bottomrule
\end{tabular}
\end{center}
\end{table}

\clearpage
\subsection{Matched Width Study (\texorpdfstring{\texttt{E11}}{E11})}
\label{app:e11_scale}

\paragraph{Architecture checks and learning-rate pilot.}
We use four heads of dimension 24, 48 or 64 and a feed-forward width of $2d$. The five variants are \texttt{A}, $\texttt{A}_{-1}$, \texttt{B-lin}, \texttt{B-0} and \texttt{D-both}. The two \texttt{A} variants differ only in their initial decay logits. At widths 192 and 256, gate group counts for \texttt{G} are 64 and 85, independent of answer widths 64 and 80. The counts for \texttt{A} are 62 and 83, and for \texttt{B-lin} they are 61 and 82. All 30 wider width--task--seed groups passed the original cap, shared initialization and forced-open gate checks in \texttt{bfloat16} over 64 rounds.

The pilot pools validation solves across \texttt{A} and \texttt{B-lin} for seeds 17 and 29 (256 instances, 1,024 observations per learning rate). The two candidates are $0.0005$ and $0.001$, with ties favoring $0.001$. All six cells select $0.001$ (lock SHA-256 prefix \texttt{ca7e0f67c4598123}). The rule for completing a second arm requires \texttt{A} alone to gain at least two points at the other rate. It never triggers. For width-256 mazes, \texttt{B-lin} alone solves $494/512$ at $0.0005$ and $436/512$ at $0.001$, whereas on width-256 3-SAT \texttt{B-lin} solves $358/512$ ($69.92\%$) at $0.0005$ and $349/512$ ($68.16\%$) at $0.001$, both below \texttt{A}'s $422/512$ ($82.42\%$) at $0.001$ ($322/512$ at $0.0005$). The shared rate therefore need not maximize each architecture's own validation score, though it does not account for \texttt{A}'s width-256 3-SAT lead on the pilot seeds.

\begin{figure}[htbp]
\begin{center}
\includegraphics[width=0.95\textwidth]{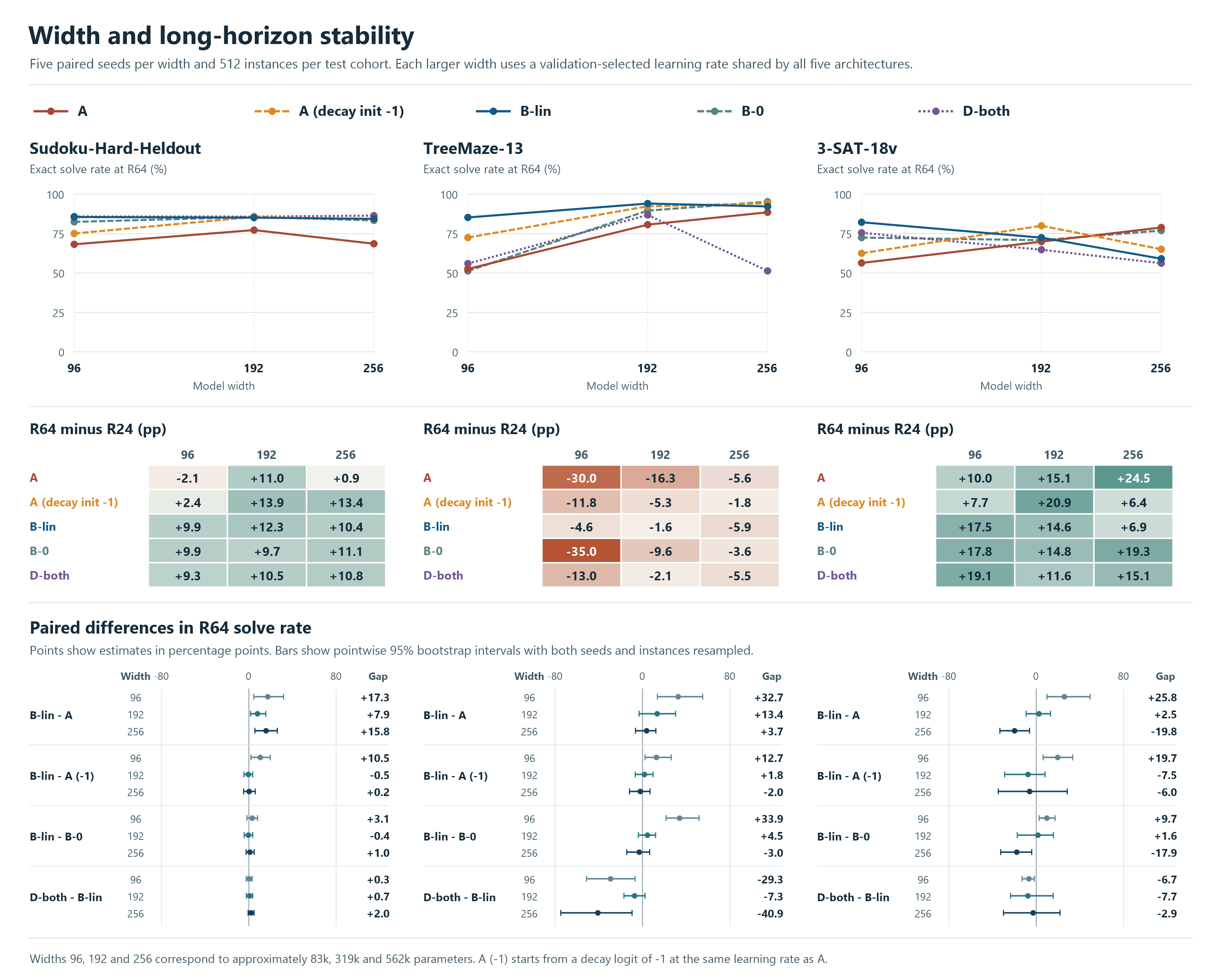}
\end{center}
\caption{Three representative suites in the width study. The trajectories, drift and paired round-64 contrasts use the same five seeds at all three widths; ``A (decay init $-1$)'' and ``A ($-1$)'' denote $\texttt{A}_{-1}$. The separate ten-seed reference at width 96 appears in Tables~\ref{tab:app_e11_means} and~\ref{tab:app_e11_contrasts}.}
\label{fig:app_e11_scale}
\end{figure}

Table~\ref{tab:app_e11_caps} gives the parameter budgets. Tables~\ref{tab:app_e11_means} and~\ref{tab:app_e11_contrasts} include a ten-seed width-96 reference in addition to the five matched pairs. Figure~\ref{fig:app_e11_scale} illustrates three suites. At width 192 on both maze suites, the round-64 intervals for $\texttt{B-lin}-\texttt{B-0}$ include zero, yet the paired differences in $R_{64}-R_{24}$ are $+8.05\pp$ $[+2.73,+13.71]$ and $+17.27\pp$ $[+5.86,+28.87]$.

\begin{table}[htbp]
\caption{Caps, parameter counts and two-seed pilot totals out of 1,024 observations. The last column gives the change for \texttt{A} alone at the lower learning rate relative to the selected rate. The two decay initializations have the same parameter count.}
\label{tab:app_e11_caps}
\begin{center}
\scriptsize
\setlength{\tabcolsep}{2.6pt}
\begin{tabular}{@{}rlrrrrrrrrr@{}}
\toprule
$d$ & Domain & $n_G / n_B$ & $d_a$ & \texttt{G} cap & \texttt{A} & \texttt{B-lin} & \texttt{B-0} & \texttt{D-both} & Pilot $10^{-3} / 5\!\cdot\!10^{-4}$ & \texttt{A} $\Delta_{5\mathrm{e}-4}$ ($\pp$) \\
\midrule
$192$ & Sudoku & $64 / 61$ & $64$ & $318{,}985$ & $318{,}983$ & $318{,}982$ & $306{,}825$ & $318{,}000$ & $833 / 482$ & $-65.82$ \\
$192$ & \texttt{TreeMaze} & $64 / 61$ & $64$ & $319{,}557$ & $319{,}555$ & $319{,}554$ & $307{,}397$ & $319{,}084$ & $890 / 838$ & $-7.23$ \\
$192$ & 3-SAT & $64 / 61$ & $64$ & $318{,}210$ & $318{,}208$ & $318{,}207$ & $306{,}050$ & $318{,}121$ & $802 / 654$ & $-21.88$ \\
$256$ & Sudoku & $85 / 82$ & $80$ & $561{,}758$ & $561{,}756$ & $561{,}755$ & $540{,}169$ & $560{,}387$ & $807 / 799$ & $-1.95$ \\
$256$ & \texttt{TreeMaze} & $85 / 82$ & $80$ & $562{,}522$ & $562{,}520$ & $562{,}519$ & $540{,}933$ & $561{,}855$ & $907 / 842$ & $-24.02$ \\
$256$ & 3-SAT & $85 / 82$ & $80$ & $560{,}727$ & $560{,}725$ & $560{,}724$ & $539{,}138$ & $560{,}588$ & $771 / 680$ & $-19.53$ \\
\bottomrule
\end{tabular}
\end{center}
\end{table}

\begin{table}[htbp]
\caption{Round-64 solve rate in percent and $R_{64}-R_{24}$ in pp in parentheses. Bold gives the highest mean per row. Here $\texttt{A}_{-1}$ initializes $\lambda_0=-1$ at the shared learning rate. Use five seeds at each width for matched comparisons.}
\label{tab:app_e11_means}
\begin{center}
\footnotesize
\setlength{\tabcolsep}{3.2pt}
\begin{tabular}{@{}lrrrrrrr@{}}
\toprule
Suite & $d$ & Seeds & \texttt{A} ($\lambda_0\!=\!-2$) & $\texttt{A}_{-1}$ & \texttt{B-lin} & \texttt{B-0} & \texttt{D-both} \\
\midrule
\multirow{4}{*}{\texttt{Heldout}} & $96$ & $5$ & $68.20$ {\scriptsize$(-2.15)$} & $75.04$ {\scriptsize$(+2.42)$} & $85.51$ {\scriptsize$(+9.92)$} & $82.42$ {\scriptsize$(+9.92)$} & $\mathbf{85.82}$ {\scriptsize$(+9.26)$} \\
 & $96$ & $10$ & $51.27$ {\scriptsize$(-16.82)$} & $79.90$ {\scriptsize$(+7.05)$} & $\mathbf{85.02}$ {\scriptsize$(+9.61)$} & $83.67$ {\scriptsize$(+10.43)$} & $84.45$ {\scriptsize$(+9.59)$} \\
 & $192$ & $5$ & $77.23$ {\scriptsize$(+10.98)$} & $85.59$ {\scriptsize$(+13.91)$} & $85.12$ {\scriptsize$(+12.27)$} & $85.55$ {\scriptsize$(+9.69)$} & $\mathbf{85.78}$ {\scriptsize$(+10.55)$} \\
 & $256$ & $5$ & $68.55$ {\scriptsize$(+0.86)$} & $84.10$ {\scriptsize$(+13.40)$} & $84.34$ {\scriptsize$(+10.35)$} & $83.36$ {\scriptsize$(+11.09)$} & $\mathbf{86.37}$ {\scriptsize$(+10.78)$} \\
\midrule
\multirow{4}{*}{\texttt{LowClue}} & $96$ & $5$ & $7.03$ {\scriptsize$(-12.85)$} & $21.52$ {\scriptsize$(+2.93)$} & $\mathbf{44.57}$ {\scriptsize$(+24.14)$} & $38.52$ {\scriptsize$(+21.95)$} & $44.14$ {\scriptsize$(+19.84)$} \\
 & $96$ & $10$ & $3.61$ {\scriptsize$(-10.70)$} & $25.27$ {\scriptsize$(+7.83)$} & $43.44$ {\scriptsize$(+22.32)$} & $41.95$ {\scriptsize$(+23.98)$} & $\mathbf{44.61}$ {\scriptsize$(+21.31)$} \\
 & $192$ & $5$ & $19.38$ {\scriptsize$(+4.10)$} & $33.87$ {\scriptsize$(+15.35)$} & $41.52$ {\scriptsize$(+20.86)$} & $\mathbf{44.84}$ {\scriptsize$(+22.97)$} & $42.93$ {\scriptsize$(+19.22)$} \\
 & $256$ & $5$ & $10.27$ {\scriptsize$(-1.99)$} & $34.14$ {\scriptsize$(+11.68)$} & $38.55$ {\scriptsize$(+17.03)$} & $39.96$ {\scriptsize$(+19.73)$} & $\mathbf{43.91}$ {\scriptsize$(+21.56)$} \\
\midrule
\multirow{4}{*}{\texttt{Hard-Dev}} & $96$ & $5$ & $68.12$ {\scriptsize$(-1.52)$} & $74.65$ {\scriptsize$(+1.68)$} & $\mathbf{86.64}$ {\scriptsize$(+10.23)$} & $83.12$ {\scriptsize$(+10.78)$} & $85.35$ {\scriptsize$(+8.32)$} \\
 & $96$ & $10$ & $52.23$ {\scriptsize$(-16.80)$} & $79.32$ {\scriptsize$(+5.92)$} & $\mathbf{86.29}$ {\scriptsize$(+9.32)$} & $84.41$ {\scriptsize$(+10.12)$} & $84.79$ {\scriptsize$(+9.00)$} \\
 & $192$ & $5$ & $77.73$ {\scriptsize$(+8.48)$} & $85.62$ {\scriptsize$(+12.89)$} & $\mathbf{85.82}$ {\scriptsize$(+11.72)$} & $85.35$ {\scriptsize$(+9.57)$} & $85.55$ {\scriptsize$(+10.08)$} \\
 & $256$ & $5$ & $70.62$ {\scriptsize$(+1.80)$} & $83.05$ {\scriptsize$(+10.43)$} & $\mathbf{85.78}$ {\scriptsize$(+10.23)$} & $82.89$ {\scriptsize$(+10.39)$} & $85.74$ {\scriptsize$(+11.17)$} \\
\midrule
\multirow{4}{*}{\texttt{Original}} & $96$ & $5$ & $96.17$ {\scriptsize$(-2.73)$} & $95.35$ {\scriptsize$(-4.06)$} & $\mathbf{99.84}$ {\scriptsize$(+0.20)$} & $99.41$ {\scriptsize$(+0.16)$} & $99.49$ {\scriptsize$(-0.16)$} \\
 & $96$ & $10$ & $91.58$ {\scriptsize$(-7.52)$} & $97.44$ {\scriptsize$(-2.01)$} & $99.36$ {\scriptsize$(-0.27)$} & $\mathbf{99.51}$ {\scriptsize$(+0.14)$} & $98.69$ {\scriptsize$(-0.94)$} \\
 & $192$ & $5$ & $99.22$ {\scriptsize$(+0.39)$} & $99.57$ {\scriptsize$(+0.35)$} & $99.49$ {\scriptsize$(+0.23)$} & $\mathbf{99.73}$ {\scriptsize$(+0.31)$} & $99.26$ {\scriptsize$(-0.04)$} \\
 & $256$ & $5$ & $97.85$ {\scriptsize$(-0.86)$} & $99.06$ {\scriptsize$(+0.16)$} & $98.98$ {\scriptsize$(-0.35)$} & $99.57$ {\scriptsize$(+0.31)$} & $\mathbf{99.73}$ {\scriptsize$(+0.16)$} \\
\midrule
\multirow{4}{*}{\texttt{Maze-13}} & $96$ & $5$ & $52.58$ {\scriptsize$(-30.00)$} & $72.50$ {\scriptsize$(-11.80)$} & $\mathbf{85.23}$ {\scriptsize$(-4.61)$} & $51.29$ {\scriptsize$(-35.04)$} & $55.98$ {\scriptsize$(-13.01)$} \\
 & $96$ & $10$ & $52.19$ {\scriptsize$(-28.32)$} & $69.80$ {\scriptsize$(-14.28)$} & $\mathbf{83.30}$ {\scriptsize$(-4.06)$} & $51.15$ {\scriptsize$(-33.79)$} & $66.07$ {\scriptsize$(-11.48)$} \\
 & $192$ & $5$ & $80.66$ {\scriptsize$(-16.33)$} & $92.30$ {\scriptsize$(-5.27)$} & $\mathbf{94.06}$ {\scriptsize$(-1.60)$} & $89.57$ {\scriptsize$(-9.65)$} & $86.80$ {\scriptsize$(-2.15)$} \\
 & $256$ & $5$ & $88.52$ {\scriptsize$(-5.59)$} & $94.22$ {\scriptsize$(-1.80)$} & $92.23$ {\scriptsize$(-5.86)$} & $\mathbf{95.23}$ {\scriptsize$(-3.63)$} & $51.33$ {\scriptsize$(-5.51)$} \\
\midrule
\multirow{4}{*}{\texttt{Maze-15}} & $96$ & $5$ & $20.86$ {\scriptsize$(-21.48)$} & $32.07$ {\scriptsize$(-13.09)$} & $\mathbf{36.99}$ {\scriptsize$(-9.30)$} & $26.84$ {\scriptsize$(-27.97)$} & $23.28$ {\scriptsize$(-4.88)$} \\
 & $96$ & $10$ & $20.51$ {\scriptsize$(-21.41)$} & $31.93$ {\scriptsize$(-15.33)$} & $\mathbf{36.13}$ {\scriptsize$(-7.34)$} & $22.85$ {\scriptsize$(-26.19)$} & $32.07$ {\scriptsize$(-5.74)$} \\
 & $192$ & $5$ & $51.25$ {\scriptsize$(-18.24)$} & $57.66$ {\scriptsize$(-10.35)$} & $\mathbf{68.48}$ {\scriptsize$(-3.05)$} & $66.80$ {\scriptsize$(-20.31)$} & $45.00$ {\scriptsize$(-1.33)$} \\
 & $256$ & $5$ & $38.40$ {\scriptsize$(-9.61)$} & $66.25$ {\scriptsize$(-3.59)$} & $59.96$ {\scriptsize$(-7.89)$} & $\mathbf{70.31}$ {\scriptsize$(-16.64)$} & $30.86$ {\scriptsize$(-5.51)$} \\
\midrule
\multirow{4}{*}{\texttt{SAT-18v}} & $96$ & $5$ & $56.37$ {\scriptsize$(+10.04)$} & $62.50$ {\scriptsize$(+7.66)$} & $\mathbf{82.19}$ {\scriptsize$(+17.50)$} & $72.46$ {\scriptsize$(+17.77)$} & $75.51$ {\scriptsize$(+19.10)$} \\
 & $96$ & $10$ & $55.47$ {\scriptsize$(+7.27)$} & $65.23$ {\scriptsize$(+7.71)$} & $\mathbf{84.22}$ {\scriptsize$(+19.98)$} & $73.79$ {\scriptsize$(+17.34)$} & $75.66$ {\scriptsize$(+18.28)$} \\
 & $192$ & $5$ & $69.88$ {\scriptsize$(+15.12)$} & $\mathbf{79.96}$ {\scriptsize$(+20.94)$} & $72.42$ {\scriptsize$(+14.61)$} & $70.82$ {\scriptsize$(+14.80)$} & $64.77$ {\scriptsize$(+11.64)$} \\
 & $256$ & $5$ & $\mathbf{78.87}$ {\scriptsize$(+24.49)$} & $65.08$ {\scriptsize$(+6.41)$} & $59.06$ {\scriptsize$(+6.91)$} & $76.91$ {\scriptsize$(+19.26)$} & $56.21$ {\scriptsize$(+15.12)$} \\
\midrule
\multirow{4}{*}{\texttt{SAT-24v}} & $96$ & $5$ & $45.82$ {\scriptsize$(+11.68)$} & $52.89$ {\scriptsize$(+13.09)$} & $\mathbf{71.72}$ {\scriptsize$(+25.12)$} & $60.90$ {\scriptsize$(+21.48)$} & $61.76$ {\scriptsize$(+22.03)$} \\
 & $96$ & $10$ & $44.75$ {\scriptsize$(+9.96)$} & $54.82$ {\scriptsize$(+13.96)$} & $\mathbf{72.99}$ {\scriptsize$(+27.48)$} & $62.85$ {\scriptsize$(+22.38)$} & $63.03$ {\scriptsize$(+21.76)$} \\
 & $192$ & $5$ & $56.41$ {\scriptsize$(+17.30)$} & $\mathbf{66.91}$ {\scriptsize$(+25.35)$} & $60.66$ {\scriptsize$(+19.57)$} & $58.83$ {\scriptsize$(+17.97)$} & $52.58$ {\scriptsize$(+15.51)$} \\
 & $256$ & $5$ & $\mathbf{64.88}$ {\scriptsize$(+27.62)$} & $55.16$ {\scriptsize$(+12.85)$} & $51.60$ {\scriptsize$(+13.87)$} & $61.25$ {\scriptsize$(+22.73)$} & $45.43$ {\scriptsize$(+16.64)$} \\
\bottomrule
\end{tabular}
\end{center}
\end{table}

\begin{table}[htbp]
\caption{Three width-256 fits with zero exact solves at round 64, each evaluated on two suites. Sampled training losses and gradient norms are finite. We retain all fits in means and intervals.}
\label{tab:app_e11_zero}
\begin{center}
\footnotesize
\setlength{\tabcolsep}{4.5pt}
\begin{tabular}{@{}rlrlrrr@{}}
\toprule
Width $d$ & Model & Seed & Affected suites & Initial loss & Final loss & Peak sampled $\lVert\nabla\rVert$ \\
\midrule
$256$ & \texttt{D-both} & $17$ & \texttt{Maze-13}, \texttt{Maze-15} & $1.5564$ & $0.6509$ & $6.5956$ \\
$256$ & \texttt{D-both} & $29$ & \texttt{Maze-13}, \texttt{Maze-15} & $1.5096$ & $0.8111$ & $5.6350$ \\
$256$ & \texttt{D-both} & $17$ & \texttt{SAT-18v}, \texttt{SAT-24v} & $1.0032$ & $0.6929$ & $10.1779$ \\
\bottomrule
\end{tabular}
\end{center}
\end{table}

\begin{table}[htbp]
\caption{Primary round-64 architecture contrasts in pp with $(+/0/-)$ per-seed sign counts on first rows and crossed $95\%$ intervals on second rows. Positive values favor the first model. Stars mark intervals excluding zero. Here $\texttt{A}_{-1}$ uses $\lambda_0=-1$ at the shared learning rate. The ten-seed width-96 rows are separate references.}
\label{tab:app_e11_contrasts}
\begin{center}
\scriptsize
\setlength{\tabcolsep}{6.0pt}
\begin{tabular}{@{}lrrrrrr@{}}
\toprule
Suite & $d$ & Seeds & $\texttt{B-lin} - \texttt{A}$ & $\texttt{B-lin} - \texttt{A}_{-1}$ & $\texttt{B-lin} - \texttt{B-0}$ & $\texttt{D-both} - \texttt{B-lin}$ \\
\midrule
\multirow{8}{*}{\texttt{Heldout}} & $96$ & $5$ & $\mathbf{+17.30^*}$ {\tiny$(5/0/0)$} & $\mathbf{+10.47^*}$ {\tiny$(4/0/1)$} & $+3.09$ {\tiny$(3/0/2)$} & $+0.31$ {\tiny$(2/0/3)$} \\
 &  &  & $[+4.57, +31.84]$ & $[+1.91, +19.61]$ & $[-1.80, +8.01]$ & $[-2.34, +3.05]$ \\
 & $96$ & $10$ & $\mathbf{+33.75^*}$ {\tiny$(10/0/0)$} & $+5.12$ {\tiny$(7/0/3)$} & $+1.35$ {\tiny$(5/0/5)$} & $-0.57$ {\tiny$(5/0/5)$} \\
 &  &  & $[+19.16, +49.04]$ & $[-0.31, +11.48]$ & $[-1.91, +4.73]$ & $[-4.43, +2.66]$ \\
 & $192$ & $5$ & $\mathbf{+7.89^*}$ {\tiny$(4/0/1)$} & $-0.47$ {\tiny$(3/0/2)$} & $-0.43$ {\tiny$(2/0/3)$} & $+0.66$ {\tiny$(3/0/2)$} \\
 &  &  & $[+1.52, +15.51]$ & $[-4.49, +3.44]$ & $[-4.26, +3.52]$ & $[-2.27, +3.48]$ \\
 & $256$ & $5$ & $\mathbf{+15.78^*}$ {\tiny$(5/0/0)$} & $+0.23$ {\tiny$(2/0/3)$} & $+0.98$ {\tiny$(4/0/1)$} & $+2.03$ {\tiny$(4/0/1)$} \\
 &  &  & $[+5.55, +26.09]$ & $[-4.77, +5.86]$ & $[-2.58, +4.88]$ & $[-0.66, +4.80]$ \\
\midrule
\multirow{8}{*}{\texttt{LowClue}} & $96$ & $5$ & $\mathbf{+37.54^*}$ {\tiny$(5/0/0)$} & $\mathbf{+23.05^*}$ {\tiny$(5/0/0)$} & $+6.05$ {\tiny$(4/0/1)$} & $-0.43$ {\tiny$(2/0/3)$} \\
 &  &  & $[+29.84, +43.98]$ & $[+7.38, +38.32]$ & $[-1.56, +15.47]$ & $[-6.33, +5.86]$ \\
 & $96$ & $10$ & $\mathbf{+39.82^*}$ {\tiny$(10/0/0)$} & $\mathbf{+18.16^*}$ {\tiny$(10/0/0)$} & $+1.48$ {\tiny$(7/0/3)$} & $+1.17$ {\tiny$(5/0/5)$} \\
 &  &  & $[+34.86, +44.36]$ & $[+8.73, +27.99]$ & $[-3.96, +7.77]$ & $[-4.94, +7.01]$ \\
 & $192$ & $5$ & $\mathbf{+22.15^*}$ {\tiny$(5/0/0)$} & $+7.66$ {\tiny$(4/0/1)$} & $-3.32$ {\tiny$(2/0/3)$} & $+1.41$ {\tiny$(3/0/2)$} \\
 &  &  & $[+8.20, +36.60]$ & $[-1.25, +17.62]$ & $[-11.48, +4.92]$ & $[-5.62, +8.91]$ \\
 & $256$ & $5$ & $\mathbf{+28.28^*}$ {\tiny$(5/0/0)$} & $+4.41$ {\tiny$(4/0/1)$} & $-1.41$ {\tiny$(2/0/3)$} & $+5.35$ {\tiny$(4/0/1)$} \\
 &  &  & $[+21.41, +34.77]$ & $[-6.02, +13.95]$ & $[-10.86, +10.23]$ & $[-2.81, +12.93]$ \\
\midrule
\multirow{8}{*}{\texttt{Hard-Dev}} & $96$ & $5$ & $\mathbf{+18.52^*}$ {\tiny$(5/0/0)$} & $\mathbf{+11.99^*}$ {\tiny$(4/1/0)$} & $+3.52$ {\tiny$(4/0/1)$} & $-1.29$ {\tiny$(1/0/4)$} \\
 &  &  & $[+6.45, +31.76]$ & $[+3.87, +20.70]$ & $[-0.31, +7.62]$ & $[-4.41, +2.03]$ \\
 & $96$ & $10$ & $\mathbf{+34.06^*}$ {\tiny$(10/0/0)$} & $\mathbf{+6.97^*}$ {\tiny$(8/1/1)$} & $+1.88$ {\tiny$(6/0/4)$} & $-1.50$ {\tiny$(4/0/6)$} \\
 &  &  & $[+19.77, +49.45]$ & $[+1.76, +13.05]$ & $[-0.66, +4.63]$ & $[-5.12, +1.68]$ \\
 & $192$ & $5$ & $\mathbf{+8.09^*}$ {\tiny$(5/0/0)$} & $+0.20$ {\tiny$(3/0/2)$} & $+0.47$ {\tiny$(3/0/2)$} & $-0.27$ {\tiny$(1/1/3)$} \\
 &  &  & $[+2.85, +14.26]$ & $[-2.73, +3.24]$ & $[-2.54, +3.44]$ & $[-2.77, +2.15]$ \\
 & $256$ & $5$ & $\mathbf{+15.16^*}$ {\tiny$(5/0/0)$} & $+2.73$ {\tiny$(2/0/3)$} & $+2.89$ {\tiny$(4/0/1)$} & $-0.04$ {\tiny$(3/0/2)$} \\
 &  &  & $[+5.27, +25.51]$ & $[-3.05, +10.08]$ & $[-0.94, +7.19]$ & $[-3.12, +2.89]$ \\
\midrule
\multirow{8}{*}{\texttt{Original}} & $96$ & $5$ & $\mathbf{+3.67^*}$ {\tiny$(5/0/0)$} & $\mathbf{+4.49^*}$ {\tiny$(5/0/0)$} & $+0.43$ {\tiny$(5/0/0)$} & $-0.35$ {\tiny$(1/0/4)$} \\
 &  &  & $[+1.05, +7.97]$ & $[+1.21, +8.24]$ & $[+0.00, +0.90]$ & $[-1.09, +0.23]$ \\
 & $96$ & $10$ & $\mathbf{+7.77^*}$ {\tiny$(10/0/0)$} & $+1.91$ {\tiny$(6/0/4)$} & $-0.16$ {\tiny$(6/0/4)$} & $-0.66$ {\tiny$(3/0/7)$} \\
 &  &  & $[+2.93, +13.79]$ & $[-0.25, +4.59]$ & $[-0.84, +0.41]$ & $[-1.84, +0.37]$ \\
 & $192$ & $5$ & $+0.27$ {\tiny$(3/1/1)$} & $-0.08$ {\tiny$(1/0/4)$} & $-0.23$ {\tiny$(2/0/3)$} & $-0.23$ {\tiny$(2/0/3)$} \\
 &  &  & $[-0.31, +1.05]$ & $[-0.86, +0.82]$ & $[-0.90, +0.39]$ & $[-1.17, +0.62]$ \\
 & $256$ & $5$ & $+1.13$ {\tiny$(2/1/2)$} & $-0.08$ {\tiny$(4/0/1)$} & $-0.59$ {\tiny$(1/1/3)$} & $+0.74$ {\tiny$(3/1/1)$} \\
 &  &  & $[-1.02, +3.95]$ & $[-1.84, +1.37]$ & $[-2.15, +0.59]$ & $[-0.31, +2.27]$ \\
\midrule
\multirow{8}{*}{\texttt{Maze-13}} & $96$ & $5$ & $\mathbf{+32.66^*}$ {\tiny$(5/0/0)$} & $\mathbf{+12.73^*}$ {\tiny$(4/0/1)$} & $\mathbf{+33.95^*}$ {\tiny$(5/0/0)$} & $\mathbf{-29.26^*}$ {\tiny$(1/0/4)$} \\
 &  &  & $[+13.63, +55.16]$ & $[+2.27, +26.37]$ & $[+21.64, +51.84]$ & $[-51.33, -6.84]$ \\
 & $96$ & $10$ & $\mathbf{+31.11^*}$ {\tiny$(9/0/1)$} & $\mathbf{+13.50^*}$ {\tiny$(9/0/1)$} & $\mathbf{+32.15^*}$ {\tiny$(10/0/0)$} & $\mathbf{-17.23^*}$ {\tiny$(3/0/7)$} \\
 &  &  & $[+17.54, +45.16]$ & $[+7.44, +20.51]$ & $[+22.34, +43.96]$ & $[-33.14, -2.30]$ \\
 & $192$ & $5$ & $+13.40$ {\tiny$(4/0/1)$} & $+1.76$ {\tiny$(4/0/1)$} & $+4.49$ {\tiny$(4/0/1)$} & $-7.27$ {\tiny$(1/0/4)$} \\
 &  &  & $[-3.16, +30.31]$ & $[-6.68, +9.69]$ & $[-3.83, +11.95]$ & $[-17.07, +2.30]$ \\
 & $256$ & $5$ & $+3.71$ {\tiny$(4/0/1)$} & $-1.99$ {\tiny$(3/0/2)$} & $-3.01$ {\tiny$(3/0/2)$} & $\mathbf{-40.90^*}$ {\tiny$(0/0/5)$} \\
 &  &  & $[-6.45, +12.23]$ & $[-11.92, +6.91]$ & $[-14.41, +6.52]$ & $[-74.88, -9.61]$ \\
\midrule
\multirow{8}{*}{\texttt{Maze-15}} & $96$ & $5$ & $\mathbf{+16.13^*}$ {\tiny$(4/0/1)$} & $+4.92$ {\tiny$(3/0/2)$} & $+10.16$ {\tiny$(4/0/1)$} & $-13.71$ {\tiny$(2/0/3)$} \\
 &  &  & $[+4.10, +29.26]$ & $[-6.29, +18.32]$ & $[-2.34, +27.89]$ & $[-30.94, +5.55]$ \\
 & $96$ & $10$ & $\mathbf{+15.62^*}$ {\tiny$(8/0/2)$} & $+4.20$ {\tiny$(7/0/3)$} & $\mathbf{+13.28^*}$ {\tiny$(8/0/2)$} & $-4.06$ {\tiny$(5/0/5)$} \\
 &  &  & $[+5.49, +25.49]$ & $[-2.21, +11.58]$ & $[+4.00, +23.42]$ & $[-17.17, +9.18]$ \\
 & $192$ & $5$ & $+17.23$ {\tiny$(4/0/1)$} & $+10.82$ {\tiny$(2/0/3)$} & $+1.68$ {\tiny$(3/0/2)$} & $\mathbf{-23.48^*}$ {\tiny$(1/0/4)$} \\
 &  &  & $[-3.05, +37.19]$ & $[-8.83, +33.05]$ & $[-10.78, +14.22]$ & $[-46.76, -6.33]$ \\
 & $256$ & $5$ & $\mathbf{+21.56^*}$ {\tiny$(5/0/0)$} & $-6.29$ {\tiny$(2/0/3)$} & $-10.35$ {\tiny$(1/0/4)$} & $\mathbf{-29.10^*}$ {\tiny$(0/0/5)$} \\
 &  &  & $[+7.89, +37.93]$ & $[-17.97, +4.73]$ & $[-32.23, +15.04]$ & $[-37.93, -19.57]$ \\
\midrule
\multirow{8}{*}{\texttt{SAT-18v}} & $96$ & $5$ & $\mathbf{+25.82^*}$ {\tiny$(5/0/0)$} & $\mathbf{+19.69^*}$ {\tiny$(5/0/0)$} & $\mathbf{+9.73^*}$ {\tiny$(5/0/0)$} & $\mathbf{-6.68^*}$ {\tiny$(0/0/5)$} \\
 &  &  & $[+9.88, +49.38]$ & $[+6.33, +33.44]$ & $[+2.73, +17.30]$ & $[-12.93, -1.80]$ \\
 & $96$ & $10$ & $\mathbf{+28.75^*}$ {\tiny$(10/0/0)$} & $\mathbf{+18.98^*}$ {\tiny$(9/0/1)$} & $\mathbf{+10.43^*}$ {\tiny$(10/0/0)$} & $\mathbf{-8.55^*}$ {\tiny$(0/0/10)$} \\
 &  &  & $[+15.72, +43.50]$ & $[+9.43, +29.18]$ & $[+5.62, +15.64]$ & $[-13.54, -3.98]$ \\
 & $192$ & $5$ & $+2.54$ {\tiny$(4/0/1)$} & $-7.54$ {\tiny$(3/0/2)$} & $+1.60$ {\tiny$(4/0/1)$} & $-7.66$ {\tiny$(1/0/4)$} \\
 &  &  & $[-9.22, +13.16]$ & $[-28.91, +8.09]$ & $[-17.34, +15.78]$ & $[-23.55, +15.59]$ \\
 & $256$ & $5$ & $\mathbf{-19.80^*}$ {\tiny$(1/0/4)$} & $-6.02$ {\tiny$(2/0/3)$} & $\mathbf{-17.85^*}$ {\tiny$(1/0/4)$} & $-2.85$ {\tiny$(2/0/3)$} \\
 &  &  & $[-33.28, -6.09]$ & $[-34.77, +28.40]$ & $[-32.50, -4.10]$ & $[-29.96, +21.80]$ \\
\midrule
\multirow{8}{*}{\texttt{SAT-24v}} & $96$ & $5$ & $\mathbf{+25.90^*}$ {\tiny$(5/0/0)$} & $\mathbf{+18.83^*}$ {\tiny$(5/0/0)$} & $\mathbf{+10.82^*}$ {\tiny$(5/0/0)$} & $\mathbf{-9.96^*}$ {\tiny$(0/0/5)$} \\
 &  &  & $[+12.07, +46.68]$ & $[+6.68, +30.66]$ & $[+3.24, +19.14]$ & $[-17.07, -4.22]$ \\
 & $96$ & $10$ & $\mathbf{+28.24^*}$ {\tiny$(10/0/0)$} & $\mathbf{+18.16^*}$ {\tiny$(10/0/0)$} & $\mathbf{+10.14^*}$ {\tiny$(10/0/0)$} & $\mathbf{-9.96^*}$ {\tiny$(1/0/9)$} \\
 &  &  & $[+17.25, +40.82]$ & $[+10.14, +26.27]$ & $[+5.10, +15.61]$ & $[-15.59, -4.73]$ \\
 & $192$ & $5$ & $+4.26$ {\tiny$(4/0/1)$} & $-6.25$ {\tiny$(2/0/3)$} & $+1.84$ {\tiny$(3/0/2)$} & $-8.09$ {\tiny$(1/0/4)$} \\
 &  &  & $[-7.07, +14.37]$ & $[-23.24, +8.16]$ & $[-13.28, +13.55]$ & $[-24.14, +14.49]$ \\
 & $256$ & $5$ & $\mathbf{-13.28^*}$ {\tiny$(1/0/4)$} & $-3.55$ {\tiny$(2/0/3)$} & $-9.65$ {\tiny$(1/0/4)$} & $-6.17$ {\tiny$(2/0/3)$} \\
 &  &  & $[-23.16, -3.48]$ & $[-25.04, +22.07]$ & $[-20.66, +1.45]$ & $[-32.93, +15.16]$ \\
\bottomrule
\end{tabular}
\end{center}
\end{table}

\paragraph{Zero-solve observations.}
The three fits in Table~\ref{tab:app_e11_zero} account for six ID and OOD records. A zero exact-solve rate with finite logs describes failure to obtain complete solutions. It does not demonstrate numerical divergence. The five-pair analyses keep these fits. As a descriptive post hoc influence check only, the remaining three maze pairs give mean $\texttt{D-both}-\texttt{B-lin}$ differences of $-11.98$ and $-24.15\pp$ at round 64. The remaining four SAT pairs give $+10.01$ and $+6.25\pp$. Conditioning on the observed outcome makes these subsets unsuitable as replacement estimates.

\paragraph{Prespecified secondary horizon.}
Table~\ref{tab:app_e11_r128} gives all 96 matched round-128 estimates. The positive width-256 differences for \texttt{D-both} on Heldout and Original and its negative differences on both maze suites refer to the entire architecture. The five-seed intervals are pointwise and exploratory in their breadth.

% BEGIN SECONDARY TABLE
\begin{table}[htbp]
\caption{Prespecified secondary endpoint in the width study. Paired round-128 differences in pp for the same five seeds at each width. Brackets show pointwise $95\%$ crossed intervals. Stars mark exclusion of zero. $\texttt{A}_{-1}$ uses the shared rate.}
\label{tab:app_e11_r128}
\begin{center}
\footnotesize
\setlength{\tabcolsep}{4.5pt}
\begin{tabular}{@{}lrrrrr@{}}
\toprule
Suite & $d$ & $\texttt{B-lin}-\texttt{A}$ & $\texttt{B-lin}-\texttt{A}_{-1}$ & $\texttt{B-lin}-\texttt{B-0}$ & $\texttt{D-both}-\texttt{B-lin}$ \\
\midrule
\multirow{6}{*}{Hard-Heldout} & $96$ & $\mathbf{+63.79^*}$ & $\mathbf{+17.30^*}$ & $+3.28$ & $-1.29$ \\
 &  & $[+45.70, +81.68]$ & $[+5.39, +29.96]$ & $[-1.33, +7.85]$ & $[-4.77, +2.34]$ \\
 & $192$ & $\mathbf{+28.95^*}$ & $+0.62$ & $-0.62$ & $-1.21$ \\
 &  & $[+9.69, +50.20]$ & $[-4.77, +6.25]$ & $[-4.61, +3.32]$ & $[-5.04, +2.38]$ \\
 & $256$ & $\mathbf{+33.44^*}$ & $\mathbf{+14.57^*}$ & $-0.62$ & $\mathbf{+3.98^*}$ \\
 &  & $[+14.96, +51.60]$ & $[+1.76, +31.17]$ & $[-5.70, +3.91]$ & $[+0.47, +8.12]$ \\
\midrule
\multirow{6}{*}{LowClue} & $96$ & $\mathbf{+47.19^*}$ & $\mathbf{+32.70^*}$ & $+5.66$ & $-3.63$ \\
 &  & $[+42.46, +51.99]$ & $[+21.84, +43.24]$ & $[-1.91, +14.53]$ & $[-10.82, +3.44]$ \\
 & $192$ & $\mathbf{+33.71^*}$ & $\mathbf{+14.73^*}$ & $-2.89$ & $-0.08$ \\
 &  & $[+21.91, +45.31]$ & $[+4.45, +25.59]$ & $[-10.86, +5.27]$ & $[-7.15, +8.32]$ \\
 & $256$ & $\mathbf{+32.81^*}$ & $\mathbf{+17.23^*}$ & $-4.88$ & $+9.06$ \\
 &  & $[+27.93, +37.97]$ & $[+2.73, +31.45]$ & $[-16.80, +8.98]$ & $[-1.91, +19.80]$ \\
\midrule
\multirow{6}{*}{Hard-Dev} & $96$ & $\mathbf{+61.72^*}$ & $\mathbf{+17.62^*}$ & $+3.36$ & $-2.19$ \\
 &  & $[+42.89, +80.62]$ & $[+5.98, +29.77]$ & $[-0.59, +7.38]$ & $[-5.66, +1.41]$ \\
 & $192$ & $\mathbf{+27.03^*}$ & $+1.13$ & $+0.51$ & $-1.60$ \\
 &  & $[+7.58, +47.66]$ & $[-2.81, +5.94]$ & $[-2.70, +3.59]$ & $[-5.00, +1.37]$ \\
 & $256$ & $\mathbf{+34.84^*}$ & $\mathbf{+14.96^*}$ & $+0.98$ & $+1.84$ \\
 &  & $[+17.23, +51.88]$ & $[+2.42, +30.39]$ & $[-4.10, +5.90]$ & $[-1.99, +6.13]$ \\
\midrule
\multirow{6}{*}{Original} & $96$ & $\mathbf{+34.69^*}$ & $\mathbf{+6.64^*}$ & $\mathbf{+0.51^*}$ & $\mathbf{-1.02^*}$ \\
 &  & $[+11.84, +67.50]$ & $[+2.19, +11.25]$ & $[+0.12, +0.98]$ & $[-2.42, -0.04]$ \\
 & $192$ & $\mathbf{+7.42^*}$ & $+0.31$ & $-0.27$ & $-1.37$ \\
 &  & $[+0.94, +14.88]$ & $[-0.74, +1.68]$ & $[-1.02, +0.35]$ & $[-3.59, +0.55]$ \\
 & $256$ & $\mathbf{+6.17^*}$ & $+4.49$ & $\mathbf{-2.30^*}$ & $\mathbf{+2.38^*}$ \\
 &  & $[+0.47, +15.27]$ & $[-2.34, +14.26]$ & $[-4.41, -0.43]$ & $[+0.59, +4.45]$ \\
\midrule
\multirow{6}{*}{Maze-13} & $96$ & $\mathbf{+59.92^*}$ & $\mathbf{+30.12^*}$ & $\mathbf{+33.59^*}$ & $\mathbf{-36.56^*}$ \\
 &  & $[+42.69, +77.11]$ & $[+9.10, +58.67]$ & $[+18.32, +51.60]$ & $[-60.59, -5.66]$ \\
 & $192$ & $\mathbf{+46.88^*}$ & $+13.09$ & $+3.75$ & $-10.04$ \\
 &  & $[+12.11, +80.00]$ & $[-7.73, +33.55]$ & $[-10.66, +16.02]$ & $[-23.24, +3.05]$ \\
 & $256$ & $+13.36$ & $-1.99$ & $-10.62$ & $\mathbf{-50.43^*}$ \\
 &  & $[-3.48, +30.70]$ & $[-15.66, +13.36]$ & $[-27.81, +4.77]$ & $[-77.89, -24.69]$ \\
\midrule
\multirow{6}{*}{Maze-15} & $96$ & $\mathbf{+22.30^*}$ & $+9.06$ & $+6.95$ & $-9.57$ \\
 &  & $[+14.65, +30.39]$ & $[-1.29, +22.97]$ & $[-4.77, +21.37]$ & $[-27.15, +11.84]$ \\
 & $192$ & $\mathbf{+34.77^*}$ & $+19.45$ & $-1.02$ & $-19.10$ \\
 &  & $[+16.05, +53.87]$ & $[-3.44, +41.76]$ & $[-18.16, +16.25]$ & $[-38.67, +0.00]$ \\
 & $256$ & $\mathbf{+20.08^*}$ & $-9.02$ & $-21.13$ & $\mathbf{-30.39^*}$ \\
 &  & $[+5.00, +38.95]$ & $[-32.85, +7.27]$ & $[-43.59, +7.27]$ & $[-48.44, -13.40]$ \\
\midrule
\multirow{6}{*}{SAT-18v} & $96$ & $\mathbf{+46.02^*}$ & $\mathbf{+30.63^*}$ & $+8.05$ & $-2.19$ \\
 &  & $[+21.17, +71.45]$ & $[+13.20, +46.29]$ & $[-0.82, +16.41]$ & $[-9.38, +5.59]$ \\
 & $192$ & $+13.28$ & $+3.55$ & $-7.97$ & $-13.71$ \\
 &  & $[-11.60, +44.49]$ & $[-31.48, +36.13]$ & $[-36.95, +13.40]$ & $[-35.51, +9.53]$ \\
 & $256$ & $\mathbf{-20.66^*}$ & $+8.91$ & $\mathbf{-26.02^*}$ & $+6.60$ \\
 &  & $[-44.77, -3.67]$ & $[-31.41, +49.38]$ & $[-50.00, -3.28]$ & $[-9.96, +23.01]$ \\
\midrule
\multirow{6}{*}{SAT-24v} & $96$ & $\mathbf{+46.80^*}$ & $\mathbf{+33.24^*}$ & $+9.88$ & $-5.47$ \\
 &  & $[+23.20, +71.02]$ & $[+15.39, +49.06]$ & $[-0.82, +20.55]$ & $[-15.16, +4.14]$ \\
 & $192$ & $+11.80$ & $+3.55$ & $-6.95$ & $-15.00$ \\
 &  & $[-11.33, +37.81]$ & $[-24.57, +32.38]$ & $[-31.99, +13.91]$ & $[-38.36, +7.73]$ \\
 & $256$ & $\mathbf{-17.85^*}$ & $+8.48$ & $-19.34$ & $+4.92$ \\
 &  & $[-39.30, -1.68]$ & $[-27.58, +44.49]$ & $[-40.98, +2.07]$ & $[-8.52, +19.45]$ \\
\bottomrule
\end{tabular}
\end{center}
\end{table}
% END SECONDARY TABLE

\clearpage
\section{Post Hoc Analyses of Paired Outcomes}
\label{app:posthoc}
\setcounter{table}{0}\setcounter{figure}{0}
\paragraph{Analysis status.}
We specified the following three sets of contrasts after inspecting the archived results. They are exploratory. We reused the original predictions without retraining, new inference or reselection. For each comparison we formed differences at the same seed and instance before drawing 100,000 paired crossed bootstrap replicates with seed 20261206 (Appendix~\ref{app:bootstrap}). The intervals are pointwise and unadjusted. The verification package includes aligned binary outcomes, per-seed values and the three resampling schemes. Four prespecified round-256 contrasts appear again as reference checks and are excluded from the 36 post hoc contrasts.

\begin{figure}[htbp]
\centering
\includegraphics[width=\textwidth]{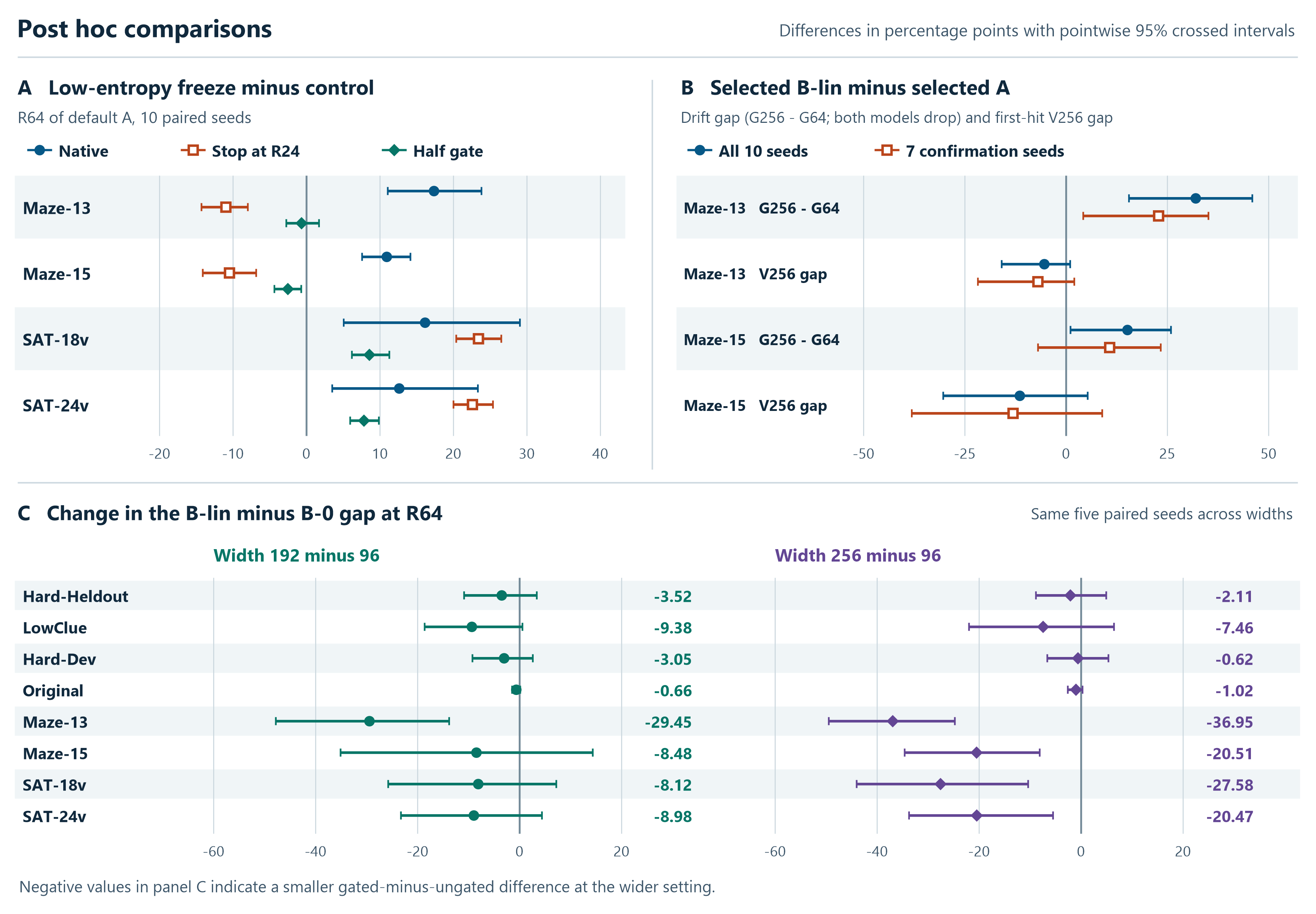}
\caption{Post hoc comparisons from the same paired predictions. Intervals are pointwise $95\%$ crossed bootstrap intervals in pp. Panel A compares low-entropy freezing with native continuation, stopping at round 24, and halving the gate. Panel B contrasts the change in between-model gap ($G_{256}-G_{64}$, where both selected models lose accuracy by round 256) with the cumulative first-hit $V_{256}$ gap on mazes. Panel C shows how the gated-minus-ungated gap changes with width. Tables~\ref{tab:post_freeze}--\ref{tab:post_width} give the full contrasts and seed signs.}
\label{fig:posthoc}
\end{figure}

\subsection{Post Hoc Analysis 1. Freezing Relative to Three Controls}
From round 25, default \texttt{A} freezes query tokens whose normalized entropy is below $0.05$. For each seed and instance we subtract the round-64 correctness indicator under the comparator from the one under freezing. The stop control returns the round-24 prediction without consulting a verifier. The half-gate control divides all gate values by two. Freezing improves on the native continuation in all four suites. On the two mazes it trails stopping in every paired seed. Relative to halving, the Maze-13 interval includes zero, while Maze-15 favors halving by $2.54\pp$. Both SAT suites favor freezing over both stopping and halving (Table~\ref{tab:post_freeze}). For Sudoku, where seed-level intervention summaries were archived (Table~\ref{tab:app_e10_iv}), Heldout round-64 accuracy under low-entropy freezing ($74.32\%$) exceeds stopping ($68.09\%$) by $+6.23\pp$ ($9/0/1$ seed signs; seed-only $95\%$ CI $[+3.40,+8.83]$) and uniform gate halving ($67.42\%$) by $+6.89\pp$ ($5/0/5$ signs; seed-only CI $[+1.02,+13.91]$).

% BEGIN FREEZE TABLE
\begin{table}[htbp]
\caption{Post hoc analysis 1. Low-entropy freezing minus each control at round 64, in pp (default \texttt{A}, ten paired seeds). Stop returns the round-24 prediction. Intervals are pointwise $95\%$ intervals. Signs count positive, zero and negative pairs.}
\label{tab:post_freeze}
\begin{center}
\small
\setlength{\tabcolsep}{4.0pt}
\begin{tabular}{@{}llrrcrr@{}}
\toprule
Suite & Control & Gap & Crossed CI & $+/0/-$ & Seed CI & Instance CI \\
\midrule
Maze-13 & Native & $+17.34$ & $[+11.05, +23.81]$ & $9/1/0$ & $[+11.19, +23.59]$ & $[+16.19, +18.52]$ \\
 & Stop & $-10.98$ & $[-14.30, -7.99]$ & $0/0/10$ & $[-13.93, -8.32]$ & $[-12.03, -9.92]$ \\
 & Half gate & $-0.68$ & $[-2.75, +1.70]$ & $3/0/7$ & $[-2.32, +1.33]$ & $[-1.58, +0.21]$ \\
\midrule
Maze-15 & Native & $+10.92$ & $[+7.56, +14.14]$ & $10/0/0$ & $[+7.85, +13.75]$ & $[+9.80, +12.05]$ \\
 & Stop & $-10.49$ & $[-14.12, -6.86]$ & $0/0/10$ & $[-13.73, -7.19]$ & $[-11.66, -9.34]$ \\
 & Half gate & $-2.54$ & $[-4.38, -0.72]$ & $2/0/8$ & $[-3.87, -1.21]$ & $[-3.44, -1.64]$ \\
\midrule
SAT-18v & Native & $+16.13$ & $[+5.06, +29.04]$ & $8/2/0$ & $[+5.08, +28.95]$ & $[+14.96, +17.32]$ \\
 & Stop & $+23.40$ & $[+20.37, +26.50]$ & $10/0/0$ & $[+21.05, +25.64]$ & $[+21.64, +25.16]$ \\
 & Half gate & $+8.55$ & $[+6.17, +11.27]$ & $10/0/0$ & $[+6.45, +10.96]$ & $[+7.71, +9.39]$ \\
\midrule
SAT-24v & Native & $+12.62$ & $[+3.50, +23.32]$ & $8/1/1$ & $[+3.52, +23.20]$ & $[+11.52, +13.73]$ \\
 & Stop & $+22.58$ & $[+20.00, +25.37]$ & $10/0/0$ & $[+20.80, +24.63]$ & $[+21.02, +24.16]$ \\
 & Half gate & $+7.81$ & $[+5.94, +9.84]$ & $10/0/0$ & $[+6.29, +9.45]$ & $[+6.97, +8.67]$ \\
\bottomrule
\end{tabular}
\end{center}
\end{table}
% END FREEZE TABLE

\subsection{Post Hoc Analysis 2. Finding and Retaining Maze Solutions}
For the locked \texttt{E9+} winners, write $G_t=R_t(\texttt{B-lin}^{**})-R_t(\texttt{A}^{**})$. We compute $G_{256}-G_{64}$ from paired indicators and separately compare $V_{256}$ using the maximum of each binary trajectory over all 256 rounds. We take the same last seven pairs for the confirmation subset. The first contrast compares net changes in accuracy, including both gains and losses. It is distinct from conditional survival of a particular early solution.

Across ten pairs the Maze-13 and Maze-15 first-hit rates are $97.34\%$ and $73.93\%$ for $\texttt{A}^{**}$ and $91.95\%$ and $62.48\%$ for $\texttt{B-lin}^{**}$. The $V_{256}$ estimates have the opposite sign from the fixed-round gaps and all four intervals include zero. Mean round-64 query gate values for the two models are $0.212$ and $0.211$ on Maze-13 and $0.217$ and $0.213$ on Maze-15. In the seven confirmation seeds, the change in gap from round 64 to 256 is $+22.82\pp$ $[+4.21,+35.13]$ on Maze-13 and $+10.74\pp$ $[-6.95,+23.35]$ on Maze-15. Similar mean gates alone do not explain the difference in drift (Table~\ref{tab:post_depth}).

% BEGIN DEPTH TABLE
\begin{table}[htbp]
\caption{Post hoc analysis 2. Selected $\texttt{B-lin}^{**}$ minus $\texttt{A}^{**}$ on mazes in pp. The round-256 gap is a prespecified reference. The change in gap and first-hit contrast are post hoc. Numbers in parentheses count paired seeds. Intervals are pointwise $95\%$ intervals.}
\label{tab:post_depth}
\begin{center}
\small
\setlength{\tabcolsep}{4.0pt}
\begin{tabular}{@{}llrrcrr@{}}
\toprule
Suite & Endpoint & Gap & Crossed CI & $+/0/-$ & Seed CI & Instance CI \\
\midrule
Maze-13 (10) & $G_{256}$ (ref.) & $+33.28$ & $[+16.66, +48.30]$ & $9/0/1$ & $[+16.70, +48.22]$ & $[+31.68, +34.88]$ \\
 & $G_{256}-G_{64}$ & $+31.99$ & $[+15.51, +45.96]$ & $9/0/1$ & $[+15.62, +45.72]$ & $[+30.27, +33.71]$ \\
 & $V_{256}$ gap & $-5.39$ & $[-15.92, +1.00]$ & $4/0/6$ & $[-15.70, +0.84]$ & $[-6.15, -4.65]$ \\
Maze-13 (7) & $G_{256}$ (ref.) & $+23.49$ & $[+5.19, +38.14]$ & $6/0/1$ & $[+5.47, +37.78]$ & $[+21.43, +25.53]$ \\
 & $G_{256}-G_{64}$ & $+22.82$ & $[+4.21, +35.13]$ & $6/0/1$ & $[+4.77, +34.51]$ & $[+20.68, +24.97]$ \\
 & $V_{256}$ gap & $-6.98$ & $[-21.79, +2.01]$ & $3/0/4$ & $[-21.68, +1.84]$ & $[-7.92, -6.03]$ \\
\midrule
Maze-15 (10) & $G_{256}$ (ref.) & $+12.83$ & $[+4.00, +22.62]$ & $8/0/2$ & $[+4.20, +22.46]$ & $[+11.52, +14.14]$ \\
 & $G_{256}-G_{64}$ & $+15.14$ & $[+1.07, +25.88]$ & $9/0/1$ & $[+1.29, +25.57]$ & $[+13.34, +16.91]$ \\
 & $V_{256}$ gap & $-11.45$ & $[-30.35, +5.31]$ & $4/0/6$ & $[-30.27, +5.18]$ & $[-12.91, -9.98]$ \\
Maze-15 (7) & $G_{256}$ (ref.) & $+5.75$ & $[-1.34, +13.20]$ & $5/0/2$ & $[-1.09, +12.89]$ & $[+4.27, +7.25]$ \\
 & $G_{256}-G_{64}$ & $+10.74$ & $[-6.95, +23.35]$ & $6/0/1$ & $[-6.61, +22.94]$ & $[+8.65, +12.83]$ \\
 & $V_{256}$ gap & $-13.11$ & $[-38.11, +8.90]$ & $2/0/5$ & $[-38.06, +8.59]$ & $[-14.93, -11.30]$ \\
\bottomrule
\end{tabular}
\end{center}
\end{table}
% END DEPTH TABLE

\subsection{Post Hoc Analysis 3. Change in the Gating Contrast With Width}
For each suite, let $P_d=R_{64}(\texttt{B-lin},d)-R_{64}(\texttt{B-0},d)$. We compute $P_d-P_{96}$ for $d=192,256$ on the same five seed indices and 512 instances (Table~\ref{tab:post_width}). Each difference uses all four arms. Matching seed indices across widths cannot match tensor shapes or initial weights across widths. A negative difference means a smaller gated-minus-ungated gap. Width, head dimension, gate groups and optimization can all affect that gap.

% BEGIN WIDTH TABLE
\begin{table}[htbp]
\caption{Post hoc analysis 3. Change in the $\texttt{B-lin}-\texttt{B-0}$ round-64 gap from width 96 to the stated width in pp. Five matched seed indices at each width. Intervals are pointwise $95\%$ intervals. Negative values indicate a smaller gap.}
\label{tab:post_width}
\begin{center}
\small
\setlength{\tabcolsep}{4.0pt}
\begin{tabular}{@{}llrrcrr@{}}
\toprule
Suite & Width & Gap & Crossed CI & $+/0/-$ & Seed CI & Instance CI \\
\midrule
Hard-Heldout & $192$ & $-3.52$ & $[-10.90, +3.36]$ & $1/0/4$ & $[-10.51, +2.58]$ & $[-5.55, -1.48]$ \\
 & $256$ & $-2.11$ & $[-8.87, +4.92]$ & $2/0/3$ & $[-8.40, +4.18]$ & $[-4.26, +0.00]$ \\
\midrule
LowClue & $192$ & $-9.38$ & $[-18.63, +0.55]$ & $1/0/4$ & $[-17.54, -1.21]$ & $[-12.50, -6.29]$ \\
 & $256$ & $-7.46$ & $[-21.99, +6.45]$ & $2/0/3$ & $[-22.11, +5.55]$ & $[-10.62, -4.34]$ \\
\midrule
Hard-Dev & $192$ & $-3.05$ & $[-9.26, +2.58]$ & $1/1/3$ & $[-8.71, +1.41]$ & $[-5.23, -0.86]$ \\
 & $256$ & $-0.62$ & $[-6.64, +5.35]$ & $2/0/3$ & $[-5.86, +4.69]$ & $[-2.85, +1.64]$ \\
\midrule
Original & $192$ & $-0.66$ & $[-1.48, +0.12]$ & $1/0/4$ & $[-1.17, -0.12]$ & $[-1.05, -0.27]$ \\
 & $256$ & $-1.02$ & $[-2.62, +0.27]$ & $1/0/4$ & $[-2.46, -0.04]$ & $[-1.60, -0.47]$ \\
\midrule
Maze-13 & $192$ & $-29.45$ & $[-47.81, -13.83]$ & $0/0/5$ & $[-47.11, -14.61]$ & $[-32.27, -26.60]$ \\
 & $256$ & $-36.95$ & $[-49.49, -24.77]$ & $0/0/5$ & $[-49.57, -25.82]$ & $[-39.53, -34.38]$ \\
\midrule
Maze-15 & $192$ & $-8.48$ & $[-35.12, +14.34]$ & $3/0/2$ & $[-36.02, +13.98]$ & $[-11.76, -5.23]$ \\
 & $256$ & $-20.51$ & $[-34.61, -8.12]$ & $0/0/5$ & $[-33.24, -9.26]$ & $[-23.91, -17.15]$ \\
\midrule
SAT-18v & $192$ & $-8.12$ & $[-25.78, +7.19]$ & $3/0/2$ & $[-26.25, +6.64]$ & $[-10.98, -5.23]$ \\
 & $256$ & $-27.58$ & $[-44.02, -10.39]$ & $0/0/5$ & $[-43.67, -11.45]$ & $[-30.47, -24.69]$ \\
\midrule
SAT-24v & $192$ & $-8.98$ & $[-23.28, +4.38]$ & $2/0/3$ & $[-22.11, +3.91]$ & $[-12.23, -5.74]$ \\
 & $256$ & $-20.47$ & $[-33.75, -5.51]$ & $1/0/4$ & $[-33.01, -5.90]$ & $[-23.67, -17.23]$ \\
\bottomrule
\end{tabular}
\end{center}
\end{table}
% END WIDTH TABLE

\end{document}